%% file: main.tex
\documentclass[11pt]{article}
\usepackage[letterpaper,margin=1in]{geometry}
\usepackage[T1]{fontenc}
\usepackage{lmodern}
\usepackage{amsmath,amssymb,amsthm,mathtools,microtype,booktabs}
\usepackage{xcolor,array,needspace,float,tikz}
\usepackage[font=small,labelfont=bf]{caption}
{\theoremstyle{definition}\newtheorem*{mainresult}{Main result}}
\newcounter{algorithm}
\newenvironment{procedure}[1]{%
  \par\medskip\noindent\begin{minipage}{\linewidth}
  \hrule\smallskip\refstepcounter{algorithm}%
  \noindent\textbf{Algorithm \thealgorithm.\enspace #1}\par\smallskip
  \hrule\smallskip
  \begin{list}{\arabic{enumi}.}{\usecounter{enumi}\setlength{\leftmargin}{1.8em}%
    \setlength{\topsep}{1pt}\setlength{\itemsep}{3pt}\setlength{\parsep}{0pt}}%
}{\end{list}\smallskip\hrule\end{minipage}\par\medskip}
\newcolumntype{P}[1]{>{\raggedright\arraybackslash}p{#1}}
\definecolor{navy}{RGB}{22,68,95}
\usepackage[hidelinks]{hyperref}
\hypersetup{
  pdftitle={Optimal Observation Time and Query Complexity for Spherical Tensor PCA},
  pdfauthor={Marc Khoury},
  bookmarksdepth=2
}
\newtheorem{theorem}{Theorem}[section]
\newtheorem{lemma}[theorem]{Lemma}
\newtheorem{corollary}[theorem]{Corollary}
\newtheorem{proposition}[theorem]{Proposition}
\newcommand{\R}{\mathbb R}
\newcommand{\E}{\mathbb E}
\newcommand{\Prob}{\mathbb P}
\newcommand{\norm}[1]{\lVert #1\rVert}
\newcommand{\ip}[2]{\langle #1,#2\rangle}
\newcommand{\Var}{\operatorname{Var}}
\newcommand{\Lip}{\operatorname{Lip}}
\newcommand{\dd}{\,\mathrm d}
\newcommand{\TV}{\mathrm{TV}}
\newcommand{\1}{\mathbf 1}

\newcommand{\eps}{\varepsilon}
\title{\bfseries Optimal Observation Time and Query Complexity\\
  for Spherical Tensor PCA}
\author{Marc Khoury\\[2pt]
  \small\href{mailto:khoury@eecs.berkeley.edu}{\texttt{khoury@eecs.berkeley.edu}}}
\date{}

\begin{document}
\maketitle
\vspace{-1.5em}
\begin{abstract}
In cubic tensor PCA, a Langevin trajectory can remain nearly orthogonal
to the hidden signal even as its time average develops a small bias
toward it. We determine how long we must observe the trajectory to
recover the signal with one restart in the direction of that average.
The dynamics are driven by a single tensor
$Y=\lambda\sqrt{N}\,u^{\otimes 3}+G$,
where $u$ is an unknown unit vector and $G$ is symmetrized standard
Gaussian noise. Our results hold for $C_0N^{1/4}\leq\lambda=o(\sqrt{N/\log N})$,
with $C_0$ sufficiently large.

Starting from a uniformly random point at a sufficiently small fixed
inverse temperature, spherical Langevin dynamics remains nearly
orthogonal to the signal throughout any polynomial time horizon, with
high probability. Yet the trajectory steadily accumulates information
about the signal. After $\Theta(N^2/\lambda^4)$ time, the direction
of its time average has positive correlation of order $1/\lambda$
with $u$. Restarting the dynamics in this direction, using the same
tensor and temperature, amplifies this correlation to $1-o(1)$ in
constant additional time.

We prove that this observation time is optimal up to constant factors.
For a uniformly random signal and any fixed positive inverse
temperature, even an observer with unlimited computation, access to
the entire trajectory, and polynomially many restarts at predetermined
times requires $\Omega(N^2/\lambda^4)$ time to recover the signal.

We also determine the optimal number of adaptive queries to the
tensor. Recovery requires and can be achieved with
$\Theta(N^2/\lambda^4)$ exact vector contractions of the form
$Y(v,w,\cdot)$. Both lower bounds follow from a common result on
adaptive Gaussian observations that also quantifies how much
correlation is attainable before recovery.
\end{abstract}

\section{Introduction}
Suppose we observe a particle searching for a hidden direction in a
noisy tensor. In high dimensions, every position along its trajectory
may be nearly orthogonal to the hidden direction. Yet the time average of its
positions can reveal a small bias toward the hidden direction. By restarting
the particle in the direction of this average, we can amplify that bias and
recover the hidden direction with vanishing error. We study this phenomenon
for spherical Langevin dynamics in cubic tensor principal component analysis
(PCA). The signal term in the objective is cubic in the overlap with the hidden
direction, so its derivative is proportional to the \emph{square} of the overlap.
Excursions to either side of the equator therefore contribute with the same sign.

\looseness=-1 We observe one tensor $Y=\lambda\sqrt N\,u^{\otimes3}+G$, where
$u$ is an unknown unit vector and $G$ is symmetrized Gaussian noise.
For large constant $\lambda$, maximizing $Y(v,v,v)$ over unit vectors
gives positive correlation with $u$ \cite[Thm.~2]{MR}. At
$\lambda=CN^{1/4}$ for large $C$, spectral methods achieve nearly
perfect correlation in polynomial time \cite{DF}.
Das and Schramm \cite[Alg.~1, Thm.~6.1]{DS2} showed that spherical
Langevin dynamics can achieve the same guarantee when combined with
trajectory averaging and annealing.
They run the dynamics from
a uniform start at very high temperature, restart in the direction
of the time average, and recover $u$ at a lower temperature on the
same tensor.

For cubic tensors their theorem uses an averaging time of order
$N^{4+4\vartheta}$ for any fixed $0<\vartheta<1$. How much time is
necessary? And since both the position and the temperature change
at the restart, how much of the improvement comes from remembering
the path?

Consider two particles at $\lambda=CN^{1/4}$. Each follows Brownian
motion on the sphere of radius $\sqrt N$, biased uphill by the tensor
gradient. The inverse temperature $b$ multiplies this gradient.
Keep $b$ small and fixed. Give the particles the same uniform start,
tensor and Brownian motion. They follow identical paths for
$T=KN/C^4$ units of time. Now consider two possible choices.
\begin{itemize}
\setlength{\itemsep}{3pt}
\item \textbf{Continue from the current position.} The particle remains
nearly orthogonal to $u$ for at least $\exp(c\sqrt N)$ more units of time.
\item \textbf{Restart in the direction of the time average.} After
$1/b$ more units of time the particle has correlation $1-o(1)$ with $u$.
\end{itemize}
For sufficiently large $K$ and then sufficiently large fixed $C$, both
conclusions hold together with probability tending to one. Even the
Brownian increments after the restart can be shared. Here $c>0$ may
depend on $b,C$. We call correlation $1-o(1)$ \emph{strong recovery}.

The direction of the average has correlation of order $N^{-1/4}$ at the
restart. This is small, but much larger than the $N^{-1/2}$ typical
of a random direction. The signal in the gradient, barely perceptible
near the equator, now amplifies this small advantage.

The observation time required for recovery may depend on how efficiently Langevin dynamics
explores the landscape. To understand the role of this constraint, we also consider algorithms
that can evaluate the gradient at points of their choosing. Since the gradient of $Y(v,v,v)$ is
$3Y(v,v,\cdot)$, we consider the more general setting in which an algorithm can query the exact
vector $Y(v,w,\cdot)$ for any two unit vectors $v,w$, chosen adaptively using all previous answers.
Perhaps surprisingly, the optimal number of such queries has the same asymptotic scaling as the optimal observation time for Langevin dynamics.

\begin{mainresult}[Informal]
Fix a sufficiently small inverse temperature $b>0$, then a
sufficiently large constant $C_0$. For
$C_0N^{1/4}\le\lambda=o(\sqrt{N/\log N})$, set
\[
                     M_*=\frac{N^2}{\lambda^4}.
\]
\textbf{Observation time.} Start uniformly and keep $b$ fixed. For each
fixed $u$, one restart at the normalized time average achieves strong
recovery in $\Theta(M_*)$ time. Without a restart the particle stays
nearly orthogonal to $u$ throughout any polynomial time interval.

For a uniformly random $u$, an observer of the path alone needs
$\Omega(M_*)$ time at \emph{any} fixed positive inverse temperature.
This holds even with unlimited computation, continuous observation
and polynomially many resets at predetermined times to positions
chosen from the past.

\smallskip
\noindent\textbf{Query complexity.} For a uniformly random $u$, the
optimal number of adaptive vector queries to the same tensor is
$\Theta(M_*)$.
\end{mainresult}

At $\lambda=CN^{1/4}$ both costs are linear in $N$. The agreement
extends to the correlation attainable before recovery. We begin with
the fixed-temperature version of the Das--Schramm algorithm. The
observer need only accumulate one vector as the particle moves.

\input{averaging}
\input{contractions}

\subsection{The observation models and the recovery guarantees}
To specify the normalization, put $x^\star=\sqrt N u$ and
$S_N=\{x\in\R^N:\norm x^2=N\}$. Obtain $G$ by averaging an array of
independent standard Gaussians over all permutations of its three
indices. For $x\in S_N$ set
\[
Y=G+\lambda(x^\star)^{\otimes3}/N,\quad
H(x)=N^{-1}\ip Y{x^{\otimes3}}=H_0(x)+N\lambda m(x)^3,\qquad
m(x)=\ip ux/\sqrt N .
\]
Thus $\E H_0(x)H_0(z)=N(\ip xz/N)^3$. Let $Q_x=I-xx^\top/N$,
$F=Q\nabla H_0$, $\alpha=(N-1)/(2N)$. Write $X$ for the solution
\begin{equation}\label{eq:sde}
 \dd X=[\beta(t)(F(X)+3\lambda\sqrt N\,m(X)^2 Q_Xu)-\alpha X]\dd t+Q_X\dd B .
\end{equation}
Here $\pi$ denotes uniform probability on $S_N$.
The tensor $G$, the point $X_0\sim\pi$ and the standard Brownian
motion $B$ are independent. The projection $Q_X$ keeps the random
increments tangent to the sphere. In It\^o's formula for $\norm X^2$
the trace $N-1$ cancels the curvature contribution $-2\alpha N$.
Thus the solution stays on $S_N$, and smooth local extensions give
existence and pathwise uniqueness for every deterministic, measurable,
nonnegative, locally bounded schedule $\beta(t)$.

We use both positions on $S_N$ and their unit directions. The following
conventions keep track of the normalization in the two observation models.
\begin{center}
\small\renewcommand{\arraystretch}{1.18}
\begin{tabular}{@{}ll@{}}
\toprule
Quantity & Notation in the cubic model\\
\midrule
Signal and state & $x^\star=\sqrt N u,\quad X_t=\sqrt N x_t$ with $\norm u=\norm{x_t}=1$\\
Signed overlap & $m(X_t)=\ip u{x_t},\quad m(\sqrt N v)=\ip uv$ for unit $v$\\
Tangent projection & $Q_{X_t}=I-X_tX_t^\top/N=I-x_tx_t^\top=P_{x_t}$\\
Time average and restart & $A_X=T^{-1}\int_0^T X_t\dd t,\quad \sqrt N A_X/\norm{A_X}$ if $A_X\ne0$\\
Diagonal sum and average & $s^{(d)}=\sum_{i=1}^d Y(e_i,e_i,\cdot),\quad a^{(d)}=s^{(d)}/(d\sqrt N)$\\
Observation scales & $p_*=N/\lambda^2,\quad M_*=p_*^2$\\
\bottomrule
\end{tabular}
\end{center}

Probabilities include the tensor noise. An event holds with high
probability if its probability tends to one. For uniform estimates
we fix the signal sequence and the polynomial
bounds on time, list size and reset count. We then take the supremum
of failure probabilities over the allowed rules. Asymptotic hypotheses
on sequences are interpreted along each sequence, with uniformity when
the rates and constants have common deterministic bounds. Write $f\gg g$ when
$f/g\to\infty$.

A path observer sees $X_0$ and all subsequent positions, and can use
any measurable function of this record. At predetermined times the
observer may reset the particle to points of $S_N$ chosen from the past.
An uninterrupted path always continues from its current state. We
measure its progress by the largest absolute overlap it visits. In the
query model the observer sees only the exact vector answers. Both
observers know $N,\lambda$, may use independent randomness, and have
no other access to $Y$, the spike or the Brownian driver.
This distinction affects what can be inferred. Given both $X$ and
$B$, one could subtract the stochastic integral and the known curvature
term in \eqref{eq:sde} to read off the integrated tensor drift exactly.
A query, in turn, reveals $N$ scalars at once. Its $i$th coordinate
is $\sum_{j,k}Y_{ijk}v_jw_k$. The tensor is fixed throughout, so
repeating a query gives the same answer.

The sign is important because the cubic signal distinguishes $u$ from $-u$.
Strong recovery means convergence of the signed overlap to one in
probability. A lower bound against arbitrary observers cannot hold
for every fixed $u$, since an observer could always output one
particular vector. We therefore draw $u$ uniformly for the lower
bounds. They control even the largest absolute overlap on a
polynomial list of outputs. Table~\ref{tab:access}
summarizes the results. The lower bounds hold for any fixed
$c_*>0$ in place of $C_0$ in the signal range of the main result.

\begin{table}[H]
\centering\small
\setlength{\tabcolsep}{3pt}
\begin{tabular}{@{}P{.226\linewidth}P{.166\linewidth}P{.414\linewidth}l@{}}
\toprule
Access & Budget & With high probability & Proof\\
\midrule
Uninterrupted at $b$ & $KM_*+1/b$ &
$|m|=O(\sqrt{\log N/N})$ even through any polynomial horizon & Thm.~\ref{thm:basic}\\
\addlinespace
One reset at $b$ & $KM_*+1/b$ &
Positive overlap $\asymp 1/\lambda$ at reset, then $1-o(1)$ & Thm.~\ref{thm:fast}\\
\addlinespace
Path with resets & $\le cM_*$ time &
$|\ip uv|\le a_{\rm tar}/\lambda$ for each unit output $v$ & Cor.~\ref{cor:memory}\\
\addlinespace
Adaptive queries & $\le cM_*$ calls &
The same list bound holds & Cor.~\ref{cor:queries}\\
\addlinespace
Partial trace and amplification & $O(M_*)$ calls &
Strong recovery in $O(N^3)$ operations on explicit input & Cor.~\ref{cor:queries}\\
\bottomrule
\end{tabular}
\caption{The first two rows share a uniform start, tensor and small
fixed $b$. Take $K$ large, then $C_0$ large. The last three rows take
a uniform spike. For each fixed $a_{\rm tar}>0$ choose $c>0$ small enough.
The list bounds hold for any prescribed rule returning polynomially
many directions, with failure probability at most $e^{-\Omega(p_*)}$.
The third row permits any fixed positive inverse temperature.}\label{tab:access}
\end{table}
In the oracle model a random orthogonal change of coordinates gives
the same query upper bound at every fixed spike. The arithmetic
count in the table uses the original coordinates and a uniform spike.

\input{scales}

\input{loweroverview}

\Needspace{15\baselineskip}
\subsection{Confinement without restarting}
Once the record contains enough information to recover $u$, an
observation bound can no longer explain why the particle stays near
the equator. We need to study the motion itself.

We start an auxiliary particle $Z$ at the same point as $X$ and let it
evolve with the same noise tensor $G$ but with the signal removed.
Rotating $G$, the initial position and the Brownian motion together
rotates the entire path of $Z$ while leaving their joint law unchanged.
Thus at each fixed time $t$, $Z_t$ is uniform on the sphere and
typically nearly orthogonal to $u$, with $\E[m(Z_t)^2]=1/N$.

To compare the two particles, we rotate the Brownian increments by
parallel transport between their
tangent spaces. This makes the relative noise perpendicular to the
chord between the particles. Their distance then satisfies an
ordinary differential inequality. At small inverse temperature,
curvature contracts the distance faster than the noise field can
expand it. While the particles are near the equator, the extra force
from the signal is too small to separate them.

The comparison also allows brief periods of large inverse temperature.
The following condition bounds the integral of the inverse temperature
on every interval. All times are physical unless specified otherwise.
\begin{theorem}[Confinement]\label{thm:basic}
There is an absolute $b_*>0$ with the following property. Fix $d>0$ and
$A<\infty$. Suppose $1\le\lambda=o(\sqrt{N/\log N})$ and
\begin{equation}\label{eq:window}
 \int_s^t\beta(v)\dd v\le A+b_*(t-s)\qquad(0\le s\le t\le N^d).
\end{equation}
For each $p>0$ there is $M=M(A,d,p)$ such that
$\Prob(\sup_{t\le N^d}|m(X_t)|>M\sqrt{\log N/N})\le N^{-p}$
for all sufficiently large $N$.
\end{theorem}

At fixed $b\le b_*$ we can trade a wider interval of overlaps for a
longer observation time. The end of the proof in
Section~\ref{sec:comparison} gives $|m|\le c'/\lambda$ through
$\exp(c''N/\lambda^2)$ for $\lambda\to\infty$ in the same range. At
$\lambda=CN^{1/4}$ we can choose $0<c<c''/C^2$ so that
$T+\exp(c\sqrt N)\le\exp(c''\sqrt N/C^2)$ for all large $N$, as
claimed in the opening experiment. Theorem~\ref{thm:fast} gives the other half of the
comparison, with overlap at least $1-2\lambda^{-1/2}$ at time $T+1/b$.
Both conclusions hold on a common event by a union bound.

Amplification after a restart poses the opposite problem. The initial
direction depends on the noise that will act on the particle. We
restart the comparison path as well, in the direction of its own
average. This direction and the noise tensor are jointly rotation
invariant, so we can still control the noise along the comparison
path. Section~\ref{sec:fast} shows how the positive initial overlap
then grows.

The allowance $A$ permits a brief change of temperature. Under the
cubic hypotheses of Theorem~\ref{thm:fast}, average at $b$ for
$T=KM_*=K N^2/\lambda^4$. Then run at $b_2=\lambda/2$ for
$2/\lambda$ units, adding just one unit to $\int\beta$. With a
restart at the normalized average, the endpoint samples the
uniform-prior posterior asymptotically. Without it, the path
remains near the equator. The expected total variation distance
between the endpoint law given $Y$ and the posterior is $o(1)$
with the reset and $1-o(1)$ without it (Corollary~\ref{cor:posterior}).

\input{prior}

\input{comparison}
\input{fast}
\input{sampling}
\input{entropy}
\input{blocks}
\input{longintro}
\input{resolvent}
\input{angular}
\input{mixed}
\input{long}
\input{finish}
\input{profile}
\section{Applying the lower bound to resets and exact queries}\label{sec:applications}
\subsection{Resets based on the observed trajectory}
\input{resets}
\input{queries}

\Needspace{14\baselineskip}
\section{Time-dependent schedules and discrete access}\label{sec:extensions}
\input{buffers}
\input{shortsteps}

\section*{AI Statement}
This paper was produced in collaboration with GPT 6 Astra. The author
suggested comparing the planted and null dynamics by coupling and by
a change of measure. Astra suggested using parallel transport to couple
the Brownian increments. Astra generated all the proofs and the author
checked all the proofs. The author and Astra revised the exposition together.

\clearpage
\begingroup
\small
\bibliographystyle{plain}
\bibliography{sources}
\endgroup

\clearpage
\appendix
\input{gauss}
\clearpage
\input{hybrid}
\end{document}

%% file: averaging.tex
\begin{procedure}{Spherical Langevin dynamics with one restart}\label{alg:path}
\item Start uniformly on the sphere of radius $\sqrt N$. Run at inverse
temperature $b$ for $T=KM_*$ and record $A_X=T^{-1}\int_0^T X_t\dd t$.
\item Set $e=A_X/\norm{A_X}$ and move the particle to $\sqrt N e$.
Use $e=X_0/\sqrt N$ if $A_X=0$.
\item Run for another $1/b$ at the same $b$ on the same tensor.
Return the final position divided by $\sqrt N$.
\end{procedure}

\clearpage
\subsection{Why averaging improves the direction}\label{sec:geometry}

How can the average point closer to $u$ than \emph{every} position
along the path? Write $m(x)=\ip ux/\sqrt N$ for the signed overlap of
a position $x$ with the spike. For $A_X\ne0$ we have the identity
\[
 \left\langle u,\frac{A_X}{\norm{A_X}}\right\rangle
 =\frac{\displaystyle T^{-1}\int_0^T m(X_t)\dd t}
        {\displaystyle \norm{A_X}/\sqrt N}.
\]
The numerator is an average of signed overlaps, and so it cannot exceed
the largest of them. The gain comes from the denominator. In
Figure~\ref{fig:directions} two directions agree along $u$ and nearly
cancel in the perpendicular direction.

\input{directions}

The signal contributes $3b\lambda m^2(1-m^2)$ to the overlap drift
for either sign of $m$. Typically $m^2$ is of order $1/N$.
Balancing this drift against the curvature term $-(N-1)m/(2N)$
suggests a bias of order $b\lambda/N$. Meanwhile the transverse
components change direction. An average of $n$ independent uniform
unit vectors has expected squared length $1/n$. The challenge is to
quantify this cancellation along a single trajectory, whose successive
positions are correlated and depend on the same random tensor.

For $a_N>0$, we write $U_N=O_{\Prob}(a_N)$ if $U_N/a_N$ is bounded in
probability. This means that for every $\eps>0$ there is a constant
$C_\eps$ such that $\Prob(|U_N|>C_\eps a_N)<\eps$ for all sufficiently
large $N$. We write $U_N=o_{\Prob}(a_N)$ if $U_N/a_N$ converges to
zero in probability.

Section~\ref{sec:fast} couples $X$ to a path $Z$ driven by the same
noise tensor with the signal removed. Write $A_Z$ for its time
average and put $p_*=N/\lambda^2$.
For deterministic $p_*\ll T\le N$, the difference $(A_X-A_Z)/\sqrt N$
has length and positive component along $u$ both of order $b\lambda/N$.
By contrast, $A_Z/\sqrt N$ has length of order $1/\sqrt T$ but, by
rotational symmetry, a component along $u$ of only $O_{\Prob}(1/\sqrt{NT})$.
Thus the bias determines the numerator and the fluctuations determine
the denominator. With high probability,
\[
 \ip ue
 \ \asymp_b\
 \frac{\overbrace{\lambda/N}^{\text{persistent bias}}}
      {\underbrace{1/\sqrt T}_{\text{length of the average}}}
 =\frac{\lambda\sqrt T}{N}.
\]
Near the equator the quadratic signal
drift overtakes the linear restoring drift once $m$ is a sufficiently
large multiple of $1/(b\lambda)$. This predicts
\[
 \frac{\lambda\sqrt T}{N}\asymp_b\frac1\lambda
 \qquad\Longrightarrow\qquad
 \boxed{\displaystyle T\asymp_b\frac{N^2}{\lambda^4}} .
\]
At $\lambda=CN^{1/4}$ a linear observation time turns
a bias of order $N^{-3/4}$ into an overlap of order $N^{-1/4}$.
That overlap still tends to zero. The last step of
Algorithm~\ref{alg:path} amplifies it to $1-o(1)$.

%% file: directions.tex
\begingroup
\setlength{\intextsep}{6pt}
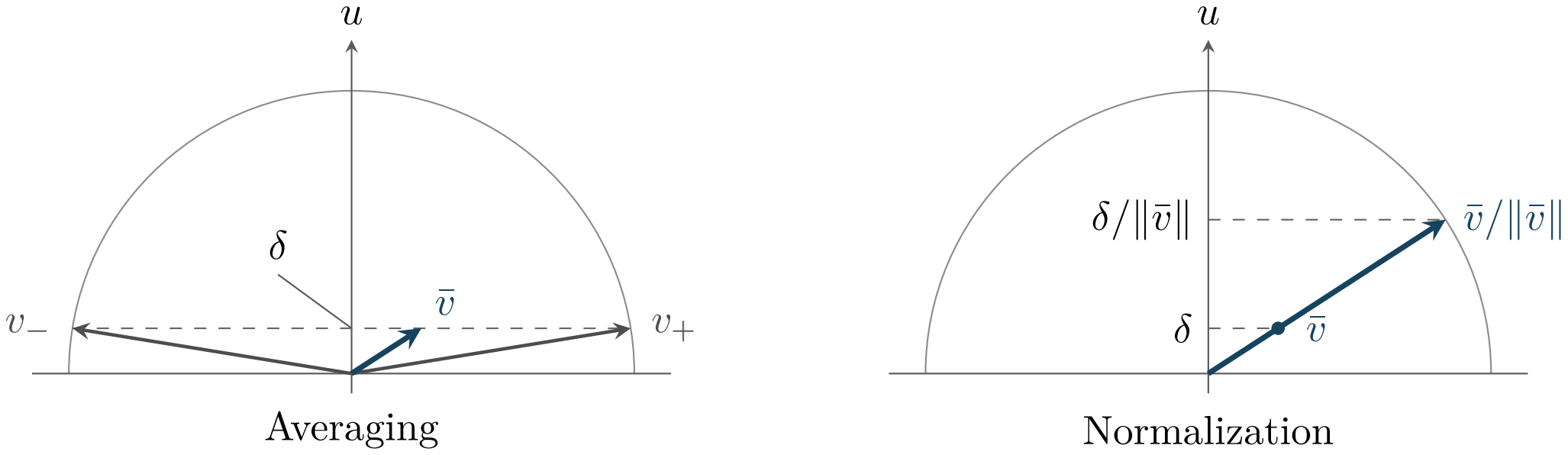
\begin{figure}[H]
\centering
\begin{tikzpicture}[x=2.45cm,y=2.45cm,>=stealth,font=\small,
  axis/.style={black!65,thin},
  original/.style={->,black!70,line width=.85pt},
  mean/.style={->,navy,line width=1.35pt},
  guide/.style={dashed,thin,black!60}]
\pgfmathsetmacro{\heightv}{.16}
\pgfmathsetmacro{\widthv}{sqrt(1-\heightv*\heightv)}
\pgfmathsetmacro{\avx}{\widthv/4}
\pgfmathsetmacro{\len}{sqrt(\avx*\avx+\heightv*\heightv)}
\pgfmathsetmacro{\ex}{\avx/\len}
\pgfmathsetmacro{\ey}{\heightv/\len}
\foreach \offset in {0,3.03}{
  \begin{scope}[shift={(\offset,0)}]
  \draw[black!45] (1,0) arc (0:180:1);
  \draw[axis] (-1.13,0)--(1.13,0);
  \draw[axis,->] (0,-.07)--(0,1.18) node[above=0pt,black] {$u$};
  \end{scope}
}
\draw[guide] (-\widthv,\heightv)--(\widthv,\heightv);
\draw[original] (0,0)--(-\widthv,\heightv) node[left=1pt] {$v_-$};
\draw[original] (0,0)--(\widthv,\heightv) node[right=1pt] {$v_+$};
\draw[mean] (0,0)--(\avx,\heightv) node[above right=-1pt] {$\bar v$};
\draw[axis] (0,\heightv)--(-.26,.35) node[above,black] {$\delta$};
\node at (0,-.20) {Averaging};
\begin{scope}[shift={(3.03,0)}]
\draw[guide] (0,\heightv) node[left,black] {$\delta$}--(\avx,\heightv);
\draw[guide] (0,\ey) node[left,black] {$\delta/\norm{\bar v}$}--(\ex,\ey);
\draw[mean] (0,0)--(\ex,\ey) node[right] {$\bar v/\norm{\bar v}$};
\fill[navy] (\avx,\heightv) circle (1.65pt) node[right=3pt] {$\bar v$};
\node at (0,-.20) {Normalization};
\end{scope}
\end{tikzpicture}
\caption{The weighted average $\bar v=(3v_-+5v_+)/8$ keeps the common
component $\delta$ along $u$ and only a quarter of the transverse
component of $v_+$. Normalization multiplies the overlap by $1/\norm{\bar v}$.}
\label{fig:directions}
\end{figure}
\endgroup

%% file: contractions.tex
\subsection{From the Langevin force to exact tensor queries}\label{sec:diagonal}

We can collect the same bias by querying the tensor directly.
Write $Y_{\rm sc}=Y/\sqrt N$ and $G_{\rm sc}=G/\sqrt N$.
Leaving one slot of a tensor free gives a vector, and leaving two
free gives a matrix. For a unit vector $v$,
\[
 Y_{\rm sc}(v,v,\cdot)=\lambda\ip uv^2u+G_{\rm sc}(v,v,\cdot).
\]
The tensor drift of $X_t/\sqrt N$ at $v$ is
$3b(I-vv^\top)Y_{\rm sc}(v,v,\cdot)$. Consider its spherical average,
as in Das and Schramm \cite[\S2.2]{DS2}. For fixed $Y$ and a uniform
unit vector $V$,
\[
 \E_V[(I-VV^\top)Y_{\rm sc}(V,V,\cdot)]
  =\frac{N-1}{N+2}\,\frac1N\sum_{i=1}^N Y_{\rm sc}(e_i,e_i,\cdot),
\]
where $e_i$ are the coordinate vectors. Indeed, $\E VV^\top=I/N$ gives
$\E_V Y_{\rm sc}(V,V,\cdot)=N^{-1}\sum_i Y_{\rm sc}(e_i,e_i,\cdot)$.
In $\E_V[VY_{\rm sc}(V,V,V)]$, each of the three pairings in the
spherical fourth moment contributes $1/(N+2)$ times this vector by symmetry.
Thus the full spherical average can be evaluated using just $N$
diagonal queries. The identity holds for uniform directions, whereas the
diffusion averages positions along a path that depends on $Y$.

For a uniformly random spike we can use just the first $d$ diagonal
queries. Let $s^{(d)}=\sum_{i=1}^d Y(e_i,e_i,\cdot)$ be their sum and
$s_G^{(d)}$ the same sum for $G$. The corresponding averages of the
scaled contractions are
\[
 a^{(d)}=\frac{s^{(d)}}{d\sqrt N}
   =\frac{\lambda}{d}\Big(\sum_{i=1}^d u_i^2\Big)u+g^{(d)},\qquad
 g^{(d)}=\frac{s_G^{(d)}}{d\sqrt N}.
\]
For $p_*\ll d\le N$, the coefficient of $u$ is asymptotic to
$\lambda/N$, while $\norm{g^{(d)}}$ is asymptotic to $1/\sqrt{3d}$.
The projection of $g^{(d)}$ onto $u$ is smaller still, of order
$1/\sqrt{Nd}$ in probability. Consequently the direction
$r=a^{(d)}/\norm{a^{(d)}}$ satisfies
\[
 \ip ur=(\sqrt3+o_{\Prob}(1))\frac{\lambda\sqrt d}{N}.
\]
This is the same square-root gain as for the time average.
Anandkumar et al.\ \cite[Alg.~1]{ADGM} initialize with the full trace
vector. We need only a fraction of order $M_*/N$, which vanishes
when $\lambda/N^{1/4}\to\infty$.

\begin{procedure}{Recovery from a partial trace and matrix power iteration}\label{alg:trace}
\item Take $d=\lfloor A_{\rm tr} M_*\rfloor$ for a large constant $A_{\rm tr}$. Ask for
$Y(e_i,e_i,\cdot)$ for $1\le i\le d$ and set $r=s^{(d)}/\norm{s^{(d)}}$.
\item Draw an independent uniform unit vector $v$. Repeat
$\lceil\log_2 N\rceil$ times, replacing $v$ by $Y(r,v,\cdot)$
normalized to unit length.
\item Return the unit vector in the direction of $Y(v,v,\cdot)$.
\end{procedure}

Fixing one input at $r$ makes step 2 power iteration on the matrix
\[
 Y_{\rm sc}(r,\cdot,\cdot)
   =\lambda\ip ur\,uu^\top+G_{\rm sc}(r,\cdot,\cdot).
\]
The signal eigenvalue approaches $\sqrt{3A_{\rm tr}}$, while the noise has
bounded operator norm simultaneously for every unit $r$. Choosing
$A_{\rm tr}$ large and then $C_0$ large enough that $d\le N/2$ gives a
spectral gap even though $r$ depends on the noise. Power iteration
gives constant absolute correlation. Now $Y_{\rm sc}(v,v,\cdot)$ has bounded noise
norm and a positive signal coefficient $\lambda\ip uv^2$ tending to
infinity. The last query therefore also recovers the sign.

If a vector to be normalized vanishes, use a fixed unit vector.
The total is $d+O(\log N)=O(M_*)$ queries since $M_*\gg\log^2 N$. With an explicitly stored tensor
one can form the matrix once and reuse it for a total of $O(N^3)$
arithmetic operations. Section~\ref{sec:applications} gives another
construction with the same arithmetic bound even when each
contraction is evaluated separately. The time in
Algorithm~\ref{alg:path} measures physical diffusion time.

%% file: scales.tex
\subsubsection*{How much can one learn before recovery?}

Take a uniform spike and $1\le\lambda=o(\sqrt{N/\log N})$. Fix
small $b>0$ and $D>0$. Allow up to $N^D$ outputs and $N^D$ resets
at deterministic times. For $T\le c_b\min(N,M_*)$, Corollary~\ref{cor:profile}
bounds the largest absolute overlap with high probability by
\[
 O_{b,D}\left(\sqrt{\frac{\log N}{N}}+\frac{\lambda\sqrt{T}}{N}\right).
\]
For $d\le c\min(N,M_*)$ exact queries replace $T$ by $d$.
Even without data, $\lfloor N^D\rfloor$ independent uniform directions
give a maximum of order $\sqrt{D\log N/N}$, though the list alone
cannot identify its best entry. Once the budget exceeds $p_*\log N$
by a diverging factor in these ranges, a single normalized average or
partial trace attains the second term up to constants, with positive sign.

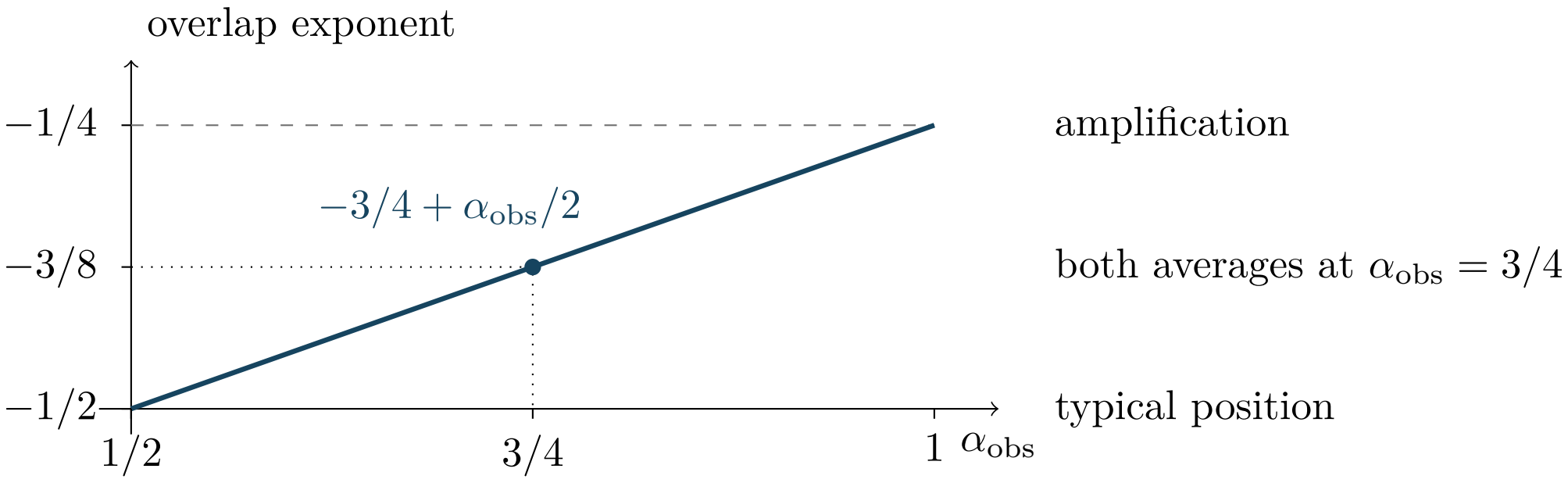
\begin{figure}[H]
\centering
\begin{tikzpicture}[x=6.8cm,y=2.4cm,font=\small]
\draw[->] (0,-.09)--(0,1.23) node[above right] {overlap exponent};
\draw[->] (-.04,0)--(1.08,0) node[below=2pt] {$\alpha_{\rm obs}$};
\draw[dashed,black!55] (0,1)--(1,1);
\draw[dotted] (0,.5)--(.5,.5)--(.5,0);
\draw[very thick,navy] (0,0)--(1,1);
\fill[navy] (.5,.5) circle (2pt);
\node[above left,navy] at (.58,.58) {$-3/4+\alpha_{\rm obs}/2$};
\foreach \x/\a in {0/{1/2},.5/{3/4},1/{1}}{
 \draw (\x,0)--(\x,-.035) node[below] {$\a$};}
\foreach \y/\a in {0/{-1/2},.5/{-3/8},1/{-1/4}}{
 \draw (0,\y)--(-.012,\y) node[left=2pt] {$\a$};}
\node[anchor=west] at (1.13,1) {amplification};
\node[anchor=west] at (1.13,.5) {both averages at $\alpha_{\rm obs}=3/4$};
\node[anchor=west] at (1.13,0) {typical position};
\end{tikzpicture}
\caption{At $\lambda=CN^{1/4}$ the time average after $T=N^{\alpha_{\rm obs}}$
and the partial trace after $d=N^{\alpha_{\rm obs}}$ queries have the same overlap
exponent for $1/2<\alpha_{\rm obs}<1$. At $\alpha_{\rm obs}=1$ the constants matter for amplification.}
\label{fig:scales}
\end{figure}

For example, at $\lambda=C N^{1/4}$ a particle at time $N^{3/4}$
has typical overlap $N^{-1/2}$. Both averages reach order $N^{-3/8}$
on this budget, still short of $N^{-1/4}$ (Figure~\ref{fig:scales}).

%% file: loweroverview.tex
\subsection{Proof idea for the two lower bounds}\label{sec:loweridea}

Suppose $\lambda$ satisfies the assumptions of our main result.
Remove the signal but still draw $u$ uniformly.
In this \emph{null experiment}, conditional on the observations and
the observer's random choices, the output $v$ is fixed and $u$ is
still uniform. The event $|\ip uv|>1/\lambda$ puts $u$ in one of
two spherical caps of probability $\exp[-\Theta(N/\lambda^2)]$.
How much can adding the signal increase this probability?

\subsubsection*{How much of the tensor has been measured?}
Write $W$ for the array before symmetrization. Under the null its
entries are independent standard Gaussians and $Y=\mathrm{Sym}\, W$,
where $\mathrm{Sym}$ averages over permutations. An exact query gives
linear measurements of $W$. Conditional on the answers already
received, the next measurement directions are known, so we can
remove all components measured earlier. For a diffusion, once the
path is specified, its drift is linear in $W$ apart from the known
curvature term. The log likelihood of the path is therefore quadratic
in $W$. A reset determined by the record contributes no further
observation.

In both cases the conditional law of $W$ under the null is Gaussian
with mean $g$ and covariance $I-M$. The positive operator $M$ measures
the variance removed by the observations. The record depends on $W$ only through
its symmetric part, so $M$ vanishes on the orthogonal complement.
For a candidate direction $u$, the mean shift of the raw array is
$\theta=\theta(u)=\lambda\sqrt N\,u^{\otimes3}$. The likelihood ratio
for the record at this shift is
\[
 L(\theta(u))=\exp\{\ip\theta g-\tfrac12\ip\theta{M\theta}\}.
\]
This follows by conditioning the Gaussian density ratio for $W$ on
the record. To estimate the penalty, fix the record and average over
$u$. Write a standard Gaussian as the product of its independent
radius and direction. Dividing its sixth moment by the sixth radial
moment $N(N+2)(N+4)$ gives the spherical moment. Of the Gaussian
pairings, six join all three indices across the two copies of
$u^{\otimes3}$ in $\ip\theta{M\theta}$.
Each gives the same trace because $M$ acts on symmetric tensors.
The other nine pair two indices inside each copy, leaving one index
to join across. Writing $S_v=\mathrm{Sym}(v\otimes I_N)$ gives
\[
 \E_u\ip\theta{M\theta}
 =\frac{\lambda^2}{(N+2)(N+4)}
   \left(6\operatorname{tr}M+9\sum_{i=1}^N\ip{S_{e_i}}{MS_{e_i}}\right).
\]
The second term has a familiar interpretation.
$\ip W{S_v}=\sum_i Y(e_i,e_i,v)=\ip{s^{(N)}}v$ tests the full trace vector
whose partial sum we used in Algorithm~\ref{alg:trace}.
This explains why Section~\ref{sec:info} controls two quantities.
Their sum satisfies the deterministic bound
\[
 \frac{\operatorname{tr}M}{N}
 +\sup_{\norm v=1}\ip{S_v}{MS_v}
 \ \le\
 \begin{cases}
    4b^2T & \text{for a path of duration $T$, including resets},\\
    3d & \text{for $d$ adaptive vector queries}.
 \end{cases}
\]
Since the cubic term has mean zero over $u$, the mean of $-\log L(\theta(u))$
is at most a constant times $\lambda^2/N$ per unit of $b^2T$ or per
query. Comparing with the cap exponent $N/\lambda^2$ gives the
prediction $(N/\lambda^2)/(\lambda^2/N)=M_*$.

\subsubsection*{How can a rare direction become likely?}
The mean of $-\log L$ alone cannot control a rare event. For example,
mix the null law in equal proportions with that law conditioned on
the event. The mixture gives the event probability at least $1/2$.
Yet its density relative to the null is everywhere at least $1/2$,
so the mean negative log density is at most $\log 2$.

The difficulty is that an observer can concentrate measurements on
a few directions. For instance, queries with one input always equal
to $v$ probe the same matrix slice $Y(v,\cdot,\cdot)$. We rank the
slices by the variance removed in them, divided by $N$. These scores
form a quadratic form of trace $\operatorname{tr}M/N$. With a budget
of $c p_*^2$, at most $O(c p_*)$ orthogonal directions can have score
above a fixed multiple of $p_*$. Take the span of the corresponding
eigenvectors. At a fixed null record, the mean squared projection of
$u$ onto this span is its dimension divided by $N$, at most
$O(c/\lambda^2)$.

Fixing the spike coordinates in this span makes the part of the
cubic score with one factor in the span and two outside it quadratic
in the remaining coordinates. That term can dwarf the cap exponent.
We absorb it into a change in covariance of a centered Gaussian and
use its direction for comparison. As long as the spike projection is
small, the covariance stays close to the identity and the cap
probabilities remain exponentially small.

Section~\ref{sec:power} monitors both the spike projection and the
error in this likelihood comparison. At the first crossing of either
threshold the error is still small enough to preserve the exponential
bound. The crossing depends on the hidden spike. To justify changing
measure, we test separately at times chosen from the observations
alone and sum the bounds for a first crossing. The exponential decay
absorbs the polynomial number of tests and outputs. This is the
common argument in Theorem~\ref{thm:experiment}, applied to paths and
queries in Section~\ref{sec:applications}.

%% file: prior.tex
\subsection{Related work}

\subsubsection*{At what signal strength is recovery possible?}
The spiked tensor model of Montanari and Richard \cite{MR} separates
a statistical question from a computational one. Maximizing the
cubic form can detect the direction at sufficiently large constant
signal strength. Indeed, over unit vectors the noise is uniformly
$O(\sqrt N)$ with high probability, whereas the value of the signal at
$u$ is $\lambda\sqrt N$. Comparing the maximum with the value at $u$
gives positive correlation for large enough $\lambda$. The question
is how much of this advantage an efficient algorithm can exploit.

The benchmark $\lambda\asymp N^{1/4}$ comes from spectral methods.
Donoho and Feldman \cite[Thms.~2.1, 3.1 and 4.1]{DF} analyze independent
entries. For balanced cubic tensors with signal amplitude $CN^{3/4}$,
unfolding and their partial trace \emph{matrix} yield limiting squared
cosines $(1-C^{-4})_+$ when the three signal factors coincide.
A power sweep from unfolding estimates gives asymptotic unit absolute
cosine for fixed $C>1$. Given our full symmetric observation, one
can add independent standard Gaussian noise on the orthogonal
complement of the symmetric tensors to obtain their independent-entry
model. The sharp constants refer to this independent-entry experiment.

The spectral construction also explains the role of the trace in
Algorithm~\ref{alg:trace}. For slices $Y_i=Y(e_i,\cdot,\cdot)$ the
matrix of Hopkins et al.\ \cite[Alg.~6.2]{HSSS}, analyzed in
\cite[Eq.~(15)]{DF}, is $\sum_i\operatorname{tr}(Y_i)Y_i$. On a
symmetric tensor this is exactly
\[
 Y(s^{(N)},\cdot,\cdot),\qquad s^{(N)}=\sum_jY(e_j,e_j,\cdot),
\]
since $(s^{(N)})_i=\operatorname{tr}(Y_i)$. Our algorithm replaces $s^{(N)}$ by a
partial sum, normalizes it and accesses the resulting matrix by
vector products. The lower bound shows how many queries are necessary
even when the algorithm can choose both inputs adaptively.

\subsubsection*{What can one learn from local motion?}
From a typical random position the initial signal drift in the overlap
is of order $\lambda/N$, while the restoring drift has size of order
$1/\sqrt N$. This suggests the larger scale $\lambda\asymp\sqrt N$
for a particle to move directly toward the spike. Ben Arous, Gheissari
and Jagannath \cite[Thm.~2.1]{BGJ} prove recovery to any fixed accuracy
for $\lambda=N^a$, $a>1/2$, starting uniformly on the positive
hemisphere. Their lower bound below this scale uses a different
initial law. For $a<1/2$, starting from the noise Gibbs measure
restricted to that hemisphere, they bound the probability of hitting
$2N^{-1/2+\eta}$ by time $e^{cN^\eta}$ for small fixed $\eta>0$
\cite[Thm.~2.10, \S7.3]{BGJ}. Their inverse temperature is $2b$ and
one of their time units equals two here.

Even a full noise Gibbs draw, which
is uniform after averaging over the noise, depends on the tensor that
drives the path. Similarly, Bandeira, Maillard, Nickl and Wang
\cite[Def.~2.2, Props.~2.6, 2.9, Rem.~2.10]{BMNW} start from the
posterior conditioned on signed overlap $m\le s$ in the cubic example.
For a target $m>t>s$ the barrier argument requires that no jump
can skip the strip $s<m\le t$. Our two particles must start
independently of the tensor for the comparison to answer the question
posed here. Theorem~\ref{thm:basic} gives that result under the
schedule restriction \eqref{eq:window}.

\subsubsection*{How can averaging reach the spectral scale?}
Biroli, Cammarota and Ricci-Tersenghi \cite[p.~9 and SM3]{BCR}
propose averaging gradients at different points of a common landscape.
For $R$ replicas in the cubic case they predict
$\lambda\asymp N^{1/2}R^{-1/4}$ up to saturation near $R=N$.
Solving for $R$ gives $N^2/\lambda^4$. This is an early prediction of
the same power law. Here we prove matching bounds for two different
resources, the duration of a single path and the number of adaptive
contractions.

Wei, Damian and Lee \cite[Thm.~2, Cor.~1, Lem.~3]{WDL} compare
their averaging phase with Brownian motion. Translating their unit
sphere and empirical tensor to our convention gives sample size
$n=N\lambda^2$, inverse temperature $\varepsilon/(N\lambda)$ with
$\varepsilon=o(1)$ and duration $\gtrsim N^4/\varepsilon^2$.
They study fixed accuracy from averaging at $n\gtrsim N^2$. At
$n\asymp N^{3/2}$ they use fresh samples for amplification.

Das and Schramm \cite{DS1,DS2} show how to use a single tensor in
both phases. On the cube they take the sign of the average. On the
sphere they take its direction for odd orders. To analyze a restart
that depends on the very same noise, they solve Poisson equations
at high temperature, isolate a Gaussian linear component and compare
stopped paths by a change of law \cite[\S\S4--6]{DS2}. Our comparison
with the path without the signal works at a fixed small inverse
temperature and gives the shorter averaging interval in
Table~\ref{tab:prior}.

\begin{table}[H]
\centering\small
\setlength{\tabcolsep}{4pt}
\begin{tabular}{@{}llll@{}}
\toprule
Procedure & Initial inverse temperature & Averaging time & Time after reset\\
\midrule
Cube \cite[Thm.~6.1]{DS1} & $\asymp\lambda^{-1}N^{-3/2-\vartheta}$ &
$\asymp N^{6+4\vartheta}$ & $\log N$\\
Sphere \cite[Thm.~6.1]{DS2} & $\asymp\lambda^{-1}N^{-1-\vartheta}$ &
$\asymp N^{4+4\vartheta}$ & $O(1)$\\
Theorem~\ref{thm:fast} & Small fixed $b$ & $K N/C^4$ & $1/b$\\
\bottomrule
\end{tabular}
\caption{Strong recovery for $\lambda=CN^{1/4}$ and fixed $0<\vartheta<1$.
Take $C$ sufficiently large after fixing the second inverse temperature.
The last column counts time from the reset. The cube uses Gibbs exponent $\beta H$,
the sphere $2\beta H$. The first two procedures permit any fixed
positive second inverse temperature. The last row keeps $b$ fixed
throughout.}\label{tab:prior}
\end{table}
Das and Schramm obtain persistent positive recovery with stretched
exponentially small failure probability, of order at most
$e^{-\Omega(\sqrt N)}$ in their cubic spherical theorem.
Our guarantee is convergence in probability.

More generally, for fixed odd $k\ge3$ and fixed second inverse
temperature $b_2>0$, Das and Schramm \cite[Thm.~6.1]{DS2} take
$\lambda\ge C_{b_2,k}N^{(k-2)/4}$,
$\beta_0\asymp_k\lambda^{-1}N^{-(k-1)/2-\vartheta}$ and
$T_{\rm av}\asymp_k N^{2k-2+4\vartheta}$, with sufficiently small
and large prefactors, respectively. After constant time from the
reset their overlap stays above $1-N^{-\eta}$ through any prescribed
polynomial horizon, with failure probability at most
$\exp(-c_{b_2,k} N^{\min(1/2,1-2\eta)})$ for fixed
$0<\eta<\min(1/2,(k-2)/4)$. At the same threshold order,
Theorem~\ref{thm:fast} uses averaging time of order $N^{(k-1)/2}$
and requires a small fixed first inverse temperature.

Das and Schramm \cite[\S1.3]{DS1} ask whether changing temperature
alone suffices on the cube. Our uninterrupted comparison answers the
spherical question for the schedules in Theorem~\ref{thm:basic}.
Section~\ref{sec:extensions} treats further schedules and observations
at discrete times. Unrestricted annealing remains open.

\subsubsection*{What counts as a query?}
In the matrix setting, Simchowitz, El Alaoui and Recht
\cite[Obs.~3.1]{SAR} exploit the fact that a new query reveals only
measurements outside the previously observed span. We use this
principle to embed tensor contractions in the same Gaussian experiment
as the path. In particular, we must account for trace directions even
when the total dimension of the measured span is small.

Dudeja and Hsu \cite[Defs.~1--3, Thm.~4(3)]{DH} show a
superpolynomial statistical query requirement for symmetric cubic
signals at effective sample size $n\lesssim N^{2-\delta}$, for fixed
$0<\delta<1$. Here $n=N\lambda^2$ converts an independent-entry
empirical mean to the scale of $Y$ after symmetrization. Their
oracle approximates scalar expectations within a tolerance.
A contraction returns a vector exactly, with the same noise reused
at every call.

%% file: comparison.tex
\section{Confinement by comparison with a null trajectory}\label{sec:comparison}

We draw the noise tensor $G$ once and use it throughout the trajectory.
For $x\in S_N$ write $h(x)=\ip u{F(x)}/\sqrt N$ for the component
of the noise force along $u$, scaled by $1/\sqrt N$. Projecting
\eqref{eq:sde} onto $u/\sqrt N$ gives the evolution of $m_t=m(X_t)$,
\begin{align}
 \dd m_t&=\big[3\beta(t)\lambda m_t^2(1-m_t^2)-\alpha m_t+
             \beta(t)h(X_t)\big]\dd t+\dd M_t^m,\label{eq:overlap}\\
 \dd\langle M^m\rangle_t&=(1-m_t^2)\dd t/N,\qquad
 \dd M_t^m=N^{-1/2}\ip{Q_{X_t}u}{\dd B_t}.\nonumber
\end{align}
At a fixed point $x$, $h(x)$ is a centered Gaussian because it is
linear in $G$. But the same tensor has influenced the particle's
motion up to time $t$. Knowing where the particle is can therefore
tell us something about $G$, so we cannot apply the Gaussian tail
bound for a fixed $x$ directly to $h(X_t)$.

We remove the signal and let a second particle $Z$ evolve in the same
field $F$. Its position also depends on $G$, but removing the signal
restores rotational symmetry. We use this symmetry to control $h(Z_t)$
and a Lipschitz bound on $F$ to compare the two paths.

To bound $F$ uniformly, we control the supremum $\|G\|_{\rm inj}$
of $|G(v,w,z)|$ over all triples of unit vectors. We can estimate
this supremum by checking finitely many triples. Fix a maximal set
$\mathcal N$ of unit vectors with pairwise distances greater than $1/6$.
By maximality, every unit vector lies within $1/6$ of a point of
$\mathcal N$. Such a set is called a $1/6$-net. The balls of radius
$1/12$ centered at its points are disjoint and lie in the ball of
radius $13/12$ about the origin. Comparing volumes gives
$|\mathcal N|\le (13/12)^N/(1/12)^N=13^N$.

Choose a maximizing triple $v,w,z$ and net points $v',w',z'$ within
$1/6$ of the respective vectors. Replacing one argument at a time gives
\[
 \begin{aligned}
 G(v,w,z)-G(v',w',z')
   &=G(v-v',w,z)+G(v',w-w',z)\\
   &\quad+G(v',w',z-z').
 \end{aligned}
\]
By multilinearity each term has absolute value at most
$\|G\|_{\rm inj}/6$. Thus the maximum over net triples is at least
$(1-3/6)\|G\|_{\rm inj}=\|G\|_{\rm inj}/2$.
For each fixed triple the contraction is centered Gaussian with
variance at most one, since symmetrization averages Gaussian variables
of variance one. A union bound over at most $13^{3N}$ triples gives
\[
 \Prob\big(\|G\|_{\rm inj}>K_{\rm inj}\sqrt N\big)
 \le 2\cdot 13^{3N}e^{-K_{\rm inj}^2N/8}\le e^{-cN}
\]
for a sufficiently large absolute $K_{\rm inj}$. Write
$\mathcal G=\{\|G\|_{\rm inj}\le K_{\rm inj}\sqrt N\}$ for the
resulting rotation-invariant event.
On $\mathcal G$, for an absolute $L\ge1$,
\begin{equation}\label{eq:field}
 \norm{F}_\infty\le L\sqrt N,\qquad \Lip(F)\le L
\end{equation}
in chord distance. Use $\norm{\nabla H_0}\le3K_{\rm inj}\sqrt N$ and
$\norm{\nabla^2 H_0}\le6K_{\rm inj}$ on the solid ball together with
$\norm{Q_x-Q_z}_{\rm op}\le2\norm{x-z}/\sqrt N$.
The same product rule gives $\norm{D^2F}_{\rm op}\le K/\sqrt N$
for the ambient polynomial extension.

\begin{lemma}[Projections of a null trajectory]\label{lem:null}
Suppose $(G,Z_0)$ is jointly rotation invariant and independent of
the future Brownian driver. Put $U=T+\int_0^T\beta(t)\dd t$. For
$0<r\le1$ the probability that $\mathcal G$ holds and either
$|m(Z)|$ or $|h(Z)|$ exceeds $r$ by time $T$ is at most
$K(1+U)e^{-cNr^2}$, with absolute constants.
\end{lemma}
\begin{proof}
Since future Brownian increments are fresh, rotating the initial
pair and the driver rotates the whole null trajectory. Thus each
$Z_t$ is uniform and $F(Z_t)$ is rotation invariant under the joint
law, even conditional on $\mathcal G$. The start may depend on $G$.
For example, in Section~\ref{sec:fast} we will start a new comparison
path in the direction of the preceding null average, which is computed
using that same $G$.

For $V_t=Z_t$ or $F(Z_t)$, let $A_t$ be its ambient It\^o drift.
On $\mathcal G$, $\norm{A_t}\le K(1+\beta(t))\sqrt N$ by the
derivative bounds above, and the noise coefficient has operator
norm at most $K$. At each deterministic time $A_t$ also transforms
equivariantly. For the two scaled projections
\[
 s_t^V=\frac{\ip u{V_t}}{\sqrt N},\qquad
 s_t^A=\frac{\ip u{A_t}}{(1+\beta(t))\sqrt N},
\]
the spherical cap bound gives
$\E[\1_{\mathcal G}e^{cN s^2}]\le K$ for both $s=s_t^V$ and $s=s_t^A$.
Divide time into blocks of mass at most one for the measure
$(1+\beta(t))\dd t$. The choice of measure absorbs rapid changes
in drift speed. On each block the same exponential moment bound
holds for $\int|\ip u{A_t}|\dd t/\sqrt N$ by Jensen, adding any
missing mass at zero. The projected martingale has bracket increment
at most $K/N$ there on the initial event $\mathcal G$. Bound its
maximum by the exponential martingale inequality, add the drift
and the block's initial value, and sum over at most $1+U$ blocks.
\end{proof}

\subsection{Rotating the noise to control distance}
Write $\Delta_{XZ}=X-Z$ for the chord vector, $D=\norm{\Delta_{XZ}}^2$
for its squared length and $q=\ip XZ/N$ for the cosine of the angle
between the two positions. Let $V_X,V_Z$ denote any tangent drifts
excluding curvature. Despite
identical Brownian increments, the noise terms $Q_X\dd B$ and
$Q_Z\dd B$ generally differ because each particle projects the
increment onto its own tangent space.
Indeed $\norm{Q_X-Q_Z}_{\rm F}^2=2(1-q^2)$ and
$(Q_X-Q_Z)\Delta_{XZ}=-(1-q)(X+Z)$, so
\begin{align*}
 \dd D&=\big[2\ip{\Delta_{XZ}}{V_X-V_Z}-2\alpha D+2(1-q^2)\big]\dd t+\dd M^D,\\
 \dd M^D&=2\ip{(Q_X-Q_Z)\Delta_{XZ}}{\dd B},\qquad
 \dd\langle M^D\rangle=2(1+q)D^2\dd t/N .
\end{align*}

To eliminate the martingale term in $D$, we use parallel transport
along the shorter great-circle arc from $X$ to $Z$. This makes the
difference between the two tangent noise increments perpendicular
to the chord $X-Z$ (compare the Brownian construction in
\cite[\S4]{PP}). Until the paths reach antipodal points, we drive
$Z$ by $O\dd B$, where
\[
 A_{XZ}=(ZX^\top-XZ^\top)/N,\qquad O=I+A_{XZ}+A_{XZ}^2/(1+q).
\]
This is the plane rotation sending $X$ to $Z$, equal to the identity
off their span and at coincidence. It is smooth away from antipodes.
We can switch to identical noise after any comparison stop, usually
at or before $q=-1/2$. Theorem~\ref{thm:buffers} uses its own
stopping rule, allowing $q<-1/2$. By L\'evy's characterization
the rotated driver is Brownian in the joint filtration, in particular
independent of the initial variables including $G$.

Since $Q_Z O=OQ_X$, the noise difference acts only on the tangent
direction in the rotation plane. For $-1<q<1$ this unit tangent
points along $Z-qX$ and rotates to the one along $qZ-X$. Their
difference is parallel to $X+Z$ and has squared norm $2(1-q)=D/N$.
Since $X+Z$ is perpendicular to the chord $\Delta_{XZ}$, the martingale
term in $D$ vanishes. With $R=\sqrt D$ this gives the
\emph{parallel transport identity} and the resulting comparison
between planted and null paths
\begin{equation}\label{eq:parallel}
 \begin{aligned}
 \tfrac12 D'&=\ip{\Delta_{XZ}}{V_X-V_Z}-\frac{N-2}{2N}D,\\
 R'&\le (L\beta-\kappa)R+3\beta\lambda\sqrt N\,m(X)^2,
 \qquad \kappa=1/4 .
 \end{aligned}
\end{equation}
The equality holds for any tangent drifts. In the second line
$X$ is planted and $Z$ is null, both at the same $\beta$. It follows
on $\mathcal G$ from \eqref{eq:field} and $(N-2)/(2N)\ge1/4$ for
$N\ge4$. At zeros of $R$ use the integrated inequality obtained
by regularizing with $\sqrt{D+\delta}$ and sending $\delta\downarrow0$.

In particular, on $\mathcal G$ two null paths at constant $b$
with $Lb\le1/8$ contract by a factor $e^{-t/8}$. For any nonantipodal pair this
precludes reaching antipodes. The corresponding Lipschitz bounds
for expectations extend to antipodal starting points by continuity.

\begin{proof}[Proof of Theorem~\ref{thm:basic}]
Take $b_*\le1/(8(L+1))$. Condition \eqref{eq:window} bounds
$\int_s^t(L\beta-\kappa)\le LA-(t-s)/8$. Thus, summing over unit
intervals backwards from $t$,
\[
 \int_0^t\beta(s)e^{\int_s^t(L\beta-\kappa)}\dd s
 \le e^{LA}(A+b_*)\sum_{j\ge0}e^{-j/8}=:K_A .
\]
Start the two paths together and stop at $|m(X)|\ge2r$ or
$q\le-1/2$. On $\mathcal G$, \eqref{eq:parallel} gives
$R/\sqrt N\le12 K_A\lambda r^2$ through this stop.
Take $r=M_0\sqrt{\log N/N}$. By Lemma~\ref{lem:null} and
$U\le (1+b_*)N^d+A$, we have $\mathcal G$ and
$\sup|m(Z)|\le r$ except with probability at most $N^{-p}$
for large enough $M_0$. On this event the distance bound is $o(r)$.
Since $|m(X)-m(Z)|\le R/\sqrt N$, neither stop occurs.

\emph{A wider tube for longer times.}
The comparison only requires $12K_A\lambda r<1$. Suppose
$\lambda\to\infty$, $N/\lambda^2\gg\log N$ and
\eqref{eq:window} holds with $T=\exp(c_A N/\lambda^2)$
in place of $N^d$.
Take $r=c'_A/\lambda$ with $12K_A c'_A<1$. By Lemma~\ref{lem:null}
the exceptional probability is at most
\[
 e^{-cN}+K\big(1+A+(1+b_*)T\big)e^{-c(c'_A)^2 N/\lambda^2}=o(1)
\]
if $0<c_A<c(c'_A)^2$. Thus $|m(X)|\le2c'_A/\lambda$ throughout
with high probability.
At $\lambda=C N^{1/4}$ this excludes any fixed absolute overlap
through $\exp(c_A\sqrt N/C^2)$.
\end{proof}

%% file: fast.tex
\section{The averaging time for a single restart}\label{sec:fast}
Theorem~\ref{thm:basic} shows that the particle stays near the
equator. Even there, the signal gives the particle a small bias
toward larger signed overlap. In the cubic model, the signal contributes
$3b\lambda m^2(1-m^2)$ to the overlap drift at inverse temperature
$b$. This term vanishes at the equator and takes the same positive
value at $m$ and $-m$ for $0<m<1$. Thus excursions on opposite sides
of the equator reinforce each other when we average the signal drift.

To measure how this bias affects the time average of the positions,
we compare it with the average of a null trajectory driven by
parallel noise. The null average can depend
strongly on the tensor. Its joint rotation symmetry with the tensor
will let us use it again in the amplification phase.

Under the cubic signal assumptions below, recovery at small fixed
$b$ has two stages. With high probability,
\[
   T=K N^2/\lambda^4
   \quad\Longrightarrow\quad
   \ip ue\asymp 1/\lambda
   \quad\xrightarrow{\ \text{restart and run for }1/b\ }\quad
   m(X^{\rm res}_{T+1/b})=1-o(1).
\]
The normalized average supplies the initial positive overlap, and
the dynamics after the restart amplify it to strong recovery.

This argument works for every fixed odd order $k\ge3$. Take
$Y=G+\lambda N^{-(k-1)/2}(x^\star)^{\otimes k}$ and
$H=N^{-(k-1)/2}\ip Y{x^{\otimes k}}$ with an order-$k$ noise tensor.
Then $H-H_0=N\lambda m^k$, so $km^{k-1}$ replaces $3m^2$ in
the dynamics. Using nets of mesh $1/(2k)$ gives the same field
bounds with constants depending on $k$. Lemma~\ref{lem:null} and
\eqref{eq:parallel} therefore apply with this replacement. The
first-exit argument on $\mathcal G$ gives confinement at radius
$2r$ whenever the null path stays within $r$ and
$\lambda r^{k-2}=o(1)$ under \eqref{eq:window}, with $b_*$
chosen sufficiently small for this $k$.

The signal drift becomes comparable with the linear curvature
drift at overlap of order $\rho=\lambda^{-1/(k-2)}$ for fixed
positive inverse temperature. We therefore aim to restart with a
positive overlap of order $\rho$.
Near the equator $w(X)=\ip uX=\sqrt N m(X)$ is typically of order
one under the null, so the signal force before temperature scaling
has size of order $\delta=\lambda N^{-(k-2)/2}$. As in the cubic calculation of Section~1, balancing
$\delta/\sqrt{N/T}$ with $\rho$ gives the time
$T_0=N(\rho/\delta)^2$ below. For $k=3$ this is precisely
$M_*=N^2/\lambda^4$. After fixing $k$ and small $b$,
we choose a short interval in the second drift clock and a fixed
overlap to reach there. We then choose $K$ sufficiently large for
that amplification and $C_0$ large enough to keep $K T_0$ within
the range of Lemma~\ref{lem:av}.

\begin{theorem}[A single normalized average]\label{thm:fast}
Fix odd $k\ge3$. For all sufficiently small fixed $b>0$ there are
$K,C_0>0$ such that for
\[
 C_0 N^{(k-2)/4}\le\lambda=o\big((N/\log N)^{(k-2)/2}\big),\qquad
 \rho=\lambda^{-1/(k-2)},\qquad
 T_0=N^{k-1}\lambda^{-2(k-1)/(k-2)},
\]
the following conclusions hold.
\begin{enumerate}
\item Run at $b$ for $T=K T_0$. With high probability the normalized
average $e$ has $\ip ue\asymp\rho$. Restart at $\sqrt N e$ and
run at any constant inverse temperature $b_2\ge b$, possibly depending on $N$.
With high probability the overlap is at least $1-2\lambda^{-1/2}$
after $1/b_2$ units of the second phase and remains so through
any polynomial horizon in the clock $b_2t$.
\item With the same schedule and no restart, the absolute overlap
remains $O(\sqrt{\log N/N})$ with high probability over the
entire interval $[0,T+1/b_2]$, and through any polynomial horizon
if $b_2=b$.
\item If $T=o(T_0)$ is positive and deterministic, run at $b$,
restart at the normalized average and continue at $b$. The maximum
absolute overlap over both phases is $o_{\Prob}(\rho)$ for any
polynomial duration of the second phase.
\end{enumerate}
\end{theorem}
At $\lambda=C N^{1/4}$ the cubic averaging time is $K N/C^4$.
Part 3 rules out shorter windows of order $o(T_0)$ for this
average followed by a run at $b$. The lower bound for arbitrary
trajectory statistics in Corollary~\ref{cor:memory} is specific
to the cubic model.
Part 2 follows from the first-exit argument above. Indeed the
second phase adds just one unit of drift time through $1/b_2$, so
\eqref{eq:window} holds with $A=1$. When $b_2=b$ it holds indefinitely.

\subsection{The size of the null average}
Write $A_Z=T^{-1}\int_0^T Z_t\dd t$ for the null average from
$\pi$ at inverse temperature $b$. An upper bound on its norm
will show that the signal remains visible after normalization.
A lower bound will prevent a short window from amplifying an
arbitrarily small displacement through division by a tiny norm.
We therefore estimate both sides, even for deterministic windows
tending to zero. For longer windows we also estimate the power
of $w$ in the signal drift.

\begin{lemma}[Norm and longitudinal moment of a null average]\label{lem:av}
For sufficiently small fixed $b>0$ and deterministic
$0<T\le N^{(k-1)/2}$, with high probability
\[
 c\sqrt{N/(1+T)}\le\norm{A_Z}\le C_1\sqrt{N/(1+T)} .
\]
If also $T\gg\log N$, then
$T^{-1}\int_0^T w(Z_t)^{k-1}\dd t=(k-2)!!+o_{\Prob}(1)$.
\end{lemma}
\begin{proof}
First fix a tensor in $\mathcal G$. We will bound fluctuations of
$A_Z$ by showing how each Brownian increment affects the expected
remaining integral. To control the conditional mean we will then
compare to the equilibrium law $\nu$, whose density against $\pi$
is proportional to $e^{2bH_0}$ by integration by parts.

\paragraph{Fluctuations at fixed tensor.}
For a Lipschitz observable $f$ with values in Euclidean space
let $A_f=T^{-1}\int_0^T f(Z_t)\dd t$ and $l=\Lip(f)$. For every
real 1-Lipschitz $\phi$, null contraction gives
\begin{equation}\label{eq:var}
 \norm{\E[A_f\mid G]-\nu f}\le 16l\sqrt N/T,\qquad
 \Var(\phi(A_f)\mid G)\le l^2(T+2)\min(1,8/T)^2 .
\end{equation}
For the mean, couple to a stationary path from the same tensor.
The difference of the expectations at time $t$ is at most
$2l\sqrt N e^{-t/8}$. For the variance, reveal the path up to
time $s$ and take the conditional expectation of $\phi(A_f)$.
With the accumulated integral fixed, this is a function of $Z_s$
of Lipschitz constant at most
$(l/T)\int_0^{T-s}e^{-v/8}\dd v\le l\min(1,8/T)$.
The bracket rate of this martingale is at most the square of
that bound by It\^o's formula. Its initial variance is bounded
by twice the same square by the spherical Poincar\'e inequality
for $\pi$. For smooth functions the conditional expectation is
smooth in the state and the accumulated integral by smooth
dependence on the initial data. Approximation gives the Lipschitz
case.

For a matching lower bound on fluctuations, we show that the
expected future integral retains a definite dependence on the
current state. Put $U_h(x)=\E_x\int_0^h Z_t\dd t$ at fixed $G$,
and $a_h=(1-e^{-\alpha h})/\alpha$. Solving for the curvature
drift in the null equation and integrating gives
\[
 U_h(x)=a_h x+b\int_0^h a_{h-s}\E_x F(Z_s)\dd s,\qquad
 \Lip(U_h-a_h\,\mathrm{id})\le8bL a_h
\]
by contraction. Take $8bL\le1/2$. Thus $U_h$ separates any two
points by at least $a_h/2$ times their distance. The same lower
bound applies to every singular value of its tangent derivative.

Now the conditional expectation of $T A_Z$ at time $s$ is
$\int_0^s Z_t\dd t+U_{T-s}(Z_s)$. Its initial vector variance
(the sum of coordinate variances) is at least $N a_T^2/4$, by
comparing two independent uniform starts. Its bracket has trace
rate at least $(N-1)a_{T-s}^2/4$ by the derivative bound. Hence
\[
 \E[\norm{A_Z-\E[A_Z\mid G]}^2\mid G]
 \ge\frac{N a_T^2+(N-1)\int_0^T a_h^2\dd h}{4T^2}
 \ge c\,\frac N{1+T}.
\]
Here $a_h\asymp\min(h,1)$. Summing \eqref{eq:var} for the
coordinates gives the reverse bound up to a constant. This
argument covers arbitrarily short averages as well.

\paragraph{Why the time range ends at $N^{(k-1)/2}$.}
The fluctuations decay with time, whereas the equilibrium mean
$\mu=\int x\dd\nu$ depends on the same tensor throughout. Its
linear term at $b=0$ has size of order $b g_N$, where
$g_N=N^{(3-k)/4}$. For fixed $b$ this matches the fluctuation
scale $\sqrt{N/T}$ when $T\asymp N^{(k-1)/2}$.
To bound the full mean at this scale, normalize the partition
function $Z_{\rm eq}$ to have mean one and compare the vector numerator
$P_{\rm eq}$ to its linear term $P_1$. Put
\[
 Z_{\rm eq}=\int e^{2bH_0-2b^2N}\dd\pi,\quad
 P_{\rm eq}=Z_{\rm eq}\mu,\quad P_1=2b\int xH_0(x)\dd\pi(x).
\]
For two independent uniform points of overlap $q$ the covariance
of their fields is $Nq^k$. With $v=4b^2Nq^k$, Gaussian integration
gives
\[
 \E(Z_{\rm eq}-1)^2=\E(e^v-1),\quad
 \E\norm{P_{\rm eq}-P_1}^2=N\E[q(e^v-1-v)],\quad
 \E\norm{P_1}^2=4b^2N^2\E q^{k+1}.
\]
Indeed $\E\ip{P_{\rm eq}}{P_1}=\E\norm{P_1}^2$. The density of $q$ is
proportional to $(1-q^2)^{(N-3)/2}$, so
$\E[|q|^j e^{8b^2Nq^2}]\le C_j N^{-j/2}$ for small $b$.
Since $\E v=0$, the quadratic Taylor remainder bounds the first
two terms by $O(b^4N^{2-k})$ and $O(b^4N^{5/2-k})=o(g_N^2)$,
respectively. The third is asymptotic to $4b^2 k!!\,g_N^2$.
Since $P_1$ is isotropic Gaussian, its squared norm divided by
its mean is distributed as $\chi_N^2/N$. Since $Z_{\rm eq}\to1$ in probability,
with high probability over $G$ both $G\in\mathcal G$ and
$\norm\mu\le Cg_N$ hold.

On this event $\norm{\E[A_Z\mid G]}\le C'\sqrt{N/(1+T)}$.
Indeed $g_N\le\sqrt{N/T}$ throughout the stated range, so use
\eqref{eq:var} for $T\ge1$ and $\norm{A_Z}\le\sqrt N$ for $T<1$.
Conditionally on $G$, the second moment of $\norm{A_Z}$ is then
comparable to $N/(1+T)$ and its variance is $O(1/(1+T))$ by
\eqref{eq:var}. Chebyshev gives the two-sided estimate with
conditional failure probability $O(1/N)$.

\paragraph{The longitudinal moment.}
For bounded Lipschitz $f=f(w)$, the same two-point calculation
bounds $\E|Z_{\rm eq}\nu f-\pi f|^2$ by
$\norm f_\infty^2\E|e^v-1|=o(1)$. The bias of $A_f$ from
$\nu f$ at fixed good tensor is $O_f(\log N/T)$ by integrating
$\min(2\norm f_\infty,2l\sqrt N e^{-t/8})$. Together with
\eqref{eq:var} this proves $A_f-\pi f=o_{\Prob}(1)$ for
$T\gg\log N$. Apply this to fixed truncations of $w^{k-1}$.
The uniform marginal law under the joint null experiment and
bounded higher spherical moments let us remove the truncations
in $L^1$. Finally $\pi w^{k-1}\to(k-2)!!$.
\end{proof}

\subsection{The displacement of the average}
Start the parallel coupling at $X_0=Z_0$. We need the first-order
effect of the signal on the average. Bounding the force by its
maximum over the path would lose powers of $\log N$. Instead we
express the bound on $R_t=\norm{X_t-Z_t}$ in terms of the null
process, whose moments are known at every deterministic time.

For any time-dependent quantity $f_t$, we write
$\overline f=T^{-1}\int_0^T f_t\dd t$ for its time average over $[0,T]$.
For example, the average distance between the two paths is
\[
 \overline R=\frac1T\int_0^T R_t\dd t
 =\frac1T\int_0^T\norm{X_t-Z_t}\dd t.
\]

For any polynomial
$T$ the first-exit argument gives $|w(X_t)|,|w(Z_t)|\le C\sqrt{\log N}$
throughout with high probability. Stop at the first violation of
these bounds or at $q=-1/2$. Before stopping,
\[
 |w(X_t)^{k-1}-w(Z_t)^{k-1}|
 \le C_k(\log N)^{(k-2)/2} R_t .
\]
The signal force is $kb\delta w(X_t)^{k-1}Q_{X_t}u$. Since
$\delta(\log N)^{(k-2)/2}=o(1)$, replacing $X_t$ by $Z_t$
in the power costs less than half the contraction rate in
\eqref{eq:parallel}. Consequently on $\mathcal G$, up to the same stops,
\begin{equation}\label{eq:R}
 R_t\le kb\delta\int_0^t e^{-(t-s)/16}|w(Z_s)|^{k-1}\dd s,
 \qquad \overline R\le16kb\delta\,\overline{|w(Z)|^{k-1}} .
\end{equation}
In particular $\overline R=O_{\Prob}(b\delta)$ for every such $T$
by the uniform null marginals.

For $\log N\ll T\le N^{(k-1)/2}$, Lemma~\ref{lem:av} and the last two
bounds give $\overline{w(X)^{k-1}}=a_k+o_{\Prob}(1)$, where
$a_k=(k-2)!!$. We claim that
\begin{equation}\label{eq:delta}
 \norm{\alpha(A_X-A_Z)-kb\delta a_k u}
 \le 16k L b^2\delta(a_k+o_{\Prob}(1))+o_{\Prob}(b\delta).
\end{equation}
Indeed integrating the difference of the two equations gives
\[
 \alpha(A_X-A_Z)=kb\delta\,\overline{w(X)^{k-1}Q_Xu}
 +b\,\overline{F(X)-F(Z)}+\frac{M_T^{\rm vec}-\Delta_{X_T Z_T}}{T},
\]
where the vector martingale $M_T^{\rm vec}=\int_0^T(Q_{X_t}-Q_{Z_t}O_t)\dd B_t$
uses the Brownian driver in \eqref{eq:sde}.
The projection error uses $\norm{Q_Xu-u}=|m(X)|=o(1)$, and
the field difference costs at most $bL\overline R$. The convolution
in \eqref{eq:R} has bounded second moment uniformly in $t$ by
Cauchy--Schwarz and the bounded $2(k-1)$-st moment of $w(Z_s)$.
Thus $R_T=O_{\Prob}(b\delta)$. For the noise term stop at the
first cutoff, taking the stop to be zero on $\mathcal G^c$.
The trace bracket rate before stopping is $R_t^2/N$ by parallel
transport, so the stopped second moment is at most
$C_k(b\delta)^2T/N$. The stops occur with vanishing probability.
This proves \eqref{eq:delta}. Up to here we used only the upper
bound on $\lambda$.

For $k=3$, $a_3=1$ and $\delta=\lambda/\sqrt N$, so
\[
 \ip u{\alpha(A_X-A_Z)}
 =\frac{b\lambda}{\sqrt N}\big(3+O(b)+o_{\Prob}(1)\big).
\]
The even power of the overlap gives a positive displacement, and
the common random field changes it by at most an $O(b)$ fraction
up to the vanishing error.

\paragraph{What normalization preserves.}
Let $v=A_Z/\norm{A_Z}$, using $Z_0/\sqrt N$ at zero. Since $(G,v)$
is jointly rotation invariant, $\ip uv=O_{\Prob}(N^{-1/2})$.
The displacement $A_X-A_Z$ has norm at most $C_k b\delta$ and
component along $u$ at least $c_k b\delta$ with high probability
by \eqref{eq:delta}, taking $b$ sufficiently small. For
$T=KT_0$ we have $T\gg(\log N)^{k-1}$ and, choosing $C_0$
large after $K$, $T\le N^{(k-1)/2}$. On dividing by the null
norm the displacement has size of order
$b\delta\sqrt{T/N}=b\sqrt K\rho$. This vanishes but dominates
$N^{-1/2}$. Thus $\norm{A_X}/\norm{A_Z}\to1$ in probability.
Let $m_0=\ip ue$ denote the overlap at the restart.
Lemma~\ref{lem:av} now gives, with high probability,
\begin{equation}\label{eq:warm}
 c_k b\sqrt K\rho\le m_0\le C_k b\sqrt K\rho,
 \qquad \norm{e-v}\le C'_k m_0 .
\end{equation}
The constants are independent of $K$. The first estimate gives
the positive seed for amplification. The second, from
$\norm{e-v}\le2\norm{A_X-A_Z}/\norm{A_Z}$, keeps a reference path
close enough to control the force from the reused tensor.

In either restart experiment we can now run a null comparison
path from $\sqrt N v$ with the same tensor. The future increments
are independent of $(G,v,e)$, and the parallel rotation preserves
the null marginal. By Lemma~\ref{lem:null}, on every polynomial
horizon in physical plus drift time,
$\sup(|m(Z)|+|h(Z)|)=O_{\Prob}(\sqrt{\log N/N})=o_{\Prob}(\rho)$.

\paragraph{Short averages.}
If $T=o(T_0)$, use $\norm{A_X-A_Z}\le\overline R$ and the
lower bound of Lemma~\ref{lem:av}. The same normalization estimate
gives
\[
 \norm{e-v}=O_{\Prob}\big(b\delta\sqrt{(1+T)/N}\big)
           =o_{\Prob}(\rho),
\]
since $T_0\to\infty$. Continue at $b$. Until $|m(X)|\ge\epsilon\rho$ or $q=-1/2$,
\eqref{eq:parallel} gives
$R/\sqrt N\le o_{\Prob}(\rho)+8kb\epsilon^{k-1}\rho$ uniformly,
using $\lambda\rho^{k-2}=1$. This precludes the distance stop,
which would require $R/\sqrt N=\sqrt3$. Together with the null maximum this
excludes a crossing for every sufficiently small fixed $\epsilon>0$.
The first phase already had maximum $o_{\Prob}(\rho)$, proving
part 3 of Theorem~\ref{thm:fast}.

\subsection{Amplification after the restart}\label{sec:boost}
Return to $T=KT_0$. For physical time $t$ since the restart,
put $s=b_2t$.
For brevity write $m_s$ for the overlap in this clock and
$z_s=R_{s/b_2}/\sqrt N$ for the scaled distance to the null path
from $\sqrt N v$. The overlap martingale has bracket rate
$(1-m_s^2)/(b_2N)$, so its oscillation through time one is
$o_{\Prob}(\rho)$ uniformly for $b_2\ge b$. The null bounds above
apply over this interval, whose physical plus drift time is
$1/b_2+1$.

\paragraph{Reaching a fixed overlap.}
The same integral bounds separation from the null path and drives
the overlap upward. On a short interval the field error involves
one more time integral, giving us a small factor even with just
the Lipschitz bound on the field. For fixed $a\in(0,1/2]$, stop at
$|m_s|\ge a$ or $z_s\ge1/2$ and put
\[
 I_s=k\lambda\int_0^s m_v^{k-1}\dd v .
\]
This is nondecreasing since $k$ is odd. For $s\le1$ before the stop,
\eqref{eq:parallel} and \eqref{eq:warm} give
$z_s\le e^{Ls}(C'_k m_0+I_s)$. In \eqref{eq:overlap} the field
projection differs from that of the null path by at most $Lz_s$,
and $|m_s|\le z_s+|m(Z_{s/b_2})|$. Integrating yields
\[
 m_s\ge m_0+(1-a^2)I_s-
       (L+1/(2b))s e^{Ls}(C'_k m_0+I_s)-o_{\Prob}(\rho)
\]
simultaneously up to the stop.

Choose $s_0<1/2$ so that
$(L+1/(2b))s_0e^{Ls_0}\max(C'_k,1)\le1/4$. With high probability
for $s\le s_0$ the last display implies
$m_s\ge(m_0+I_s)/2$. In particular
$z_s\le2e^{Ls_0}\max(C'_k,1)m_s$, which rules out the distance
stop upon taking $a$ small. To bound the time to reach $a$, the
absolutely continuous function $y_s=(m_0+I_s)/2$ satisfies
$y_s'\ge(k/2)\lambda y_s^{k-1}$. The solution with equality
diverges at
\[
 \frac{2}{k(k-2)\lambda(m_0/2)^{k-2}} .
\]
By \eqref{eq:warm} this is below $s_0$ for sufficiently large
fixed $K$. Choose $C_0$ last. Since $m_s\le1$, the path must hit
$a$ before $s_0$.

\paragraph{Reaching and staying near the pole.}
Now the uniform bound $|h|\le L$ suffices. Put $d=\lambda^{-1/2}$.
On $[a/2,1-d]$ the overlap drift in the $s$ clock is at least
$c\sqrt\lambda$ for some fixed $c>0$, since the signal contributes
$k\lambda m^{k-1}(1-m^2)$. The martingale oscillation through
time one is $o_{\Prob}(1)$. Thus with high probability the path
cannot return to $a/2$ before reaching $1-d$, which takes at most
$O(\lambda^{-1/2})$ further time. In particular it reaches $1-d$
by $s=2/3$.

For high orders the target width $d$ can be smaller than
$N^{-1/2}$. The noise also shrinks near the pole. To use this
directly take $f(m)=\exp(\theta(1-d-m))$ with
$\theta=cbN\lambda/4$. On $[1-2d,1-d]$ the bracket rate is
at most $4d/(bN)$, so the drift of $f$ is bounded above by
\[
 f(m)\big[-c\theta\sqrt\lambda+2\theta^2 d/(bN)\big]\le0 .
\]
Above $1-d$ we have $f\le1$ and the overlap drift is bounded
below by $-L-1/(2b)$, so the drift of $f$ is at most $C N\lambda^2$.
On $\mathcal G$, condition on the history at a first hit of $1-d$
by time $2/3$. From there stop at $1-2d$ or a polynomial horizon
$s_{\max}\ge1$. The function $f$ starts at one and equals
$e^{\theta d}$ at the lower level. Thus It\^o's formula bounds the
conditional probability of reaching that level by
$(1+C s_{\max} N\lambda^2)e^{-\theta d}=o(1)$.
This completes the proof of Theorem~\ref{thm:fast}.

%% file: sampling.tex
\section{Sampling the posterior after amplification}
At the posterior inverse temperature we can ask for the full
conditional law of the output. For the order-$k$ observation
of Section~\ref{sec:fast}, the Gaussian noise is standard on
the symmetric tensor subspace. The log likelihood at a proposed
spike $x\in S_N$ is therefore $\lambda H(x)$ up to a constant,
since the signal norm is independent of $x$. With uniform prior
the posterior is
\[
 \Pi_Y(\dd x)=\frac{e^{\lambda H(x)}\pi(\dd x)}
                         {\int e^{\lambda H}\dd\pi}.
\]
The invariant density at inverse temperature $b_2$ is proportional
to $e^{2b_2H}$, giving the choice $b_2=\lambda/2$. We use
$\|P-Q\|_{\TV}=\sup_A|P(A)-Q(A)|$.

\begin{corollary}\label{cor:posterior}
Under the hypotheses of Theorem~\ref{thm:fast}, average for
$T=KT_0$ at $b$ and run for $2/\lambda$ more units of physical time
at $b_2=\lambda/2$. Let $P_Y^{\rm av}$ and $P_Y^{\rm cont}$ denote
the conditional distributions given $Y$ of the final position on
$S_N$ at time $T+2/\lambda$, with and without the restart,
respectively, before normalization to unit length.
Given $Y$, the randomness in either
output comes from the independent uniform start and the Brownian
driver. For each fixed true spike, taking expectation over $Y$,
\[
 \E\|P_Y^{\rm av}-\Pi_Y\|_{\TV}=o(1),\qquad
 \E\|P_Y^{\rm cont}-\Pi_Y\|_{\TV}=1-o(1).
\]
\end{corollary}

Recovery puts the state in a cap around the spike. For sampling
we must also identify its law inside the cap. We will couple
the restarted path to a stationary one. Parallel transport brings
them close. Reflection then directs the noise along the chord to
make them meet. The same argument will compare initial laws at
the end of a long high-temperature phase.

\begin{lemma}[Contraction and meeting by reflection]\label{lem:meeting}
For $N\ge4$ consider two copies $X,X'$ of a spherical diffusion with the
noise and curvature of \eqref{eq:sde} and the same tangent drift
$V_t$, measurable in time and locally uniformly Lipschitz in space.
Write $\Delta_{XX'}=X-X'$ and $R=\norm{\Delta_{XX'}}$.
In a region where
$\ip{\Delta_{XX'}}{V_t(X)-V_t(X')}\le lR^2$ with $l\le1/8$,
parallel transport from nonantipodal points gives
$R_t\le R_0 e^{-(1/4-l)t}$ until exit.
If reflection starts at distance $r<\sqrt N$, the probability
of staying in the region without meeting for $t>0$ units of
physical time is at most $r/\sqrt N+K r/\sqrt t$.
Both bounds hold conditionally on the history at any stopping
time when the indicated coupling starts.
\end{lemma}
\begin{proof}
The first bound follows from the identity in \eqref{eq:parallel}.
For the second, drive $X$ by $\dd B_t$ and $X'$ by $O\dd B_t$
with $p=\Delta_{XX'}/R$ and $O=I-2pp^\top$ until meeting.
This reflection sends $X$ to $X'$, so $Q_{X'}O=OQ_X$ and the noise
difference $2pp^\top Q_X\dd B_t$ is radial. Thus there is no
second derivative contribution to the distance, and
\[
 \dd R=\big[\ip p{V_t(X)-V_t(X')}-\alpha R\big]\dd t+
        2\ip{Q_Xp}{\dd B_t},\qquad 4\norm{Q_Xp}^2=4-R^2/N .
\]
The reflection is smooth away from meeting and the paths extend
continuously to that time. Then identical increments keep the copies
together.

Stop at exit, meeting or $R=\sqrt N$, whichever occurs first.
The nonpositive drift makes the stopped distance a nonnegative
supermartingale, bounding the probability of reaching $\sqrt N$
first by $r/\sqrt N$. Until a stop the bracket runs at rate
at least three. Survival without a stop requires the Brownian motion
representing the martingale by time change, started at $r$ and
extended beyond the final bracket if necessary, to stay positive
through time $3t$. The reflection principle gives $K r/\sqrt t$.
Brownian increments after a stopping time are fresh.
\end{proof}

\begin{proof}[Proof of Corollary~\ref{cor:posterior}]
We first identify a cap that has nearly full posterior mass and
on which the drift contracts rapidly. Fix $a<1$ close to one.
On $\mathcal G$ the posterior mass of $m<a$ is at most
$e^{-c_aN\lambda^2}$ for large $N$. Indeed $m^k$ is increasing
for odd $k$, so the signal exponent $N\lambda^2m^k$ gains at
least $c_a' N\lambda^2$ on $m\ge(1+a)/2$ compared with $m<a$.
The smaller cap has uniform volume at least $e^{-C_aN}$ and
$\sup|\lambda H_0|\le C_k\lambda N$.

For two points in $m\ge a$, write $m=m(X)$ and $n=m(X')$.
The signal contribution to $\ip{\Delta_{XX'}}{V_t(X)-V_t(X')}$ is
\[
 b_2k\lambda\big[N(m^{k-1}-n^{k-1})(m-n)-(m^k+n^k)R^2/2\big].
\]
The unit direction of $X+X'$ has projection at least $a$ on $u$.
Since $\Delta_{XX'}\perp(X+X')$, we have $N(m-n)^2\le(1-a^2)R^2$.
Choose $a$ with $(k-1)(1-a^2)<a^k/2$. The negative term then
dominates even after adding $b_2LR^2$ from the field. We obtain
$l\le-c_k\lambda^2$ for $b_2=\lambda/2$.

Write $t$ for physical time since the restart. In the drift clock
$s=b_2t$ we use the following schedule for the coupling.
\[
 0 \xrightarrow{\ \text{reach the cap}\ } \tfrac23
   \xrightarrow{\ \text{parallel transport}\ } \tfrac56
   \xrightarrow{\ \text{reflection}\ } 1 .
\]
Section~\ref{sec:boost} shows that with high probability the restarted copy $X$ stays in
$m\ge a$ throughout $[2/3,1]$. At $s=2/3$ draw a stationary copy $X'$
from $\Pi_Y$ conditionally on $Y$ using independent randomness.
It starts above $(1+a)/2$ with high probability by the same
posterior estimate. Its overlap has positive drift on
$[a,(1+a)/2]$ and martingale oscillation $o_{\Prob}(1)$ through
$s=1$, so its probability of leaving the cap also vanishes.

Apply Lemma~\ref{lem:meeting}. Parallel transport until $s=5/6$
takes $1/(6b_2)$ physical units. If both paths remain in the cap
up to then, their distance is at most $2\sqrt N e^{-c'_k\lambda}$.
Reflect over the remaining $1/(6b_2)$ physical units. Given the
history at $5/6$ with this distance bound, the probability of no
meeting and no cap exit in that last step is at most
$K(1+\sqrt{Nb_2})e^{-c'_k\lambda}=o(1)$ since $\lambda$ grows
at least as a positive power of $N$. We may switch to identical
increments upon any cap exit.
The orthogonal changes of the driver preserve both marginal laws
given $Y$, since the future increments are Brownian in the enlarged
filtration. Thus the expected conditional total variation distance
is at most the joint probability of failure to meet, proving the
first assertion.

For the uninterrupted path, Theorem~\ref{thm:fast}(2) gives
$\E P_Y^{\rm cont}\{m\ge a\}=o(1)$. Since the posterior assigns
probability $1-o(1)$ to this cap in expectation, the definition
of total variation distance gives
\[
 \E\|P_Y^{\rm cont}-\Pi_Y\|_{\TV}
 \ge \E\big[\Pi_Y\{m\ge a\}-P_Y^{\rm cont}\{m\ge a\}\big]
 =1-o(1). \qedhere
\]
\end{proof}

%% file: entropy.tex
\section{What the trajectory reveals about the tensor}\label{sec:info}
Return to the cubic model. Throughout this section
$1\le\lambda=o(\sqrt{N/\log N})$ and $T+\int_0^T\beta\le N^d$
for fixed $d$. We call the trajectory \emph{confined} if
$\sup_{t\le T}|m(X_t)|\le M\sqrt{\log N/N}$ for a sufficiently large
fixed $M$.

The fixed-temperature converse uses only the conditional likelihood
and the two elementary bounds in \eqref{eq:direct}. For changing
temperatures we will also use contraction over some intervals and
bounds on the number of distinct directions examined on others.

\subsection{Changing the drift at fixed noise tensor}
Let $\mathsf P_0,\mathsf P_1$ be the joint laws of $(G,X)$
without and with the signal. The tangent drift added under planting is
\[
 F_t^{\rm sig}=3\beta(t)\lambda\sqrt N\,m(X_t)^2 Q_{X_t}u .
\]
Its squared norm is bounded by $9N\lambda^2\beta(t)^2$.
Novikov's condition holds on every fixed finite horizon, also upon stopping.
Since $Q_{X_t}F_t^{\rm sig}=F_t^{\rm sig}$, the likelihood ratio is
\[
 \frac{\dd\mathsf P_1}{\dd\mathsf P_0}=
 \exp\Big\{\int_0^T\ip{F_t^{\rm sig}}{\dd B_t}
      -\tfrac12\int_0^T\norm{F_t^{\rm sig}}^2\dd t\Big\}.
\]
The stochastic integral is recoverable from $X,G$ by subtracting
the null drift. For the relative entropy we obtain
\begin{subequations}
\begin{equation}\label{eq:kl}
 D_{\rm KL}(\mathsf P_0\Vert\mathsf P_1)=
 \tfrac92 N\lambda^2\int_0^T\beta^2\E_0[m^4(1-m^2)]\dd t
 \le\frac{27\lambda^2}{2(N+2)}\int_0^T\beta^2 .
\end{equation}
Here $\E_0 m^4=3/[N(N+2)]$ at each deterministic time.
Pinsker and Lemma~\ref{lem:null} give confinement with high probability
when $\int\beta^2=o(N/\lambda^2)$. At $\lambda=C N^{1/4}$ this allows $\int\beta^2=o(\sqrt N)$.

\subsection{The conditional law of the tensor given the path}\label{sec:rank}
By \eqref{eq:kl}, at fixed inverse temperature we can compare the two
laws for $o(p_*)$ time. Our target is a small multiple of $p_*^2$.
Two changes are needed. First, a path observer sees neither the noise
tensor nor the Brownian increments. We therefore integrate out the
tensor. Second, even a modest relative entropy in this direction
can hide a large change in a rare event, as the example in
Section~\ref{sec:rare} shows. We keep the entire likelihood for use
in Section~\ref{sec:power}.

Let $x=X/\sqrt N$ be the unit direction of the state, so that
$m(X)=\ip ux$ and $P_x=I_N-xx^\top=Q_X$. Let $W$ be a Gaussian
array in $V=(\R^N)^{\otimes3}$ with identity covariance. Its mean
is zero under the null and $\theta=\lambda\sqrt N u^{\otimes3}$
under planting. Thus $\mathrm{Sym}(W)$ has the law of $G$ under
the null and of $Y$ under planting.
The observation filtration $\mathcal F_t$ is generated by the
positions through $t$, with any independent private seeds included
at time zero. For a realization $w$ of $W$, the observation map and
its adjoint are
\[
 \mathcal A_x w=3Q_X(\mathrm{Sym}\,w)(x,x,\cdot),\qquad
 \mathcal A_x^*e=3\,\mathrm{Sym}(x\otimes x\otimes Q_Xe).
\]
At fixed $w$, the likelihood of the path relative to spherical
Brownian motion is
\[
 \exp\{\ip w{V_{\rm path}}-\tfrac12\ip w{Jw}\},
 \qquad
 V_{\rm path}=\int_0^t\beta\mathcal A_x^*\dd X,\quad
 J=\int_0^t\beta^2\mathcal A_x^*\mathcal A_x\dd s .
\]
The stochastic integral is defined under the common reference law.
The curvature term vanishes under $\mathcal A_x^*$, and Novikov's
condition holds for each fixed array since $\norm{\mathcal A_x}\le3$.
Thus even though the positions depend on the tensor, the observed
log likelihood is quadratic in $w$.

Complete the square under the null. Set $P=(I_V+J)^{-1}$ and
$M=I_V-P$. Then $0\preceq M\preceq I_V$ and $M\preceq J$ by
diagonalizing $J$. Taking the conditional expectation of the prior
likelihood $\exp(\ip\theta W-\norm\theta^2/2)$ gives
\begin{equation}\label{eq:posterior}
 W\mid\mathcal F_t\ \sim_0\ \mathcal N(P V_{\rm path},P),\qquad
 \log\frac{\dd\mathsf P_1^X}{\dd\mathsf P_0^X}\bigg|_{\mathcal F_t}
 =\ip\theta{P V_{\rm path}}-\tfrac12\ip\theta{M\theta}.
\end{equation}
Here $\mathsf P_i^X$ denotes the law of the observations, including
any disclosed seeds. The second identity holds for each fixed spike.
Thus $P$ is the remaining conditional covariance under the null and
$M$ measures the covariance removed by the observations. In general these
operators are positive contractions, possibly with eigenvalues in $(0,1)$.
As observations accumulate, $M$ increases continuously
in matrix order. A reset determined by past observations and the seeds
adds no likelihood factor. The integrals for $V_{\rm path},J$ then sum
over the continuous segments, omitting jumps (Corollary~\ref{cor:memory}).

\paragraph{One test for dimension and one for traces.}
Averaging a cubic shift over spike directions will pair indices
both between two triples and within each triple. The first type
measures the total covariance removed. An internal pair tests the
trace of a matrix slice of the tensor. With $I_N$ viewed as an
order-two tensor, put
\[
 S_e=\mathrm{Sym}(e\otimes I_N),\qquad
 \mathcal I(M)=\operatorname{tr}M/N+\sup_{\norm e=1}\ip{S_e}{MS_e}.
\]
The two experiments satisfy the deterministic bounds
\begin{equation}\label{eq:direct}
 \begin{aligned}
 \text{Path, including resets}\qquad&
 \mathcal I(M)\le (4-3/N)\int_0^T\beta^2\dd t,\\
 \text{$d$ exact vector queries}\qquad&
 \mathcal I(M)\le d+2d=3d .
 \end{aligned}
\end{equation}
\end{subequations}
For the path, $\mathcal A_x S_e=Q_X(e+2\ip xe x)=Q_Xe$.
Since the three placements of $Q_Xe$ among two copies of $x$ are
orthogonal, $\mathcal A_x\mathcal A_x^*=3Q_X$. Hence
$\operatorname{tr}J=3(N-1)\int\beta^2$ and
$\ip{S_e}{JS_e}\le\int\beta^2$ for unit $e$. Use $M\preceq J$.

After $d$ completed exact queries, $M$ projects onto the span of
at most $dN$ scalar directions. Let $U$ span the query inputs.
Each measurement has two factors in $U$, so is orthogonal to
$\mathrm{Sym}(e\otimes P_{U^\perp})$. Thus
$\ip{S_e}{MS_e}\le\norm{\mathrm{Sym}(e\otimes P_U)}^2\le\dim U\le2d$.
During any one of these queries let $h$ be the next orthogonal
unit direction. At fraction $a\in[0,1]$ of its reveal,
$M_a=M_{\rm old}+ahh^\top\preceq M_1$ (Corollary~\ref{cor:queries}).
Its eigenvalue along $h$ is $a$. Both bounds hold throughout
by comparison with the completed projector.

At fixed inverse temperature $b$ the path bound is at most $4b^2T$.
These two direct estimates suffice for the fixed-temperature and
query lower bounds. Readers interested in those results can go
directly to Section~\ref{sec:power}, taking $\mathsf C_*=\int_0^T\beta^2\dd t$.
The rest of this section treats time-dependent schedules.

\subsection{Controlling the distance during expansive intervals}
Even a small constant $\beta$ can give a large value of
$\int\beta^2$ over a long interval. Where the coupling already
contracts we can avoid paying this cost. Temporarily pull the planted
path toward the null path at a time-dependent rate $\gamma(t)$.
The scalar function $J_\gamma$ measures the cumulative response to
the forcing $\beta$ under this modified coupling. The first condition
below controls the maximum distance and the second controls the
relative entropy cost of removing the added drift.
\begin{proposition}\label{prop:damp}
Let $\gamma\ge0$ be locally bounded, deterministic and measurable.
Define $J_\gamma(0)=0$ and
\[
 J_\gamma'=((L+1)\beta-\kappa-\gamma)J_\gamma+\beta,\qquad\kappa=1/4 .
\]
If $\lambda\sqrt{\log N/N}\max_{t\le T}J_\gamma(t)=O(1)$ and
$(\lambda^2/N)\int_0^T\gamma^2 J_\gamma^2=o(1)$,
then the path is confined with high probability.
\end{proposition}
\begin{proof}
Couple to $Z$ by rotation, adding the drift $w_t=2\gamma(t) Q_{X_t} Z_t$
to the planted copy on $\mathcal G$ until $R=\sqrt N/(6\lambda)$,
and setting $w_t=0$ otherwise. Here $R=\norm{X-Z}$ as in
\eqref{eq:parallel}.
Before the stop, $\ip{\Delta_{XZ}}{Q_XZ}=-(1+q)D/2$ and $q>0$.
Using $m(X)^2\le2m(Z)^2+2R^2/N$ gives up to the stop
\[
 R'\le ((L+1)\beta-\kappa-\gamma)R+
               6\beta\lambda\sqrt N\,m(Z)^2 .
\]
Integrating with the same positive kernel that defines $J_\gamma$ gives
$R/\sqrt N\le6\lambda r^2 J_\gamma$ whenever $\sup |m(Z)|\le r$.
By Lemma~\ref{lem:null} take $r=M_0\sqrt{\log N/N}$ with high
probability. The bound is then $O(r)=o(1/\lambda)$, excluding
the stop and giving confinement for the controlled copy.

For the entropy cost we need a mean square estimate without the
logarithm. Apply Minkowski to the same integral, using the
unconditional null fourth moment. At each $t$ this gives
$\|\1_{\mathcal G}\1_{\{t<\mathrm{stop}\}}R_t\|_{L^2}
\le6\sqrt3\,\lambda J_\gamma(t)/\sqrt N$.
Under the change of measure with density
$\exp(-\int\ip{w_t}{\dd B_t}-\tfrac12\int\norm{w_t}^2\dd t)$
the planted copy has its original dynamics, since $B_t+\int_0^t w_s\dd s$
is Brownian and the initial law is unchanged.
Novikov follows from $\norm{w_t}\le2\gamma(t)\sqrt N$.
The divergence from the controlled to the changed measure is
$\tfrac12\E\int\norm{w_t}^2\dd t\le216(\lambda^2/N)\int\gamma^2J_\gamma^2$
by $\norm{Q_XZ}\le R$. Pinsker transfers the event on $X$ alone.
\end{proof}

\subsection{Approximating the directions observed during a pulse}\label{sec:pulse-approx}
A very short observation at large $\beta$ may reveal the local
field with great precision. Even perfect knowledge of that field at
one point gives only $N$ linear measurements of the tensor. We
can improve the direct bound by counting which directions are
measured accurately.

Write $E_\beta(I)=\int_I\beta^2\dd t$ for any interval $I$.
On a partition interval $I_j$ the three quantities
\[
 \Delta_j=|I_j|,\qquad A_j=\int_{I_j}\beta,\qquad E_\beta(I_j)
\]
control Brownian fluctuations, motion along the drift, and the
precision of the observation, respectively. If $A_j$ is small, a
short Taylor expansion will approximate the drift trajectory. This
explains the logarithmic dependence on $E_\beta(I_j)$ below.

\begin{theorem}[Relative entropy of the observed path]\label{thm:info}
For a finite deterministic partition into intervals $I_j$, set
\[
 \mathsf C=\sum_j\min\Big\{E_\beta(I_j),\,
  1+\log(1+E_\beta(I_j))+\sqrt{\Delta_j E_\beta(I_j)}\Big\},
\]
where the second option is allowed only if $A_j\le\zeta$ for a sufficiently
small absolute $\zeta>0$.
For the marginal path laws we have
\[
 D_{\rm KL}(\mathsf P_0^X\Vert\mathsf P_1^X)
 \le K(\lambda^2/N) \mathsf C+K N\lambda^2 e^{-c N}.
\]
In particular $\mathsf C=o(N/\lambda^2)$ implies confinement with high probability.
\end{theorem}
\begin{proof}
\emph{Why the two covariance tests suffice.}
By \eqref{eq:posterior}, $\E_0[P V_{\rm path}]=0$, so
\[
 D_{\rm KL}(\mathsf P_0^X\Vert\mathsf P_1^X)
 =\tfrac12\E_0\ip\theta{M\theta}.
\]
By equivariance we may average the fixed $u$ over a fresh uniform unit
direction in this last expectation. Let $S_i=\mathrm{Sym}(e_i\otimes I_N)$,
with matrices viewed as order-two tensors. The sixth moment formula gives
\begin{equation}\label{eq:haar}
 D_{\rm KL}(\mathsf P_0^X\Vert\mathsf P_1^X)=\frac{\lambda^2}{2(N+2)(N+4)}
 \E_0\left[6\operatorname{tr}M+9\sum_i\ip{S_i}{MS_i}\right].
\end{equation}
Indeed divide the Wick pairings of six standard Gaussian coordinates
by the sixth radial moment $N(N+2)(N+4)$. Six match the two triples
bijectively and $M$ acts only on symmetric tensors. The other nine
have one internal pair on each side.

Hence $D_{\rm KL}(\mathsf P_0^X\Vert\mathsf P_1^X)\le K(\lambda^2/N)\E_0\mathcal I(M)$.
The cost $\mathsf C$ is determined by the partition and the schedule.
We first control the random quantity $\mathcal I(M)$ under the
null, before taking the expectation.

\emph{Reduction to approximation in two spaces.}
The adjoint $\mathcal A_x^*$ contains $x^{\otimes2}$, whereas testing
on $S_e$ contracts one copy of $x$ against the identity. This suggests
approximating $x^{\otimes2}$ and $x$ separately. Take subspaces
$U\subset\R^N$ and $V_2\subset(\R^N)^{\otimes2}$ of dimensions $r,s$
and set
\[
 \mathcal E=\int_0^T\beta^2\big(\mathrm{dist}(x,U)^2+
                 \mathrm{dist}(x^{\otimes2},V_2)^2\big)\dd t .
\]
We claim the deterministic inequality
\[
 \mathcal I(M)\le K(r+s+\mathcal E).
\]
In particular the spaces may be selected after seeing the entire path
and the tensor. Project onto the span of the tensors
$\mathrm{Sym}(e_i\otimes V_{\rm mat})$ for $V_{\rm mat}\in V_2$
and $1\le i\le N$. On this span $M\preceq I_V$ gives a trace
bound $Ns$. On its orthogonal complement use $M\preceq J$.
The squared Hilbert--Schmidt norm of $\mathcal A_x^*$ projected
onto the complement is at most $9N\,\mathrm{dist}(x^{\otimes2},V_2)^2$
by replacing $x^{\otimes2}$ by its projection in each column.
Thus $\operatorname{tr}M/N\le s+9\mathcal E$.

For the second term split $I_N=P_U+P_{U^\perp}$.
For unit $e$, $\norm{\mathrm{Sym}(e\otimes P_U)}^2\le r$, while
\[
 \mathcal A_x\mathrm{Sym}(e\otimes P_{U^\perp})
 =Q_X\big(e\norm{P_{U^\perp}x}^2+2\ip ex P_{U^\perp}x\big)
\]
has norm at most $3\,\mathrm{dist}(x,U)$. Again use $M\preceq I_V$
on the first summand and $M\preceq J$ on the second. The squared
triangle inequality gives $\ip{S_e}{MS_e}\le 2r+18\mathcal E$, as claimed.

Take the span of the approximating vectors from all intervals in
each space. Dimensions are subadditive and distances can only decrease.
On intervals charged $E_\beta(I_j)$ use zero for both approximations, at cost
at most $2E_\beta(I_j)$ in $\mathcal E$. On each remaining interval we first capture
the smooth motion in drift time, then approximate the random error
on a finer mesh.

Fix such an interval $I=I_j$ and write $\Delta=\Delta_j$.
Under the null, on $\mathcal G$ the polynomial
$f(z)=3(I-zz^\top)G(z,z,\cdot)/\sqrt N$ and its derivative have
bounded norm on the complex ball of radius two, with absolute bound
$K_1$, by expansion into real and imaginary parts. From any unit point
the solution of $z'=f(z)$ extends to the disk $|s|\le2\zeta$,
$\zeta=1/(8(1+K_1))$. Indeed the Picard integral along radii is a
contraction on analytic functions continuous on the disk within one
of the initial point in supremum norm. The real solution stays unit.
Cauchy's estimate bounds Taylor truncation error at degree $l$ by
$2\cdot2^{-l}$ on $[0,\zeta]$.

Start this flow at $x_{\inf I}$ and use time $s=\int_{\inf I}^t\beta$.
For each feature $\phi$ include in its subspace the Taylor coefficients
of $\phi(z(s))$ through degree $l=\lceil\frac12\log_2(1+E_\beta(I))\rceil$.
For $\phi(z)=z$ or $z^{\otimes2}$ the error is at most
$4\cdot 2^{-l}$. Thus the contribution of truncation to $\mathcal E$ is
$O(E_\beta(I)\,4^{-l})=O(1)$.

Write $z_t=z(s(t))$. With $n$ mesh intervals we expect squared error
of order $\Delta/n$ from Brownian motion. Balancing the dimension
cost $n$ against $E_\beta(I)\Delta/n$ suggests
$n=\max(1,\lceil\sqrt{\Delta E_\beta(I)}\rceil)$. Divide the interval by
increments of $1/n$ in
\[
 (t-\inf I)/\Delta+s(t)/\zeta .
\]
There are at most $2n$ pieces. Each has duration at most $\Delta/n$
and drift time at most $\zeta/n$, even for rapidly varying $\beta$.
Add $\phi(x_v)-\phi(z_v)$ at each left endpoint $v$ to the
corresponding space.

Here and below we use the following noise estimate. On a deterministic
interval $[v,v+d]$,
\[
 \sup_{v\le t\le v+d}\Big\|\int_v^t Q_{X_a}\dd B_a/\sqrt N\Big\|
 \le K\sqrt d
\]
except with probability $e^{-cN}$. Indeed the bracket in each unit
direction is at most $d/N$. Apply the exponential martingale bound
on a $1/2$-net with at most $5^N$ elements and choose $K$ large.

Use this estimate on the whole interval and on its mesh pieces.
For $\epsilon_t=x_t-z_t$ the drift is
$\beta(t)(f(x_t)-f(z_t))-\alpha x_t$. Gronwall and the unit norms
give $\sup\|\epsilon_t\|\le K\min(\sqrt\Delta,1)$. For $t$ on a piece
starting at $v$ and $\Delta\le n$ it follows that
\[
 \norm{\epsilon_t-\epsilon_v}\le K\left(\sqrt{\Delta/n}+\Delta/n+
            (\zeta/n)\min(\sqrt\Delta,1)\right)\le K'\sqrt{\Delta/n}.
\]
The same final bound holds for the increments of
$x_t^{\otimes2}-z_t^{\otimes2}=\epsilon_t\otimes x_t+z_t\otimes \epsilon_t$.
Indeed the extra terms are bounded by
$\|\epsilon_v\|(\|x_t-x_v\|+\|z_t-z_v\|)$, and the parenthesis is at most
$K(\sqrt{\Delta/n}+\zeta/n)$. When $\Delta>n$ boundedness suffices
for both estimates. The mesh therefore costs
$O(n+E_\beta(I)\Delta/n)=O(1+\sqrt{\Delta E_\beta(I)})$ including the added dimensions.

Combining the spaces gives $\mathcal I(M)\le K\mathsf C$ outside the exceptional
events. For polynomially bounded $\mathsf C$ only $O(\mathsf C)$ noise estimates
are required, since intervals charged $E_\beta(I_j)$ need none. Thus the
exceptional probability, including $\mathcal G^c$, is at most
$e^{-cN}$ under the null. Finally $\mathcal I(M)\le N^2+N$ always
because $M\preceq I_V$. This handles both the exceptional event and
the case $\mathsf C>N^2$ directly. Taking expectations in \eqref{eq:haar}
proves the result.
\end{proof}

\subsection{Consequences for pulses and monotone schedules}
For arbitrary measurable schedules write $A=\int_0^T\beta$.
Partition into at most $1+A/\zeta$ blocks of bounded drift time.
Concavity of the logarithm and Cauchy--Schwarz give
\[
 \mathsf C\le K\min\left\{E_\beta([0,T]),\,
    (1+A)\log\left(2+\frac{E_\beta([0,T])}{1+A}\right)
    +\sqrt{T E_\beta([0,T])}\right\}.
\]
In particular at $\lambda=C N^{1/4}$ all schedules bounded by $N^a$
are confined through $N^d$ if $a+d<1/2$, with no complexity constraint.
A constant phase of inverse temperature $b_{\rm pulse}$ and
duration $t$ costs at most
\[
 \min\{t b_{\rm pulse}^2,\ K(1+t b_{\rm pulse})\log(2+b_{\rm pulse})\}
\]
by subdivision into equal blocks with $A_j\le\zeta$, since
$\Delta_j E_\beta(I_j)=A_j^2$ there. At threshold, from a uniform
start, a posterior phase at $b_{\rm pulse}=\lambda/2$ is thus
confined for $t=o(N^{1/4}/\log N)$. A pulse at $b_{\rm pulse}=N$
of length $N^{-2/3}$ also qualifies despite
$\int\beta^2=N^{4/3}$. For monotone schedules, grouping $\beta$ above
one in dyadic ranges gives cost
$O((1+\int\beta)\log(2+\sup\beta)+\log^2(2+\sup\beta))$. Indeed
on each such range $\Delta_j E_\beta(I_j)\le4A_j^2$ after subdivision.
Below one use the first option.

\begin{corollary}[Unbounded peaks]\label{cor:peak}
At $\lambda=C N^{1/4}$ with a fixed bounded number of monotone
pieces, confinement holds if $A=o(N^{1/4})$ without a peak bound,
or if $A=o(\sqrt N/\log N)$ for polynomially bounded peaks.
\end{corollary}
\begin{proof}
If the inverse temperature is polynomially bounded, then
$\log(2+\sup\beta)=O(\log N)$, and the preceding estimate gives
$\mathsf C=o(\sqrt N)$ when $A=o(\sqrt N/\log N)$.

For arbitrarily large inverse temperatures, we compare the original
dynamics with a process in which high inverse temperatures are reduced
and their durations extended to preserve the accumulated drift time.
The extra time introduces additional Brownian noise. To offset its
possible amplification under Gronwall's inequality, set
$\beta_{\rm cap}=N^4\exp(2(L+1)A)$ and define
\[
 \dd\tau=(1+\beta/\beta_{\rm cap})\dd t,\qquad
 \widetilde\beta(\tau)=\frac{\beta}{1+\beta/\beta_{\rm cap}}\le\beta_{\rm cap}.
\]
Since $\widetilde\beta(\tau)\dd\tau=\beta(t)\dd t$, the total drift
time remains $A$. The new schedule has the same monotone pieces,
duration $T+A/\beta_{\rm cap}$, and cost $O((A+\log N)^2)=o(\sqrt N)$.
Thus the new path $\widetilde X$ stays within $r=M_0\sqrt{\log N/N}$
in absolute overlap with high probability. Couple the two processes
in the original clock with common noise. Write $\widetilde X$ for
$\widetilde X_{\tau(t)}$ in this clock. Its Brownian coefficient is
$vQ_{\widetilde X}$ and its curvature drift is $-\alpha v^2\widetilde X$,
where $v=\sqrt{1+\beta/\beta_{\rm cap}}$.
Until either overlap reaches $2r$ the tangent field before scaling is
$(L+1)$-Lipschitz on $\mathcal G$, by the signal derivative bound
$6\lambda(2r+4r^2)$. Put $\widehat D=\norm{X-\widetilde X}^2/N$ and
$q=\ip X{\widetilde X}/N$. The combined curvature and noise contribution
to the drift of $\widehat D$ is
\[
 -\alpha(1+v^2)\widehat D+(1-1/N)(v-1)^2
    +v(1+q)\widehat D/N\le\beta/\beta_{\rm cap}.
\]
At the stop truncated at $T$, Gronwall gives
$\E\1_{\mathcal G}\widehat D\le A e^{2(L+1)A}/\beta_{\rm cap}$.
If $X$ hits $2r$ while $\widetilde X$ stays below $r$ then
$\widehat D\ge r^2$ there. Markov's inequality finishes the transfer.
\end{proof}

\paragraph{Attaching a long hot prefix.}
The state at the switch can be strongly dependent on the tensor.
A short common interval before the switch lets us couple it to a
copy whose entire relevant history fits the budget. This is also
the principle behind Theorem~\ref{thm:buffers}.
The constant-phase conclusion also holds after a polynomial interval
at $\beta\le b_*$ when the displayed phase cost is $o(N/\lambda^2)$.
Indeed a prefix of length at most $\ell=K\log N$ can be charged
directly by \eqref{eq:kl} or the first option in $\mathsf C$. For a longer
one, bound hits during the prefix by Theorem~\ref{thm:basic}.
At time $\ell$ before its end introduce a comparison planted copy from
an independent uniform point, using the same tensor. Inside
$|m|\le r=M_0\sqrt{\log N/N}$ the signal drift before temperature
scaling has chord Lipschitz constant at most $6\lambda(r+r^2)=o(1)$.
Use parallel contraction during $\ell-1$ then reflection during one
by Lemma~\ref{lem:meeting}. Unless either copy hits the boundary, failure to
coalesce costs $O(\sqrt N e^{-(\ell-1)/8})$ on $\mathcal G$.
After meeting use identical increments. A first hit in the cold phase
thus requires either coupling failure or a hit by the comparison copy
during its short prefix or cold phase, apart from the negligible
initial exceptional events. Its full marginal law is correct by the
orthogonal Brownian transformation.

%% file: blocks.tex
\subsection{A second bound from energy dissipation}
For a long interval at high inverse temperature, the preceding proof
can require many Taylor expansions. We can exploit a different
constraint on motion. The drift follows the gradient, so fast motion
increases $H_0$ rapidly under the null, and $H_0/N$ has bounded
range on $\mathcal G$. This gives a bound on total squared speed
in drift time, with an allowance for Brownian motion.

In the sum $\mathsf C$ of Theorem~\ref{thm:info}, take any group
of successive intervals with union $I$, total duration $\Delta$
and drift time $A=\int_I\beta$. We may replace its cost by
\begin{equation}\label{eq:ecost}
 1+\sqrt{\Delta E_\beta(I)}+\big(E_\beta(I)A(1+\Delta)\big)^{1/3}.
\end{equation}
Write $\mathsf C_*$ for any resulting sum, using deterministic
disjoint groups. One may keep $\mathsf C_*=\mathsf C$ or always
charge $E_\beta(I_j)$ on an interval $I_j$, even when the Taylor
estimate is smaller. The bound holds for each choice exhibited,
without minimizing over partitions.
\begin{lemma}\label{lem:cost}
For polynomially bounded $\mathsf C_*$,
$\Prob_0(\mathcal I(M_T)>K \mathsf C_*)\le e^{-cN}$.
The divergence bound in Theorem~\ref{thm:info} holds with $\mathsf C_*$.
\end{lemma}
\begin{proof}
The proof of Theorem~\ref{thm:info} already controls
$\mathcal I(M_T)$ by $K(r+s+\mathcal E)$ and constructs the approximating
spaces on the unchanged intervals. We need only describe the
additional vectors and bound their error for a group using
\eqref{eq:ecost}. Under the null on $\mathcal G$ we have
\[
 \int_I\beta\norm{F(X)}^2/N\dd t\le K(1+\Delta)
\]
except with probability $e^{-cN}$. Indeed It\^o's formula for
$H_0(X)/N$ gives the displayed integrand as the contribution of
the drift field. The observable and its spherical Laplacian are
bounded by \eqref{eq:field} and the tensor bounds, and the bracket
cost is at most $K\Delta/N$. The error
probability follows by comparing the martingale with $K(1+\Delta)$.

For $E_\beta(I)=0$ we can use zero approximations. Otherwise, approximate
both $x$ and $x^{\otimes2}$ by their values at the left endpoints
of pieces to be chosen. The squared error on piece $j$ is at most
\[
 K\left(\Delta_j+A_j\int_{I_j}\beta\norm{F(X)}^2/N\dd t\right)
\]
by the vector noise estimate, Cauchy--Schwarz for the drift and
boundedness if $\Delta_j>1$. The contribution to $\mathcal E$ is weighted
by $E_\beta(I_j)$. To sum over pieces using only the duration and energy
of the group, we therefore cap $E_\beta(I_j)$ and $E_\beta(I_j)A_j$ separately.

Specifically, cut each piece at the
first occurrence of $E_\beta(I_j)=h$ or $E_\beta(I_j) A_j=k$ in the current piece,
using its own running integrals, where
\[
 h=\sqrt{E_\beta(I)/\Delta},\qquad
 k=(E_\beta(I)A/(1+\Delta)^2)^{1/3}.
\]
At most $E_\beta(I)/h$ pieces attain the first cap. At most
$\sqrt{E_\beta(I)A/k}$ attain the second since
$\sum_j\sqrt{E_\beta(I_j) A_j}\le\sqrt{E_\beta(I)A}$. Thus
the total contribution to $r+s+\mathcal E$ is at most a constant times
\[
  1+\underbrace{E_\beta(I)/h+h\Delta}_{\text{Brownian motion}}
   +\underbrace{\sqrt{E_\beta(I)A/k}+k(1+\Delta)}_{\text{drift energy}}.
\]
The displayed choices of $h,k$ balance the dimension and error terms
for the two caps separately, giving \eqref{eq:ecost}. Taking all spans and a union bound over
polynomially many estimates proves the probability bound. Finally
\eqref{eq:haar} and $M\preceq I_V$ on the exceptional event give the
divergence estimate.
\end{proof}

In particular the single group cost is at most
$1+2\sqrt{(1+T)E_\beta([0,T])}$ by $A\le\sqrt{T E_\beta([0,T])}$. This removes a logarithm
when the horizon is at least one and a uniform temperature cap is given.

%% file: longintro.tex
\Needspace{25\baselineskip}
\section{How much can an adaptive observer learn?}\label{sec:power}
We now establish a lower bound on the observation time required for recovery,
regardless of how the observer processes the trajectory. To rule out guessing a
particular spike in advance we take $u$ uniform and independent of the
other inputs. For the trajectory itself, rotation invariance gives the
same bound for every fixed spike. Write $\Prob_0$ and $\Prob_1$ for
the null and planted laws.

At constant inverse temperature $b$, take $\mathsf C_*=b^2 T$ below.
For a general schedule one may use $\int_0^T\beta^2$ or exhibit
any deterministic cost $\mathsf C_*$ allowed by Lemma~\ref{lem:cost}.

\begin{theorem}[Observation time and overlap]\label{thm:power}
Fix $c_*,a_{\rm tar},d>0$ and suppose
$c_*N^{1/4}\le\lambda=o(\sqrt{N/\log N})$.
There are $c,c'>0$ such that if
\[
 T+A\le N^d,\qquad A=\int_0^T\beta,\qquad
 \mathsf C_*\le c M_*=cN^2/\lambda^4 ,
\]
then for each fixed spike
\[
 \Prob_1\big\{\sup_{t\le T}|m(X_t)|>a_{\rm tar}/\lambda\big\}
 \le e^{-c'N/\lambda^2}.
\]
For a uniform spike, let $v_1,\ldots,v_{n_{\rm out}}$ be a polynomial-size list
of unit vectors constructed by any prescribed rule from the trajectory
and independent randomness. Then
\[
 \Prob_1\big\{\max_{i\le n_{\rm out}}|\ip u{v_i}|>a_{\rm tar}/\lambda\big\}
 \le e^{-c'N/\lambda^2}.
\]
\end{theorem}

For fixed $b>0$ this excludes recovery in time $c_b M_*$ for
sufficiently small $c_b$, matching the order of Theorem~\ref{thm:fast}
in the common signal and temperature range. Section~\ref{sec:applications}
will allow resets based on the observed path.

The same theorem also limits what changing the temperature can
achieve. At $\lambda=C N^{1/4}$ the allowed cost is of order $N$.
If $\beta\le C_\beta N^a$ with fixed $C_\beta>0$ and $0\le a<1$, the single group
estimate \eqref{eq:ecost} bounds the cost by $1+2C_\beta N^a\sqrt{T(1+T)}$.
Thus the theorem rules out recovery through $c N^{1-a}$ for
sufficiently small $c$, independently of the number of switches.
This includes every horizon $N^d$ with $a+d<1$.
At posterior inverse temperature $\lambda/2$ the time bound is of
order $N^{3/4}$ from a uniform start.

Still at $\lambda=C N^{1/4}$, take a polynomial horizon and a bounded
number of monotone pieces. For polynomial heights the dyadic estimate preceding
Corollary~\ref{cor:peak} gives failure when $A\le c N/\log N$.
For arbitrary heights, $A\le c\sqrt N$ suffices to keep the
uninterrupted path within $O(1/\lambda)$ with high probability.
Indeed the dilated schedule of that corollary has cost
$O((A+\log N)^2)$. Apply the theorem to it at radius $a_{\rm tar}/\lambda$,
choosing $a_{\rm tar}$ small enough that the signal Lipschitz bound up to twice
this radius is at most one. The same coupling then transfers
confinement to twice this radius on the original clock.

\subsection{The obstruction to a direct entropy argument}\label{sec:rare}
At time $M_*=N^2/\lambda^4$ and fixed inverse
temperature, \eqref{eq:kl} and marginalization bound the path entropy by a constant
times $p_*=N/\lambda^2$. This is the exponent in a spherical tail
at overlap $1/\lambda$. There is a difficulty even if the constant
is very small. The entropy is
$D_{\rm KL}(\mathsf P_0^X\Vert\mathsf P_1^X)$. To see the problem with this
direction, let $\mathsf P$ be any law and $A$ a rare event of positive
probability. The mixture
$\mathsf Q=\tfrac12\mathsf P+\tfrac12\mathsf P(\,\cdot\mid A)$
satisfies $D_{\rm KL}(\mathsf P\Vert\mathsf Q)\le\log 2$ even though
$\mathsf Q(A)\ge1/2$.

Instead, fix the observations under the null. Each proposed output
is now fixed, while $u$ remains uniform. Its chance of absolute overlap above
$d_*$ with this output is at most $2e^{-c p}$, where $p=Nd_*^2$.
The challenge is to preserve exponential decay when we weight
directions by the observed likelihood of a spike.

An adaptive observer can concentrate many measurements along a few
directions. Once we fix the spike coordinates in their span, a
potentially large term in the log likelihood is quadratic in the
remaining coordinates. We absorb it into the law of the direction
of a centered Gaussian. Two difficulties remain. The covariance depends
on the spike coordinates we fixed, so the comparison must respect that
conditioning. Also, the likelihood could be large on a set that is rare
even under this Gaussian. We test for the first large discrepancy
as the observations arrive. The crossing can depend on the hidden
spike, so we will apply the likelihood formula separately at a mesh
of times chosen using only the observations.

\subsection{The Gaussian experiment}\label{sec:experiment}
The two observation models have different clocks. In both, the
conditional covariance of the tensor measures how much information
has accumulated. By \eqref{eq:direct}, a path of duration $T$ at $b$
costs at most $4b^2T$ in this measure and $d$ exact vector queries
cost at most $3d$. We now give the common argument.

Let $W\in(\R^N)^{\otimes3}$ be a raw array of independent standard
normals under the null. Under planting at $u$ change its mean to
$\theta=\theta(u)=\Gamma u^{\otimes3}$, where $\Gamma=\lambda\sqrt N$.
Thus $\mathrm{Sym}(W)$ has the law of $G$ under the null and of $Y$
under planting.
The conditional law of the observation history given $W$ is the same
in both experiments and independent of $u$. Independent algorithmic
seeds may be observed at the outset. In particular, under the null
an auxiliary uniform $u$ is independent of the joint array and history.
On a deterministic finite horizon $T$, let $(\mathcal F_\tau)$ be the
observation filtration with its usual augmentation. Assume that
\[
 W\mid\mathcal F_\tau\ \sim\ \mathcal N(g_\tau,I-M_\tau)
 \qquad\text{under the null}.
\]
Here $I$ acts on cubic arrays. The processes $g,M$ are continuous,
adapted and start at zero. The operator $M$ is nondecreasing in
positive semidefinite order and its range consists of symmetric
tensors. By total variance on their orthogonal complement, $g$ is
symmetric too. For a trajectory, Section~\ref{sec:rank} gives
$P=I-M$ for the remaining covariance and $g=P V_{\rm path}$ for
the conditional mean. In the pure query experiment $M$ is a
projector after each completed measurement, but can have an eigenvalue
strictly between zero and one during a partial reveal.

The posterior formula holds at every bounded observation stopping
time $\tau$. Indeed the conditional characteristic functions are continuous
closed martingales, so apply optional sampling on a countable dense
set of frequencies and then continuity in the frequency.
Suppress the time index. For any deterministic prior shift $\xi$,
conditioning the prior density ratio gives the observation likelihood
\begin{equation}\label{eq:score}
 L(\xi)=\E_0[e^{\ip \xi W-\norm\xi^2/2}\mid\mathcal F_\tau]
       =\exp\{\ip \xi g-\ip \xi{M\xi}/2\},\qquad \E_0 L(\xi)=1 .
\end{equation}
Tilting the conditional Gaussian gives posterior mean
$g+(I-M)\xi$ and covariance $I-M$ under this shift. We will also
need an increment bound. Under its own law the posterior mean is
a continuous martingale with bracket matrix $M$, since its outer
product plus $I-M$ is the conditional second moment of $W$.

The two types of pairing in \eqref{eq:haar} suggest tracking the
total variance removed and the reduction along the trace directions.
Recall
\[
 \mathcal I(M)=\operatorname{tr}M/N+
   \sup_{\norm e=1}\ip{S_e}{MS_e},\qquad S_e=\mathrm{Sym}(e\otimes I_N).
\]
The realized value is random. Its deterministic budget will depend
on the overlap we wish to exclude.
\begin{center}
\small
\begin{tabular}{@{}ll@{}}
\toprule
Symbol & Meaning in the Gaussian experiment\\
\midrule
$X,\ x=X/\sqrt N$ & A position and its unit direction, with $m(X)=\ip ux$\\
$g,\ M$ & Posterior mean and covariance removed under the null\\
$D_M$ & Normalized partial trace of $M$ on $\R^N$\\
$\mathcal I(M),\ \mathcal H$ & Realized information and its budget\\
$d_*,\ p=Nd_*^2$ & Target overlap scale and spherical tail exponent\\
$q$ & Eigenvalue threshold for $D_M$\\
\bottomrule
\end{tabular}
\end{center}
Hereafter $K$ denotes bounds independent of the small fixed
parameter $s$ for all sufficiently large $N$.

\Needspace{13\baselineskip}
\begin{theorem}[Adaptive Gaussian observations]\label{thm:experiment}
Take a uniform spike and $1\le\lambda=o(\sqrt{N/\log N})$. Put
\[
 q=s^2N/\lambda^2,\qquad A_0\log N\le p\le\min(q,\sqrt N),\qquad
 d_*=\sqrt{p/N},\qquad \sigma=\lambda d_*\le s.
\]
Suppose that for some $c_{\rm obs}>0$ independent of $s$,
\begin{equation}\label{eq:obs}
 \Prob_0\{\mathcal I(M_T)>\mathcal H\}\le e^{-c_{\rm obs} N},\qquad
 \mathcal H=s^6\min(pq,N).
\end{equation}
For all sufficiently small fixed $s>0$ depending on $c_{\rm obs}$
and sufficiently large $A_0$, any prescribed polynomial-size list of
$\mathcal F_T$-measurable unit vectors has maximum absolute overlap
with $u$ at most $7d_*$ except with probability $e^{-\Omega(p)}$
under planting. Here $A_0$ may depend on the polynomial exponent.
\end{theorem}

\subsection{Separating the well observed directions}\label{sec:cutoff}
Work at a bounded observation stopping time with
$\mathcal I(M)\le2\mathcal H$ almost surely. This factor of two gives
room to stop when the budget is exceeded. Through
Proposition~\ref{lem:dyson}, high probability refers to the null law at
this time.

To measure information about one slice of the tensor, fix a direction
$v$ in the first slot. For a matrix $A$ define the insertion map
$\iota_v A=\mathrm{Sym}(v\otimes A)$. Its adjoint takes a slice of
the symmetrized array. The conditional mean of this slice and the
reduction in its covariance are
\[
 g[v]=\iota_v^*g,\qquad C_v=\iota_v^*M\iota_v .
\]
Rank directions by the total variance removed in each slice. This
defines a positive semidefinite matrix $D_M$ by its quadratic form,
\[
 \ip v{D_M v}=\operatorname{tr}C_v/N,\qquad
 \operatorname{tr}D_M=\operatorname{tr}M/N\le 2\mathcal H .
\]
The trace identity follows because $\sum_i \iota_{e_i}\iota_{e_i}^*$ is the
orthogonal projection onto symmetric tensors for any orthonormal basis
$(e_i)$. As $M$ increases in matrix order so does $D_M$.

The trace bound limits how many eigenvalues can exceed $q$.
Let $S$ be the span of the corresponding eigenvectors and $P_S$
the orthogonal projection onto $S$. Then
\[
 r=\dim S\le 2\mathcal H/q\le2s^6p .
\]
Under the null $u$ is independent of the observations, so
$\E_0[N\norm{P_Su}^2\mid\mathcal F_\tau]=r$. Thus a budget of order
$pq$ with small constant keeps the mean squared projection a small
fraction of $d_*^2=p/N$.

For Theorem~\ref{thm:power} we can take $p=q$, so the budget is
quadratic in the tail exponent. Choose
$p=q=s^2p_*$ and $s$ small enough that $q\le\sqrt N$ and
$7s\le a_{\rm tar}$. Then $p\gg\log N$ and
\[
 7d_*=7s/\lambda,\qquad \mathcal H=s^6q^2=s^{10}M_* .
\]
Now \eqref{eq:direct} suffices at fixed temperature.
Lemma~\ref{lem:cost} gives \eqref{eq:obs} for the more general
cost if $c$ is small. Allowing $p<q$ gives the profile in
Corollary~\ref{cor:profile}. In both cases we will use
\[
 1\ll \mathcal H\le N,\quad \sqrt{\mathcal H}\le s^3q,\quad
 \lambda\sqrt{\mathcal H}\le s^4\sqrt{Np},\quad
 \sigma\sqrt{\mathcal H}\le s^4p .
\]

The projection $P_S$ suffices for conditioning, but it can jump
when an eigenvalue crosses $q$. To control the overshoot at the
first crossing of a test threshold, we use a continuous cutoff in
the tests. Let $P_*=f(D_M)$, where $f$ is zero up to $q$, affine
from zero to one on $[q,2q]$, and one thereafter.
Set
\[
 Q_*=I-P_*,\qquad u_P=P_*u,\qquad u_Q=Q_*u .
\]
Both operators are positive contractions. The two components sum
to $u$ but need not be orthogonal since $P_*^2$ can differ from $P_*$.
The identity $P_*=P_*P_S$ lets us fix $u_P$ by conditioning on the
sharp projection $P_Su$. The bound $Q_*D_MQ_*\preceq 2qI$ limits
how much information can remain in the directions used to form $u_Q$.

For the spike $\theta$, the score $\ip{\theta}g$ in \eqref{eq:score}
is cubic in $u$ and the penalty $\ip{\theta}{M\theta}/2$ has degree
six. Expand $\theta=\Gamma(u_P+u_Q)^{\otimes3}$. The terms with one
factor $u_P$ sum to $3\Gamma\iota_{u_P}(u_Q u_Q^\top)$. Once we fix $u_P$,
their contribution to the score is quadratic in $u_Q$. The spectral
estimates below use rotational symmetry in the full space, so we
substitute $u_Q=u-u_P$ in this term and collect the corrections with
at least two factors of $u_P$. This gives
\[
 \theta=h+\ell+j,\qquad
 \begin{aligned}
 h&=3\Gamma\iota_{u_P}(uu^\top),\quad \ell=\Gamma(Q_*u)^{\otimes3},\\
 j&=\Gamma\big(u_P^{\otimes3}-3\iota_u(u_Pu_P^\top)\big).
 \end{aligned}
\]
The decomposition uses $u_P=P_*u$. To estimate the three polynomials
we hold $u_P$ fixed while varying their argument. For example,
$h(v)=3\Gamma\iota_{u_P}(vv^\top)$ uses the same $u_P$ for every $v$,
including when we differentiate. We impose $u_P=P_*u$ again when
applying the estimates at $u$. With $\zeta=3\lambda u_P$ and
$y=\sqrt N u$ we have
\[
 h=h_\zeta(y)=\iota_\zeta(yy^\top)/\sqrt N,\qquad
 \log L(h)=\frac{y^\top g[\zeta] y}{\sqrt N}
       -\frac{\ip{yy^\top}{C_\zeta(yy^\top)}}{2N}.
\]
Even when $\norm{u_P}\le 2d_*$ and hence $\norm\zeta\le6\sigma$,
the estimate $\norm g_{\rm inj}=O(\sqrt N)$ below gives only
$O(N\sigma)$ for the quadratic term. This can be much larger than
$p=Nd_*^2$, the exponent in the spherical tail we need to preserve.

To cancel the quadratic term, we change the distribution of
directions on the sphere. Let $\varphi_\zeta$ be the density of
$Z/\norm Z$ relative to uniform measure for $Z\sim\mathcal N(0,R)$
with $R=R(\zeta)$ positive definite. At fixed $\zeta$, the only
part of $\log\varphi_\zeta(u)$ that depends on $u$ is
$-(N/2)\log a$, where $a=u^\top R^{-1}u$. Its linearization at
$a=1$ is the quadratic form $-(N/2)u^\top(R^{-1}-I)u$ on the unit
sphere. We choose $R$ to match this form to the quadratic part of
$\log L(h)$, including the contribution from the quartic penalty.
As we prove in \eqref{eq:cancel}, this leaves
\[
 \log L(h)-\log\varphi_\zeta(u)
 =\Psi(\zeta)-\frac{J_4(y)}{2N}
   +\frac N2(1-a+\log a).
\]
The final term is nonpositive. The polynomial $J_4$ is the quartic
with its constant and quadratic Gaussian components removed. It
remains to control its fluctuations and the constant $\Psi(\zeta)$.
The derivative of $\Psi$ will control the mean gradient of the
remaining term $\ip{g-Mh}\ell$.

Lemma~\ref{lem:tilt} compares centered exponential moments to estimate
how conditioning changes a spectral trace on the $\sqrt{\mathcal H}$
scale. Proposition~\ref{lem:dyson} uses this to control the trace of $R$
uniformly in $\zeta$, bounding both $\Psi$ and its derivative through
\eqref{eq:psiEuler}. Proposition~\ref{lem:residual} then bounds the
remaining log likelihood ratio near a set of Gaussian probability
at least $1/4$. Concentration enlarges this set at small cost.
Section~\ref{sec:tests} treats the exceptional directions by
the crossing argument. It conditions on $P_Su$ before comparing
angular laws, since the covariance itself varies with $u_P$.

\paragraph{Uniform bounds for tensor slices.}
For every unit $v$ we have $\operatorname{tr}C_v\le2N\mathcal H$
and $\ip{I_N}{C_v I_N}\le2\mathcal H$, the latter by $\iota_v I_N=S_v$.
An adaptive rule can select $v$ using the observations, so we
need bounds uniform over all slices.
Except on an observable event of null probability $e^{-c_1N}$, we have
simultaneously for all unit $v$
\begin{align}
 \norm g_{\rm inj}&\le K\sqrt N,\qquad
 \norm g_{\rm F}\le K\sqrt{N\mathcal H},\qquad
 |\operatorname{tr} g[v]|\le K\sqrt{N\mathcal H},\label{eq:gsize}\\
 \left|\norm{g[v]}_{\rm F}^2-\operatorname{tr} C_v\right|
 &\le K N\sqrt{\mathcal H} .\label{eq:gfrob}
\end{align}
Here and below $c_1$ may decrease but stays bounded away from zero
as $s$ decreases. For the injective norm and trace bounds apply
\eqref{eq:score} to scalar multiples of a product of three unit vectors
and of $\iota_v I_N$, respectively. These scalar scores are sub-Gaussian
with variance proxies $1$ and $2\mathcal H$, so fixed-mesh sphere nets suffice.

For the squared norms average the scalar likelihood over Gaussian
test tensors. To get both tails use also
$\E_0\exp(i\ip \xi g+\ip \xi{M\xi}/2)=1$, obtained by dividing
the conditional characteristic function by its prior counterpart.
Take $\xi=\iota_v A$ with independent $\mathcal N(0,\delta)$ entries in $A$.
Gaussian integration in the two identities gives, for $\pm$ signs
respectively,
\[
 \E_0\frac{\exp\{\pm\delta\ip{g[v]}{(I\pm\delta C_v)^{-1}g[v]}/2\}}
 {\det(I\pm\delta C_v)^{1/2}}=1 .
\]
Fubini holds for $0<\delta<1$ since $C_v\preceq I$.
By $\log(1+x)\le x$ the log integrand is at least
$\pm(\delta/2)(\norm{g[v]}_{\rm F}^2/(1\pm\delta)-\operatorname{tr}C_v)$.
Markov's inequality at $\exp(KN)$ on a $1/4$-net of size $\le9^N$
therefore bounds the error in \eqref{eq:gfrob} on the net by
$K(N/\delta+\delta N\mathcal H)$. Take $\delta=1/\sqrt{\mathcal H}$. The difference inside the
absolute value is a quadratic form in $v$, so passing to the whole
sphere costs at most a factor two. The real calculation with a full
standard Gaussian test array and $\operatorname{tr}M\le2N\mathcal H$ gives
the Frobenius bound on $g$.

%% file: resolvent.tex
\input{tilt}

\input{tiltcouple}

\input{tiltcov}

\subsection{Choosing the Gaussian covariance by matching the quadratic term}

Return to the shift $h_\zeta(y)=\iota_\zeta(yy^\top)/\sqrt N$.
For fixed $u_P$ and $\zeta=3\lambda u_P$, evaluating it at
$y=\sqrt N u$ gives the quadratic term $3\Gamma\iota_{u_P}(uu^\top)$.
Subtract from its log likelihood the log density of $\mathcal N(0,R)$ relative to
$\mathcal N(0,I)$. We choose $R$ to make the expected difference
under $Z\sim\mathcal N(0,R)$ stationary in $R$. This removes the
quadratic term in the Gaussian orthogonal expansion of the difference,
as we verify in Proposition~\ref{lem:residual}.

For a covariance $D$ on matrices and an $N\times N$ matrix $U$, define
\[
 (\eta_D(U))_{ik}=\sum_{j,l}D_{ij,kl}U_{jl},\qquad
 \mathcal A_\zeta^{(2)}U=C_\zeta U+2\eta_{C_\zeta}(U).
\]
Thus $\eta_D(U)=\E[AUA]$ for a centered symmetric Gaussian matrix
$A$ with covariance $D$. In the quartic penalty, pairing within
each copy of $ZZ^\top$ gives $C_\zeta$ and the two cross pairings give
$2\eta_{C_\zeta}$. Both $R$ and the identity $I$ in the Gaussian
comparison act on $\R^N$. Our objective is
\begin{align*}
 \mathcal V_\zeta(R)
 &=\E\log L(h_\zeta(Z))-D_{\rm KL}(\mathcal N(0,R)\Vert\mathcal N(0,I))\\
 &=\frac{\operatorname{tr}(g[\zeta] R)}{\sqrt N}
 -\frac{\ip R{\mathcal A_\zeta^{(2)}R}}{2N}
 +\frac{\log\det R-\operatorname{tr}R+N}{2}.
\end{align*}
Both contractions are self-adjoint on symmetric matrices.
Differentiating in $R$ gives the stationary equation
\begin{equation}\label{eq:dyson}
 R(\zeta)^{-1}=I-2g[\zeta]/\sqrt N+2\mathcal A_\zeta^{(2)}R(\zeta)/N .
\end{equation}
Use the solution near $I$ and put $\Psi(\zeta)=\mathcal V_\zeta(R(\zeta))$.

The choice of $R$ has two consequences. First, the quadratic
terms cancel when we compare the likelihood to the density
$\varphi_\zeta$ of $Z/\norm Z$ relative to uniform measure.
For real $\zeta$ and unit $u$, \eqref{eq:cancel} below gives
\[
 \log L(h_\zeta(\sqrt N u))-\log\varphi_\zeta(u)
 \le \Psi(\zeta)-\frac{J_4(\sqrt N u)}{2N},
\]
where $J_4$ is the quartic with its constant and quadratic Gaussian
terms removed. Second, stationarity lets us differentiate $\Psi$
while holding $R$ fixed. We will use this fact twice, first to
control $\Psi$ itself and then to bound the gradient of the
remaining odd polynomial in Proposition~\ref{lem:residual}.

The key to both bounds is the identity
$2\ip\zeta{\nabla\Psi(\zeta)}=\operatorname{tr}R(\zeta)-N$,
proved in \eqref{eq:psiEuler}. To recover the whole gradient from
the radial derivative, we allow complex $\zeta$ and use Cauchy's formula.
We extend the pairings bilinearly, so $C_\zeta=\iota_\zeta^\top M \iota_\zeta$
and $g[\zeta]=\iota_\zeta^\top g$. Near $I$ we use
$\operatorname{tr}\log R$ for $\log\det R$. Norms retain their usual
absolute values.

\begin{proposition}[Covariance and normalization error]\label{lem:dyson}
Use $\mathcal H$ from \eqref{eq:obs} and the bounded observation stopping time
above, with $\mathcal I(M)\le 2\mathcal H$ almost surely. Fix $L_{\rm rad}>0$. For all
sufficiently small fixed $s>0$, outside an observable event of null-law
probability at most $e^{-cN}$, equation~\eqref{eq:dyson} has a unique
solution with $\norm{R-I}_{\rm op}\le1/2$ for $\norm\zeta\le L_{\rm rad}\sigma$.
It is analytic, positive definite for real $\zeta$, and satisfies
$\norm{R-I}_{\rm op}\le K\norm\zeta$ and
$\norm{R-I}_{\rm F}\le K\norm\zeta\sqrt{\mathcal H}$. Uniformly on this ball,
\begin{equation}\label{eq:smallpsi}
 |\Psi(\zeta)|+\sigma\norm{\nabla\Psi(\zeta)}+|\operatorname{tr}R(\zeta)-N|
 \le K_{L_{\rm rad}} \sigma\sqrt{\mathcal H}\le K_{L_{\rm rad}} s^4p .
\end{equation}
The constants are independent of $s$.
\end{proposition}

The hard part is to estimate $\operatorname{tr}R-N$. The direct bound
\[
 |\operatorname{tr}(R-I)|\le\sqrt N\,\norm{R-I}_{\rm F}
\]
loses a factor of $\sqrt N$. Instead, we construct a random inverse
$\mathcal Q$ from a slice of the original tensor. Its conditional mean
approximately solves \eqref{eq:dyson}, while its unconditional mean
has trace $N+O(1)$. This reduces the problem to estimating how much
conditioning changes the mean trace of $\mathcal Q$, precisely the type of
question addressed by Lemma~\ref{lem:tilt}.

We first quantify how accurately the conditional mean must satisfy
the equation. For an invertible symmetric matrix $P$, write
\[
 E_\zeta(P)=P^{-1}-I+2g[\zeta]/\sqrt N
                   -2\mathcal A_\zeta^{(2)}P/N .
\]
We use the operator norm for inversion, the Frobenius norm for
Gaussian fluctuations and the nuclear norm for the trace.

\begin{lemma}[Stability of the covariance equation]\label{lem:covstable}
Assume $\mathcal I(M)\le2\mathcal H$ and
\eqref{eq:gsize}--\eqref{eq:gfrob}. For $\norm\zeta\le c_0$ with
$c_0>0$ sufficiently small, \eqref{eq:dyson} has a unique solution
in $\norm{R-I}_{\rm op}\le1/2$. It is analytic in $\zeta$,
positive definite for real $\zeta$, and satisfies
\[
 \norm{R-I}_{\rm op}\le K\norm\zeta,\qquad
 \norm{R-I}_{\rm F}\le K\norm\zeta\sqrt{\mathcal H}.
\]
For every symmetric $P$ in the same ball,
$\norm{P-R}\le K\norm{E_\zeta(P)}$ in each of the three norms.
\end{lemma}

\begin{proof}
If $D$ has norm at most $d$
as an operator on matrices with Frobenius norm, testing
$\eta_D(U)$ against two unit vectors gives
$\norm{\eta_D(U)}_{\rm op}\le d$ for a unit rank-one input $U$.
Indeed the resulting scalar tests $D$ between two rank-one matrices
of Frobenius norm one. Summing a singular value decomposition gives
$\norm{\eta_D(U)}_{\rm op}\le d\norm U_1$. It follows that
\[
 \norm{\eta_D(U)}\le Nd\norm U,\qquad
 \norm{DU}\le\sqrt N d\norm U
\]
for any of the three norms, by comparison with operator and nuclear
norms in the first estimate and with Frobenius norm in the second.

Apply this with $D=C_\zeta$, $d=\norm\zeta^2$. Since
$\norm{g[\zeta]}_{\rm op}\le K\sqrt N\norm\zeta$, for $\norm\zeta\le c_0$
with $c_0>0$ a small absolute constant the right side of
\eqref{eq:dyson} is within $1/4$ of $I$ in operator norm whenever
$\norm{R-I}_{\rm op}\le1/2$. Inverting it maps that ball into itself
and contracts each of the three distances by a factor at most
$K c_0^2\le1/2$, by the inverse difference identity. This gives
uniqueness and, by uniform convergence of the iterates, analyticity.
For real $\zeta$ the iterates starting at $I$ are real symmetric,
with eigenvalues in $[1/2,3/2]$.
If $\Phi(P)$ denotes the inverse of the right side of
\eqref{eq:dyson} evaluated at $P$, then
\[
 \norm{P-R}\le 2\norm{P-\Phi(P)}
 =2\norm{P E_\zeta(P)\Phi(P)}\le K\norm{E_\zeta(P)}.
\]
Only the bound on $\norm g_{\rm inj}$ and $0\preceq M\preceq I$
were needed for this contraction and the operator norm estimate
at $P=I$.

For real unit $v$, $\norm{g[v]}_{\rm F}\le K\sqrt{N\mathcal H}$
by \eqref{eq:gfrob}. Also
$\norm{C_v I}_{\rm F}^2\le\ip I{C_v I}\le2\mathcal H$.
The positive semidefinite matrix $\eta_{C_v}(I)$ has trace
$\operatorname{tr}C_v\le2N\mathcal H$ and operator norm at most $N$.
Thus $\norm{\mathcal A_v^{(2)} I}_{\rm F}\le K N\sqrt{\mathcal H}$.
Polarization extends the two bounds to complex $\zeta$ with factors
$\norm\zeta$ and $\norm\zeta^2$, respectively, up to absolute constants.
Apply the Frobenius estimate at $P=I$.
\end{proof}

To see which inverse to use, fix a real unit $v$ and write
$\zeta=zv$ with $z$ complex. The matrix $Y_{\rm sl}=\iota_v^*W$ has
conditional mean $g[v]$. Replacing $g[v]$ by $Y_{\rm sl}$ in the
linear part of \eqref{eq:dyson} suggests inverting
$I-2zY_{\rm sl}/\sqrt N$. The appeal of an inverse $\mathcal Q$ is that
$\mathcal Q^{-1}\mathcal Q=I$ contains a product of the slice with $\mathcal Q$. Gaussian
integration by parts then differentiates $\mathcal Q$, producing two factors
of $\mathcal Q$ and one copy of the conditional covariance $C_v^0-C_v$.
We want the contribution from $C_v$ and must compensate for the
prior covariance $C_v^0$.

Two modifications suffice. We add a scalar shift to cancel the
leading prior contribution. We also truncate the tensor to keep
the inverse bounded throughout a fixed complex disk. Let $\Pi$ be
Frobenius metric projection onto the closed convex set
$\{w:\norm{\mathrm{Sym}(w)}_{\rm inj}\le K_0\sqrt N\}$, with $K_0$ a large
fixed constant. The raw and truncated slices are
$Y_{\rm sl}=\iota_v^*W$ and $Y_\Pi=\iota_v^*\Pi(W)$, respectively.
Projecting before taking the slice keeps $Y_\Pi$ linear in $v$,
which will allow us to control all directions at once. Put
\[
 \sigma_0^2=\tfrac16,\qquad a=1+4\sigma_0^2 z^2,\qquad
 \mathcal Q_v(z)=\left(aI-\frac{2z}{\sqrt N}Y_\Pi\right)^{-1}.
\]
For $\mathcal Q=\mathcal Q_v(z)$ write $\overline{\mathcal Q}_0=\E_0 \mathcal Q$ and
$\overline{\mathcal Q}_1=\E_0[\mathcal Q\mid\mathcal F]$. Both means are evaluated
at a fixed $v,z$, using the prior and conditional Gaussian laws
of $W$ under the null.

\begin{lemma}[Approximating the covariance by a random inverse]\label{lem:inverse}
Under the hypotheses of Lemma~\ref{lem:covstable}, for every real
unit $v$ and $|z|\le c_0$ with $c_0$ sufficiently small,
\[
 \norm{\overline{\mathcal Q}_0-I}_1\le K,\qquad
 \norm{\overline{\mathcal Q}_1-R(zv)}_1
 \le K\big(1+|z|^2|\operatorname{tr}\overline{\mathcal Q}_1-N|\big).
\]
In particular,
\[
 \boxed{\displaystyle
 |\operatorname{tr}R(zv)-N|
 \le K\left(1+
   \left|\E_0[\operatorname{tr}\mathcal Q\mid\mathcal F]
                  -\E_0\operatorname{tr}\mathcal Q\right|\right).}
\]
\end{lemma}

\begin{proof}
First we identify the contribution that determines $a$. Expanding
the six permutations in $C_v^0=\iota_v^*\iota_v$ gives, for symmetric $U$,
\begin{equation}\label{eq:raweta}
 \eta_{C_v^0}(U)=\sigma_0^2\big[
 (\operatorname{tr}U)(I+vv^\top)+U+v(Uv)^\top+(Uv)v^\top
 +(v^\top Uv)I\big].
\end{equation}
For $\norm U_{\rm op}\le2$, the term
$\sigma_0^2(\operatorname{tr}U)I$ can have nuclear norm of order
$N^2$. All the others have nuclear norm $O(N)$, since the term
$(\operatorname{tr}U)vv^\top$ has rank at most one. The shift
$a-1$ compensates for the first term at $\operatorname{tr}U=N$.

Under either Gaussian law, $W$ lies in the interior of the projection
set except with probability $e^{-cN}$. This follows from three
fixed-mesh nets, \eqref{eq:gsize} and $I-M\preceq I$ on the raw
tensor space. For all $W$,
shrinking $c_0$ if needed gives $\norm{\mathcal Q-I}_{\rm op}\le1/4$.
The inverse difference identity and nonexpansiveness of $\Pi$
make $\mathcal Q$ Lipschitz in $W$ with constant $K/\sqrt N$ in Frobenius norm.
Write $O_{\rm F}(h)$ and $O_1(h)$ for errors bounded by $Kh$ in
Frobenius and nuclear norm, respectively.

Use $\E$ for expectation under either law. Write $\mu,D$ for the
mean and covariance of $Y_{\rm sl}$ under that law and put
$\overline{\mathcal Q}=\E \mathcal Q$. Our goal is an error of order $N^{-1/2}$ in
Frobenius norm, so the conversion to nuclear norm costs only a
bounded error. We claim
\begin{equation}\label{eq:condinverse}
 (a I-2z\mu/\sqrt N)\overline{\mathcal Q}-(4z^2/N)\eta_D(\overline{\mathcal Q})\overline{\mathcal Q}
 =I+O_{\rm F}(N^{-1/2}).
\end{equation}
In $\mathcal Q^{-1}\mathcal Q=I$, replacing $Y_\Pi$ in the first factor by $Y_{\rm sl}$
costs $O_{\rm F}(e^{-cN})$ in expectation by Cauchy--Schwarz.
Gaussian integration by parts gives
\[
 \E[(Y_{\rm sl}-\mu)\mathcal Q]=(2z/\sqrt N)\E[\eta_D(\mathcal Q)\mathcal Q]+O_{\rm F}(e^{-cN}).
\]
In the interior of the convex set, $\Pi$ is the identity on a
neighborhood of $W$, so the differential of $\mathcal Q$ there is
$(2z/\sqrt N)\mathcal Q \iota_v^*(\dd W)\mathcal Q$, giving in entry $(i,k)$ the
contraction $\sum_{j,l,h}D_{ij,lh}\E[\mathcal Q_{jl}\mathcal Q_{hk}]$ times
$2z/\sqrt N$. The last two covariance indices are interchangeable.
For the conditional law use independent standard Gaussian coordinates
$\xi$ in $W=g+(I-M)^{1/2}\xi$. Since the square root is a contraction,
both the displayed derivative and the actual weak derivative with
respect to $\xi$ are bounded by $K/\sqrt N$ per entry, even for
singular covariance. The same argument with $g=M=0$ covers the prior.
Thus the exceptional part is exponentially small after summing
polynomially many entries.

To replace $\E[\eta_D(\mathcal Q)\mathcal Q]$ by
$\eta_D(\overline{\mathcal Q})\overline{\mathcal Q}$, center the inverse
by writing $\Delta_{\mathcal Q}=\mathcal Q-\overline{\mathcal Q}$.
The two cross terms have mean zero. Gaussian Poincar\'e on the
real and imaginary parts gives
$\E|\ip U{\Delta_{\mathcal Q}}|^2\le K\norm U_{\rm F}^2/N$
for each deterministic matrix $U$. Sum this estimate over
the entries of $\eta_D(\Delta_{\mathcal Q})$ to get
\[
 \E\norm{\eta_D(\Delta_{\mathcal Q})}_{\rm F}^2
 \le K\norm D_{\rm HS}^2/N\le KN
\]
since $0\preceq D\preceq I$ on the matrix space. As $\norm{\Delta_{\mathcal Q}}_{\rm op}\le K$,
the error $(4z^2/N)\E[\eta_D(\Delta_{\mathcal Q})\Delta_{\mathcal Q}]$ is
$O_{\rm F}(N^{-1/2})$, proving \eqref{eq:condinverse}.

\input{rawtrace}

\begin{proof}[Proof of Proposition~\ref{lem:dyson}]
On the event of Lemma~\ref{lem:uniformtrace}, Lemma~\ref{lem:covstable}
gives the analytic solution and the two norm bounds on a fixed ball.
By Lemma~\ref{lem:inverse}, \eqref{eq:strongtrace} and $\mathcal H\ge1$,
\[
 \sup_{\norm v=1,\,v\in\R^N,\ |z|\le c_0}
 |\operatorname{tr}R(zv)-N|\le K\sqrt{\mathcal H}.
\]
Stationarity of $\mathcal V_\zeta$ in $R$ lets us differentiate
$\Psi$ with $R$ held fixed. For the first equality below, use
linearity of $g[\zeta]$ and homogeneity of degree two of
$\mathcal A_\zeta^{(2)}$ in $\zeta$. For the second, multiply
\eqref{eq:dyson} by $R$ and take the trace.
\begin{equation}\label{eq:psiEuler}
 \ip\zeta{\nabla\Psi(\zeta)}=
 \frac{\operatorname{tr}(g[\zeta] R)}{\sqrt N}
 -\frac{\ip R{\mathcal A_\zeta^{(2)}R}}{N}
 =\frac{\operatorname{tr}R-N}{2}.
\end{equation}
Although this identity gives only the radial derivative, it holds
on every line $zv$ with real unit $v$. Write $\Psi=\sum_{j\ge1}\Psi_j$
in homogeneous polynomials, using $\Psi(0)=0$. Cauchy's formula on
$|z|=c_0/2$ gives $j|\Psi_j(v)|\le K\sqrt{\mathcal H}(2/c_0)^j$. The
polarization bound above costs at most $e^j$ to pass to the full
real multilinear norm, and splitting the inputs into real and
imaginary parts costs at most another $2^j$. This bounds derivatives
in every unit direction without summing over coordinates. Indeed
$\|\nabla\Psi_j(\zeta)\|\le K\sqrt{\mathcal H}
(4e/c_0)^j\|\zeta\|^{j-1}$ by inserting one unit direction.
Taking $L_{\rm rad}\sigma\le c_0/(8e)$ and summing gives
$\norm{\nabla\Psi(\zeta)}\le K_{L_{\rm rad}}\sqrt{\mathcal H}$ for sufficiently small $s$.
Integration from zero and \eqref{eq:psiEuler} give \eqref{eq:smallpsi}
since $\sigma\sqrt{\mathcal H}\le s^4p$.
\end{proof}

%% file: tilt.tex
\subsection{How much can conditioning change a spectral trace?}

Fix the observation stopping time above and let $\mathcal F$ denote
the information available then. Under the null, contracting the raw
array in a fixed real unit direction $v$ gives a symmetric matrix
$Y_{\rm sl}=\iota_v^*W$. With $C_v^0=\iota_v^*\iota_v$, the prior and
conditional laws of the slice are
\[
 Y_{\rm sl}\sim\mathcal N(0,C_v^0),\qquad
 Y_{\rm sl}\mid\mathcal F\sim\mathcal N(g[v],C_v^0-C_v).
\]
Up to a truncation, we will expand an inverse in powers of
$Y_{\rm sl}/\sqrt N$ to estimate $\operatorname{tr}R(\zeta)$.
The key identity \eqref{eq:psiEuler} below is
$2\ip{\zeta}{\nabla\Psi(\zeta)}=\operatorname{tr}R(\zeta)-N$.
This gives the radial derivative of the error in \eqref{eq:cancel}.

For a real symmetric matrix $\mathsf Z$ and a smooth function $f$, put
$F_f(\mathsf Z)=\operatorname{tr} f(\mathsf Z/\sqrt N)$. We need to bound the change
in the mean of $F_f(Y_{\rm sl})$ by $O(\sqrt{\mathcal H})$ with failure probability
exponentially small in $N$. Gaussian concentration for an
$O(1)$-Lipschitz statistic, transferred to its conditional mean by
Jensen's inequality, gives only $O(\sqrt N)$ at this confidence.
With the observation time fixed, use $\tau$ in this argument for
a real tilt parameter. To exploit the smaller information budget, form
\[
 \frac{\E[e^{\tau F_f(Y_{\rm sl})}\mid\mathcal F]}
      {\E e^{\tau F_f(Y_{\rm sl})}} .
\]
The ratio has null expectation one. Its logarithm is $\tau$ times
the change of mean plus the change in the \emph{centered} log moment
generating function. The next lemma bounds the latter by
$O(\tau^2\mathcal H/N)$, so that choosing
$|\tau|\asymp N/\sqrt{\mathcal H}$ balances the two contributions.

We give matrices the Frobenius inner product, and write
$\|\cdot\|_{\rm op},\|\cdot\|_{\rm F},\|\cdot\|_1$ for operator,
Frobenius and nuclear norms. Covariances act on matrices with
Frobenius geometry and vanish on skew matrices. Their operator and
Hilbert--Schmidt norms refer to this space. Use the convention
$\widehat f(t)=(2\pi)^{-1}\int e^{-itx} f(x)\dd x$.

\begin{lemma}[Comparison of centered exponential moments]\label{lem:tilt}
Fix $v$ as above. Put $D_0=C_v^0$. Suppose
$0\preceq C'\preceq D_0$, $\operatorname{tr} C'\le K N\mathcal H$,
$\ip{I_N}{C'I_N}\le K\mathcal H$, $1\le\mathcal H\le N$, and a symmetric
matrix $\mu$ satisfies
\[
 \norm\mu_{\rm F}+|\operatorname{tr}\mu|\le K\sqrt{N\mathcal H},
 \qquad \norm\mu_{\rm op}\le K\sqrt N .
\]
Let $f$ be real, smooth and compactly supported with
$\int(1+|t|^3)|\widehat f(t)|\dd t\le1$. Put
\[
 \mathcal L_\tau(\mu,D)=
 \log\E_{\mu,D}\exp\{\tau(F_f(\mathsf Z)-\E_{\mu,D} F_f(\mathsf Z))\}
\]
where $\E_{\mu,D}$ denotes expectation for $\mathsf Z\sim\mathcal N(\mu,D)$.
For real $\tau$ with $|\tau|\le cN$ and $c>0$ sufficiently small,
\begin{equation}\label{eq:tiltest}
 |\mathcal L_\tau(\mu,D_0-C')-\mathcal L_\tau(0,D_0)|
 \le K'\tau^2\mathcal H/N .
\end{equation}
\end{lemma}

\begin{proof}
We first change the mean while the covariance retains its rotational
symmetry. We then remove the covariance $C'$. Both steps use the
small curvature of $F_f$.

Write $F_f',F_f''$ for the gradient and Hessian. The first and second
Fourier moments give, respectively,
\[
 \norm{F_f'}_{\rm op}\le K/\sqrt N,\qquad
 \norm{F_f'(\mathsf Z)-F_f'(\widetilde{\mathsf Z})}\le(K/N)\norm{\mathsf Z-\widetilde{\mathsf Z}}
\]
with either operator or Frobenius norm in the second bound. Indeed
$F_f'(\mathsf Z)=f'(\mathsf Z/\sqrt N)/\sqrt N$, and differentiating $e^{it\mathsf Z/\sqrt N}$
in direction $J$ inserts $itJ/\sqrt N$ between unitary factors at
times $t(1-a)$ and $ta$, integrated over $0\le a\le1$.

Differentiating Gaussian averages in covariance direction $C'$
will produce $V=\operatorname{tr}(C'F_f'')$. To estimate changes
of $V$ along displacements bounded in operator or Frobenius norm,
we need its gradient in the corresponding dual norms. The third
Fourier moment gives
\begin{align}
 |F_f'''(\mathsf Z)[J,A,A]|&\le K N^{-3/2}\norm J_{\rm op}
                                      \norm A_{\rm F}^2,\nonumber\\
 \norm{V'}_1&\le K\mathcal H/\sqrt N,\qquad
 \norm{V'}_{\rm F}\le K\sqrt{\mathcal H/N}.
 \label{eq:Vder}
\end{align}
Three differentiations give traces of products with three insertions
among unitary factors, proving the first inequality. Write
$C'J=\sum_i\ip{A_i}J A_i$ by spectral decomposition. Summing the
first inequality over $A_i$ gives the nuclear bound by duality,
since $\sum_i\norm{A_i}_{\rm F}^2=\operatorname{tr}C'\le K N\mathcal H$.

For the Frobenius bound sum \emph{inside} each trace. By cyclicity the
two insertions of $A_i$ give $\sum_i A_i P A_i$ for a unitary $P$.
Its nuclear norm is at most $\sum_i\norm{A_i}_{\rm F}^2$ and its
operator norm at most $N$ by Cauchy--Schwarz. Indeed, for each
real unit vector $x$,
\[
 \sum_i\norm{A_i x}^2=
 \sum_j\ip{e_j x^\top}{C'(e_j x^\top)}\le N
\]
by $C'\preceq I$, and the same norm bound extends to complex vectors.
The Frobenius norm of the sum is therefore at most
$K N\sqrt{\mathcal H}$ by interpolation. Multiplying by $N^{-3/2}$
gives the last bound in \eqref{eq:Vder}.

%% file: tiltcouple.tex
To see how the tilt changes these derivatives in expectation,
we couple a Gaussian draw to a draw from its tilted law.
For parameters $(\mu,D)$ write $\nu_0=\mathcal N(\mu,D)$ and
$\dd\nu_\tau\propto e^{\tau F_f(\mathsf Z)}\dd\nu_0$, where $0\preceq D\preceq D_0$.
We drive two stationary diffusions with the same standard Brownian
motion $B_t^{\rm mat}$ on the space of symmetric matrices. In the coordinates
$\mathsf Z=\mu+D^{1/2}\xi$, with $\xi$ standard Gaussian before tilting,
the tilted negative log density of $\xi$ has Hessian at least $I/2$.
Indeed $\norm D_{\rm op}\le1$ and $|\tau|K/N\le1/2$. Thus the
Poincar\'e constant is at most two, also for $\mathsf Z$. The gradient
diffusion in these coordinates maps to
\[
 \dd \mathsf Z_t=\big[-(\mathsf Z_t-\mu)+\tau D F_f'(\mathsf Z_t)\big]\dd t+\sqrt{2D}\dd B_t^{\rm mat} .
\]
This holds even for singular $D$. With parameters fixed, two
solutions driven by the same noise contract in Frobenius norm
at rate at least $1/2$ by the Lipschitz estimate on $F_f'$.
Consequently we can couple stationary draws for different parameters
by starting in the remote past with common noise and taking the
mean square limit. Write $\mathsf Z_t^\tau$ for the stationary
process with tilt $\tau$. At fixed mean and covariance only the
drift changes, giving the displacement
\[
 \mathsf Z_0^\tau-\mathsf Z_0^0=\tau\int_0^\infty e^{-t}D F_f'(\mathsf Z_{-t}^\tau)\dd t .
\]

We first vary the mean, keeping the covariance fixed at $D_0$.
For symmetric $A$, symmetrization gives
$D_0 A=(A+v(Av)^\top+(Av)v^\top)/3$, so
$\norm{D_0 A}_{\rm op}\le\norm A_{\rm op}$. At this covariance
the displacement therefore satisfies
$\norm{\mathsf Z_0^\tau-\mathsf Z_0^0}_{\rm op}\le K|\tau|/\sqrt N$ at any mean.
Set $\Lambda(a)=\mathcal L_\tau(a\mu,D_0)$. Translating the Gaussian gives,
with the laws at mean $a\mu$,
\begin{align*}
 \Lambda'(a)&=\tau\ip\mu{(\nu_\tau-\nu_0)F_f'},\\
 \Lambda''(a)&=\tau(\nu_\tau-\nu_0)F_f''[\mu,\mu]
          +\tau^2\Var_{\nu_\tau}\ip\mu{F_f'} .
\end{align*}
Use the operator displacement and \eqref{eq:Vder} on the first
term of $\Lambda''$, and Poincar\'e and the Frobenius Lipschitz bound
on $F_f'$ on the second. Both are at most
$K\tau^2\norm\mu_{\rm F}^2/N^2$ in absolute value.

For $\Lambda'(0)$ the matrix $\tau(\nu_\tau-\nu_0)F_f'$ has operator
norm at most $K\tau^2/N^{3/2}$ by the same coupling. At zero
mean it is invariant under conjugation by rotations and reflections
fixing $v$, hence a linear combination of $I_N$ and $vv^\top$.
Consequently
\[
 |\Lambda'(0)|\le K\tau^2 N^{-3/2}
 (|\operatorname{tr}\mu|+|v^\top\mu v|)
 \le K\tau^2\sqrt{\mathcal H}/N .
\]
Taylor's formula and $\mathcal H\ge1$ give
$|\Lambda(1)-\Lambda(0)|\le K\tau^2\mathcal H/N$.

%% file: tiltcov.tex
It remains to change the covariance while keeping the mean fixed
at $\mu$. Set $D=D_0-aC'$, $0\le a\le1$. Differentiating
the Gaussian averages by two integrations by parts gives
\[
 \frac{\dd}{\dd a}\mathcal L_\tau(\mu,D)
 =-\frac\tau2(\nu_\tau-\nu_0)V
  -\frac{\tau^2}{2}\nu_\tau\norm{(C')^{1/2}F_f'}_{\rm F}^2 .
\]
We differentiate for $a<1$ and pass to the endpoint by continuity.
The second term suggests measuring the gradient in the directions
of removed covariance. This will also control the first term. We show
\begin{equation}\label{eq:tiltgrad}
 \nu_\tau\norm{(C')^{1/2}F_f'}_{\rm F}^2\le K\mathcal H/N .
\end{equation}

First take a tilted draw $\mathsf Z_{\rm ref}$ at $(0,D_0)$. By symmetry
$\E F_f'(\mathsf Z_{\rm ref})$ is a linear combination of $I_N,vv^\top$
with coefficients $O(N^{-1/2})$. Its squared contribution in
\eqref{eq:tiltgrad} is $O(\mathcal H/N)$ by $\ip{I_N}{C'I_N}\le K\mathcal H$
and $C'\preceq I$. For the centered part, Poincar\'e applied to
each unit linear functional of $F_f'(\mathsf Z_{\rm ref})$ bounds the
covariance operator by $K I/N^2$. Contracting with $C'$ now uses
$\operatorname{tr}C'\le K N\mathcal H$.

Next couple a tilted draw $\mathsf Z$ at $(\mu,D)$ to $\mathsf Z_{\rm ref}$.
This time the tilt is fixed. Drive the two stationary processes
with the same $B^{\rm mat}$, multiplied by $\sqrt{2D}$ and $\sqrt{2D_0}$
respectively. In the stationary integral equations split
\[
 D F_f'(\mathsf Z)-D_0F_f'(\mathsf Z_{\rm ref})
 =D\big(F_f'(\mathsf Z)-F_f'(\mathsf Z_{\rm ref})\big)-a C'F_f'(\mathsf Z_{\rm ref}).
\]
Since $(C')^2\preceq C'$, the reference estimate bounds the
second term. Thus $d_{\rm rms}=(\E\norm{\mathsf Z-\mathsf Z_{\rm ref}}_{\rm F}^2)^{1/2}$ satisfies
\[
 d_{\rm rms}\le \norm\mu_{\rm F}+\norm{D_0^{1/2}-D^{1/2}}_{\rm HS}
        +K|\tau|\big(d_{\rm rms}/N+\sqrt{\mathcal H/N}\big)
\]
by Minkowski and the stochastic isometry. The squared Hilbert--Schmidt
norm is at most $\operatorname{tr}(D_0-D)$, since
$\operatorname{tr}[(D_0^{1/2}-D^{1/2})D^{1/2}]\ge0$ by operator
monotonicity. Absorbing $K|\tau|d_{\rm rms}/N$ gives $d_{\rm rms}\le K\sqrt{N\mathcal H}$.
By the Frobenius Lipschitz bound on $F_f'$ and $C'\preceq I$,
\[
 \big(\E\norm{(C')^{1/2}F_f'(\mathsf Z)}_{\rm F}^2\big)^{1/2}
 \le \big(\E\norm{(C')^{1/2}F_f'(\mathsf Z_{\rm ref})}_{\rm F}^2\big)^{1/2}
        +K d_{\rm rms}/N
 \le K'\sqrt{\mathcal H/N},
\]
proving \eqref{eq:tiltgrad}.

Finally couple tilted and untilted draws at the same $(\mu,D)$.
In their displacement integral split $D=D_0-aC'$. The $D_0$ part
has operator norm $O(|\tau|/\sqrt N)$. The $C'$ part has expected
Frobenius norm $O(|\tau|\sqrt{\mathcal H/N})$ by \eqref{eq:tiltgrad}.
Pair these parts with the nuclear and Frobenius bounds on $V'$ in
\eqref{eq:Vder}, respectively, along the segment between the two
draws. This gives $|(\nu_\tau-\nu_0)V|\le K|\tau|\mathcal H/N$.
Integrating the covariance derivative and adding the mean estimate
proves \eqref{eq:tiltest}.
\end{proof}

%% file: rawtrace.tex
The Frobenius error in \eqref{eq:condinverse} is small enough for a
trace calculation. Indeed $\|\overline{\mathcal Q}-I\|_{\rm op}\le1/4$, so
after multiplying on the right by $\overline{\mathcal Q}^{-1}$ the error $E$
from that equation satisfies
\[
 \|E\overline{\mathcal Q}^{-1}\|_1
 \le\sqrt N\,\|E\|_{\rm F}\|\overline{\mathcal Q}^{-1}\|_{\rm op}
 \le\tfrac43\sqrt N\,\|E\|_{\rm F}=O(1).
\]
Let $C=C_v^0-D$ be the covariance removed from the slice. Substituting
\eqref{eq:raweta} into \eqref{eq:condinverse} gives
\[
 \overline{\mathcal Q}^{-1}=I-\frac{2z\mu}{\sqrt N}
 +\frac{4z^2}{N}\eta_C(\overline{\mathcal Q})
 +4\sigma_0^2 z^2\left(1-\frac{\operatorname{tr}\overline{\mathcal Q}}{N}\right)I
 +O_1(1).
\]
This is almost the stationary equation. Under the prior we have
$\mu=C=0$, with target matrix $I$. Under the conditional law we
have $\mu=g[v]$, $C=C_v$, with target matrix $R(zv)$. In both cases
the term missing from the quadratic correction costs at most
\[
 \left\|\frac{2z^2}{N} C\overline{\mathcal Q}\right\|_1
 \le \frac{2|z|^2}{\sqrt N}\|C\overline{\mathcal Q}\|_{\rm F}
 \le \frac{2|z|^2}{\sqrt N}\|\overline{\mathcal Q}\|_{\rm F}
 \le \tfrac52|z|^2 .
\]
The scalar correction has nuclear norm
$4\sigma_0^2|z|^2|\operatorname{tr}\overline{\mathcal Q}-N|$.
Applying the stability estimate of Lemma~\ref{lem:covstable} in
nuclear norm, with $g=M=0$ for the prior equation, gives
\[
 \norm{\overline{\mathcal Q}_i-R_i}_1
 \le K+K|z|^2|\operatorname{tr}\overline{\mathcal Q}_i-N|,
 \qquad R_0=I,\quad R_1=R(zv).
\]
For $i=0$ the absolute trace difference is bounded by the left
side, so we absorb the last term by decreasing $c_0$. In particular
$|\operatorname{tr}\overline{\mathcal Q}_0-N|\le K$. For $i=1$ we obtain
\[
 \begin{aligned}
 |\operatorname{tr}R(zv)-N|
 &\le K+(1+K|z|^2)|\operatorname{tr}\overline{\mathcal Q}_1-N|\\
 &\le K'\big(1+|\operatorname{tr}\overline{\mathcal Q}_1-
                         \operatorname{tr}\overline{\mathcal Q}_0|\big).
 \end{aligned}
\]
\end{proof}

It remains to control the change of mean uniformly in $v$ and $z$.
Lemma~\ref{lem:tilt} applies to one real spectral statistic at a
time. We use it to control the traces of powers of the projected
slice in the geometric expansion of $\mathcal Q$. Each such trace is a
polynomial in $v$, so finitely many tests at each degree suffice.

\begin{lemma}[Uniform change in the mean trace]\label{lem:uniformtrace}
At the observation stopping time of Proposition~\ref{lem:dyson}, outside
an observable event of null probability at most $e^{-cN}$,
\eqref{eq:gsize}--\eqref{eq:gfrob} hold and, for some fixed $c_0>0$,
\begin{equation}\label{eq:strongtrace}
 \sup_{\norm v=1,\,v\in\R^N,\ |z|\le c_0}
 \left|\E_0[\operatorname{tr}\mathcal Q_v(z)\mid\mathcal F]
                 -\E_0\operatorname{tr}\mathcal Q_v(z)\right|
 \le K\sqrt{\mathcal H}.
\end{equation}
\end{lemma}

\begin{proof}
All expectations in this proof are under the null.
For a fixed real unit $v$ and a test $f$ from Lemma~\ref{lem:tilt},
consider $F_f(Y_{\rm sl})=\operatorname{tr}f(Y_{\rm sl}/\sqrt N)$.
Under \eqref{eq:gsize}--\eqref{eq:gfrob} that lemma applies with
$\mu=g[v]$, $C'=C_v$. Separating out the means gives
\[
 \log\frac{\E[e^{\tau F_f(Y_{\rm sl})}\mid\mathcal F]}{\E e^{\tau F_f(Y_{\rm sl})}}
 \ge \tau\big(\E[F_f(Y_{\rm sl})\mid\mathcal F]-\E F_f(Y_{\rm sl})\big)
 -K\tau^2\mathcal H/N .
\]
The ratio has null expectation one. Taking $\tau=\pm cN/\sqrt{\mathcal H}$
and applying Markov's inequality, the probability that the observation
is good and the absolute change of mean exceeds $A k\sqrt{\mathcal H}$
is at most $2e^{-c' A k N}$ for any integer $k\ge1$ and large fixed $A$.
Here the factor $k$ will pay for a finer net at each degree.

To use this bound for the entire disk, expand $\mathcal Q$ in powers of the
projected matrix $Y_\Pi=\iota_v^*\Pi(W)$. The projection was made on
the tensor before contracting with $v$, so the $k$th trace power is
still a homogeneous polynomial of degree $k$ in $v$. To test that
power choose a smooth compactly supported cutoff $\chi$ equal to
one on $[-K_0,K_0]$ and set
\[
 f_k(x)=C_{\rm net}^{-k}x^k\chi(x).
\]
Choose $r_\chi\ge1$ with $\operatorname{supp}\chi\subset[-r_\chi,r_\chi]$.
For a sufficiently large fixed $C_{\rm net}$, every $f_k$ has
$|f_k|\le1$ and satisfies the Fourier moment condition. Indeed,
before division by $C_{\rm net}^k$ the $L^1$ norms of the function and its
fifth derivative are at most $K(1+k)^5 r_\chi^k$. Integrate by parts five times at frequencies above
one in absolute value.

Now $\operatorname{tr}f_k(Y_\Pi/\sqrt N)=
 C_{\rm net}^{-k}\operatorname{tr}[(Y_\Pi/\sqrt N)^k]$ exactly. Replacing
$Y_{\rm sl}$ by $Y_\Pi$ in this bounded test changes either mean by at most
$2N e^{-cN}$, uniformly in $k,v$ on the same good observations.
This lets us take a net for the polynomial difference of means.
For a real homogeneous polynomial $P$ of degree $k$ with symmetric
multilinear form $T$, signed polarization gives
\[
 T(x_1,\ldots,x_k)=\frac1{k!}\E_\epsilon
 \left[\Big(\prod_i\epsilon_i\Big)P\Big(\sum_i\epsilon_i x_i\Big)\right]
\]
for independent uniform signs. Its norm on real unit inputs is thus
at most $k^k/k!\le e^k$ times the supremum of $|P|$ on the sphere.
By telescoping, a net of mesh $(4ke^k)^{-1}$ recovers this supremum
within a factor two. Its cardinality is at most $\exp(O(kN))$.
Choose $A$ large, take the union over the nets for all $k\ge1$,
and count the common bad observation event only once. Except with
probability $e^{-cN}$, simultaneously for all $k,v$,
\[
 \left|\E\big[\operatorname{tr}[(Y_\Pi/\sqrt N)^k]\mid\mathcal F\big]
              -\E\operatorname{tr}[(Y_\Pi/\sqrt N)^k]\right|
 \le K k C_{\rm net}^k\sqrt{\mathcal H} .
\]
With $C_{\rm net}$ fixed, decrease $c_0$ so that
$|2z/a|\max(K_0,C_{\rm net})\le1/2$ throughout $|z|\le c_0$.
The difference between the two expected traces of $\mathcal Q$ is then
bounded by
$K\sqrt{\mathcal H}\sum_{k\ge1} k\,2^{-k}$, by the convergent
geometric expansion in $(2z/a)Y_\Pi/\sqrt N$. This proves
\eqref{eq:strongtrace}.
\end{proof}

%% file: angular.tex
\subsection{Comparing the likelihood with a Gaussian direction}
Fix an observation with $\mathcal I(M)\le2\mathcal H$ satisfying \eqref{eq:gsize}, \eqref{eq:gfrob}
and the conclusions of Proposition~\ref{lem:dyson} with $L_{\rm rad}=6$.
In Section~\ref{sec:tests} we will condition on $P_Su$. This fixes
$u_P=P_*u$ because $P_*P_S=P_*$, even though the continuous cutoff
$P_*$ need not be an orthogonal projection. Here we estimate the
polynomials $h,\ell,j$ from Section~\ref{sec:cutoff} for a fixed
parameter $u_P$ with $\norm{u_P}\le2d_*$, allowing $u$ to vary freely.

Put $\zeta=3\Gamma u_P/\sqrt N$, so $\norm\zeta\le6\sigma$.
Suppressing the fixed parameter in $h$, we write for any $v\in\R^N$
\[
 h(v)=h(v;u_P)=3\Gamma\iota_{u_P}(vv^\top)=h_\zeta(\sqrt N v).
\]
Draw $Z\sim\mathcal N(0,R)$ with $R=R(\zeta)$ and write $U=Z/\sqrt N$.
We evaluate polynomials at $U$ and compare directions using the unit
vector $Z/\norm Z$. Integrating out the radius
gives the density of $Z/\norm Z$ relative to uniform direction measure,
\[
 \varphi_\zeta(u)=(\det R)^{-1/2}(u^\top R^{-1}u)^{-N/2}.
\]
The comparison we need is one-sided. If an odd polynomial contributes
to the log likelihood, its value is nonpositive on at least half of
Gaussian space. We can therefore allow large fluctuations in its
value, provided its derivatives are small enough to control how
much it can increase near that set.

\Needspace{7\baselineskip}
\begin{proposition}[Residual likelihood]\label{lem:residual}
For each such observation and $u_P$ there is a compact set
$\mathcal T$ with $\Prob(Z\in\mathcal T)\ge1/4$ such that for any
fixed $D>0$ and every unit vector $u$ with
$\mathrm{dist}(\sqrt N u,\mathcal T)\le D\sqrt p$,
\begin{equation}\label{eq:residual}
 \log L(h+\ell+j)-\log\varphi_\zeta(u)\le K_D s p .
\end{equation}
\end{proposition}

Why is a set of probability $1/4$ enough? Since
$\norm R_{\rm op}\le3/2$, Gaussian concentration puts $Z$ within
distance $D\sqrt p$ of any such set except with probability
$e^{-c_Dp}$ for large $N$. Section~\ref{sec:tests} transfers this
estimate to the directions needed there and handles the exceptional
directions by testing for the first large likelihood ratio.

The odd term that requires care is
\[
 \mathcal R(u)=\ip{g-Mh(u)}{\ell(u)},\qquad
 \ell(u)=\Gamma(Q_*u)^{\otimes3}.
\]
It has terms of degrees three and five. We differentiate in the
ambient variable $u$ with $u_P$ fixed. A
displacement of $D\sqrt p$ in $Z$ corresponds to $Dd_*$ in $U$.
For the linear and quadratic Taylor terms to cost at most $O_D(sp)$,
we need bounds of order $sp/d_*$ and $sp/d_*^2$, respectively.

\begin{lemma}[Derivatives of the odd residual]\label{lem:residualder}
Fix the observation and $u_P$ as in Proposition~\ref{lem:residual}. For
every fixed $\epsilon>0$, with probability at least $1-\epsilon$
over $Z\sim\mathcal N(0,R(\zeta))$,
\[
 \norm{\nabla\mathcal R(U)}\le K_\epsilon s\sqrt{Np},\qquad
 \norm{\nabla^2\mathcal R(U)}_{\rm op}\le K_\epsilon sN .
\]
The constant is independent of $s,N,u_P$ and the observation.
\end{lemma}

We first prove Proposition~\ref{lem:residual} using these bounds. We then
return to the derivatives, where the choice of covariance in
\eqref{eq:dyson} will be essential.

\begin{proof}[Proof of Proposition~\ref{lem:residual}]
Split $j=\Gamma u_P^{\otimes3}-3\Gamma \iota_u(u_Pu_P^\top)$ into its
constant and linear parts. Expanding \eqref{eq:score} about $h$
and dropping $-\norm{M^{1/2}(\ell+j)}^2/2$ gives
\[
 \begin{aligned}
 \log L(h+\ell+j)-\log\varphi_\zeta(u)
 &\le \log L(h)-\log\varphi_\zeta(u)
    +\Gamma\ip{g-Mh}{u_P^{\otimes3}}\\
 &\quad+\mathcal R(u)+F(u),\\
 F(u)&=-3\Gamma\ip{g-Mh(u)}{\iota_u(u_Pu_P^\top)} .
 \end{aligned}
\]
Both $\mathcal R$ and $F$ are odd, since $h$ is even. By symmetry
$\mathcal R(U)+F(U)\le0$ with probability at least $1/2$.
We will impose a few more bounds with total failure probability
at most $1/4$. We call an estimate \emph{typical} if, by choosing
its constant, we can make its failure probability over $Z$ smaller
than any fixed positive number for all sufficiently large $N$.
In particular $\norm U\le2$
holds with probability tending to one, since $\norm R_{\rm op}\le3/2$
and $\Var(\norm Z^2)=2\operatorname{tr}R^2=O(N)$.

We begin with $\log L(h)-\log\varphi_\zeta(u)$. To identify the
quadratic part that cancels, split the quartic penalty into its
constant, quadratic and fourth-order Gaussian components under
$Z\sim\mathcal N(0,R)$. Set $y=\sqrt N u$ and write $T_\zeta$ for the
full symmetrization of the four indices of $C_\zeta$. Contracting any
two legs with $R$ gives one third of
$D_\zeta=\mathcal A_\zeta^{(2)}R$. The six single and three double pairings
therefore give the Wick polynomial
\[
 J_4(y)=\ip{yy^\top}{C_\zeta(yy^\top)}-2y^\top D_\zeta y+\ip R{D_\zeta}.
\]
Tracing \eqref{eq:dyson} against $R$ in the stationary objective gives
$\Psi(\zeta)=\frac12\log\det R+\ip R{D_\zeta}/(2N)$.
Evaluating the same matrix equation at $u$ gives
\[
 a:=u^\top R^{-1}u
   =1-2u^\top g[\zeta] u/\sqrt N+2u^\top D_\zeta u/N.
\]
Substitute these two identities into the likelihood of the shift
$h=h_\zeta(y)$. The quadratic terms cancel exactly,
\begin{equation}\label{eq:cancel}
 \log L(h)-\log\varphi_\zeta(u)
 =\Psi(\zeta)-\frac{J_4(y)}{2N}+\frac N2(1-a+\log a).
\end{equation}
The last term is nonpositive since $\log a\le a-1$.
By \eqref{eq:smallpsi} the first costs at most $Ks^4p$, so it
remains to control the Wick quartic.

For the Wick polynomial only pairings between the two copies
contribute to its second moment. Each is bounded by a constant times
the squared coefficient norm because $R$ has bounded operator norm.
Differentiation gives Wick cubics, so the same argument followed by
summation in the differentiated index gives
\[
 \E[J_4(Z)^2+\norm{\nabla J_4(Z)}^2]\le K\norm{T_\zeta}_{\rm F}^2
 \le K N^2\norm\zeta^4.
\]
The second inequality uses $\norm{C_\zeta}_{\rm op}\le\norm\zeta^2$ on
a space of dimension $N^2$. Thus typically
$|J_4(Z)|+\norm{\nabla J_4(Z)}\le K N\norm\zeta^2$. On the ball of radius
$2\sqrt N$ we also have $\norm{\nabla^2 J_4}_{\rm op}\le K N\norm\zeta^2$
by the same operator bound and $\norm{D_\zeta}_{\rm op}\le K N\norm\zeta^2$.
Taylor's formula over distance $D\sqrt p$ now gives
$|J_4(y)|/N\le K_D s^2p$.

To bound the terms coming from $j$, use \eqref{eq:gsize},
$M\preceq I$ and $\norm{u_P}\le2d_*$. On the ball $\norm u\le2$
we have
\[
 \Gamma|\ip{g-Mh(u)}{u_P^{\otimes3}}|+d_*\norm{\nabla F(u)}
 \le K(\Gamma\sqrt N\,d_*^3+\Gamma^2 d_*^4)
 =K(\sigma+\sigma^2)p .
\]
Indeed, the derivative of $\iota_u(u_Pu_P^\top)$ retains both factors of
$u_P$, and $\norm h+\norm{\nabla h}_{\rm op}\le K\Gamma d_*$ there.
Thus $F$ changes by at most $K_Dsp$ over distance $Dd_*$.

Choose the constants so that $\norm U\le2$, the bounds on $J_4(Z)$
and $\nabla J_4(Z)$, and the two derivative bounds of
Lemma~\ref{lem:residualder} hold together with probability at least
$3/4$. Let $\mathcal T$ be the set of such $Z$ for which
$\mathcal R(U)+F(U)\le0$ as well. These conditions are closed and
bounded, so $\mathcal T$ is compact. The union bound gives
$\Prob(Z\in\mathcal T)\ge1/2-1/4=1/4$.

For a unit $u$ within the stated neighborhood, take $Z\in\mathcal T$
with $\norm{u-U}\le Dd_*$. On the radius-two ball,
$\norm{\nabla^3\mathcal R}_{\rm op}\le
K(\Gamma\sqrt N+\Gamma^2d_*)$ by multilinearity and \eqref{eq:gsize}.
Taylor's formula and Lemma~\ref{lem:residualder} give
\[
 |\mathcal R(u)-\mathcal R(U)|
 \le K_D\big(s\sqrt{Np}\,d_*+sN d_*^2+
              (\Gamma\sqrt N+\Gamma^2d_*)d_*^3\big)
 \le K'_Dsp.
\]
Since the sum of the two odd terms starts at a nonpositive value,
$\mathcal R(u)+F(u)\le K_Dsp$. Combining this with the estimates
for $J_4$, $\Psi$ and the constant part of $j$ proves \eqref{eq:residual}.
\end{proof}

%% file: mixed.tex
\begin{proof}[Proof of Lemma~\ref{lem:residualder}]
We start with the gradient. Differentiating the score
$\ip g\ell$ and using only $\norm g_{\rm inj}\le K\sqrt N$ would
give a bound of order $\Gamma\sqrt N$, much larger than
$s\sqrt{Np}$. The key is to keep the score and the penalty together
when taking the mean.

Write $U_Q=Q_*U$ and $e'=Q_*e$ for a unit direction $e$. The map
$\mathsf T_P=M\iota_{u_P}$ takes matrices to cubic tensors, so
$Mh(U)=3\Gamma\mathsf T_P(UU^\top)$. The product rule gives
\[
 \partial_e\mathcal R(U)=
 \ip{g-Mh(U)}{\partial_e\ell(U)}
 -\ip{M\partial_e h(U)}{\ell(U)},\qquad
 \partial_e\ell(U)=3\Gamma \iota_{e'}(U_Q U_Q^\top).
\]
In the first inner product, $h(U)$ uses $UU^\top$ while
$\partial_e\ell(U)$ uses $U_Q U_Q^\top$. Since $I-Q_*$ has rank
at most $r$, a low-rank estimate will control the effect of
this difference on the mean.

\Needspace{15\baselineskip}
Temporarily replace $U_Q U_Q^\top$ by $UU^\top$ in the first inner
product. The new factor is a multiple of a derivative of the
shift used to choose $R$. Indeed, since
$Z=\sqrt N U$ and $\Gamma=\lambda\sqrt N$,
\[
 3\Gamma \iota_{e'}(UU^\top)=
 3\lambda\,\partial^\zeta_{e'} h_\zeta(Z),
 \qquad h_\zeta(Z)=h(U),
\]
where $\partial^\zeta_{e'}$ varies $\zeta$ at fixed $Z$. By
\eqref{eq:score}, the modified inner product is therefore
$3\lambda\,\partial^\zeta_{e'}\log L(h_\zeta(Z))$.

To compute its mean, differentiate $\Psi(\zeta)=\mathcal V_\zeta(R(\zeta))$.
At fixed covariance the entropy term has zero derivative in $\zeta$.
The derivative through the covariance vanishes by \eqref{eq:dyson}.
Thus, taking expectation over $Z\sim\mathcal N(0,R)$,
\[
 \begin{aligned}
 \E\ip{g-Mh(U)}{3\Gamma \iota_{e'}(UU^\top)}
 &=3\lambda\,\partial^\zeta_{e'}\mathcal V_\zeta(R)
       \big|_{R=R(\zeta)}\\
 &=3\lambda\,\partial_{e'}\Psi(\zeta)
 =O(\lambda\sqrt{\mathcal H})
 \end{aligned}
\]
by \eqref{eq:smallpsi}. The bound is uniform in $e$ since
$\norm{e'}\le1$. This explains why the covariance chosen to
cancel the quadratic term also controls the gradient of the odd term.

We made this replacement only to evaluate the mean. To bound the
error and the fluctuations, expand the original derivative as
\begin{align*}
 \partial_e\mathcal R(U)
 &=3\Gamma\ip{g[e']}{U_Q U_Q^\top}
 -9\Gamma^2\ip{\mathsf T_P(UU^\top)}{\iota_{e'}(U_Q U_Q^\top)}\\
 &\quad -6\Gamma^2\ip{\mathsf T_P(Ue^\top)}{U_Q^{\otimes3}} .
\end{align*}
The cancellation above concerns the first two terms. To bound
the change in their means, put $\Sigma=Q_*R Q_*$, the covariance
of $\sqrt N U_Q$.
In the quadratic term pair $g[e']$ with $(\Sigma-R)/N$,
of rank at most $2r$ and operator norm $O(1/N)$.
In the quartic term the two cross pairings replace $R\otimes R$
by $(Q_*R)\otimes(Q_*R)$, up to a swap of two inputs.
Their difference has rank at most $2rN$ and bounded operator norm
by expanding one factor at a time. Pair it against
$\iota_{e'}^* M \iota_{u_P}$, of operator norm $O(d_*)$, and divide by $N^2$.
The internal pairing is bounded by
$K d_*\norm R_{\rm F}(\norm\Sigma_{\rm F}+\norm R_{\rm F})/N^2
\le K d_*/N$ for either choice.

For the fluctuations we use a variance estimate that will also
enter the Hessian bound. For any quartic coefficient array $\mathsf D_4$,
\[
 \Var\big(\ip{\mathsf D_4}{U^{\otimes4}}\big)\le K N^{-3}\norm{\mathsf D_4}_{\rm F}^2 .
\]
Absorb the covariance square roots into the coefficients, which
also allows different bounded linear maps on the four legs.
In the variance, pairings with no crossing cancel. Four crossings
cost $K\norm{\mathsf D_4}_{\rm F}^2$ before division by $N^4$. Two crossings
require a partial trace of each copy, costing at most $\sqrt N$
per copy by Cauchy--Schwarz.

Sum the variances of the first two terms separately over an
orthonormal basis of directions $e$. For the quadratic term the two
crossed pairings give a sum at most $K\Gamma^2\norm g_{\rm F}^2/N^2$.
For the quartic term the preceding estimate gives at most
$K\Gamma^4 N^{-3}\sum_e\norm{\iota_{Q_*e}^* M \iota_{u_P}}_{\rm F}^2$.
The sum is at most $\operatorname{tr} C_{u_P}\le K N\mathcal H d_*^2$
by $\sum_e \iota_{Q_*e} \iota_{Q_*e}^*\preceq I$ and $M^2\preceq M$.

The last term, where the derivative falls on $h$, can be bounded
directly. Splitting $M$ into two square roots and using
$\norm{\iota_{u_P}}_{\rm op}\le2d_*$ and $\norm U\le2$ gives
\[
 |\ip{\mathsf T_P(Ue^\top)}{U_Q^{\otimes3}}|
 \le K d_*\norm{M^{1/2}U_Q^{\otimes3}}.
\]
We show that the last norm is typically at most
$K\sqrt{\mathcal H}/N$. Since $I-Q_*$ has rank at most $r$,
Proposition~\ref{lem:dyson} gives
\[
 \norm{\Sigma-I}_{\rm F}\le K(\sqrt r+s\sqrt{\mathcal H})\le K\sqrt{\mathcal H} .
\]
Hence $\norm{M^{1/2}\iota_e\Sigma}^2\le K\mathcal H$ for every unit $e$,
using $\ip{\iota_e I}{M \iota_e I}\le2\mathcal H$. In the squared norm of
$M^{1/2}U_Q^{\otimes3}$, the six pairings joining all three indices of one copy to
the other cost at most $K\operatorname{tr}M$ before division by
$N^3$. The other nine pairings contract two indices inside each copy.
Since $\Sigma$ has bounded operator norm, they cost at most
$K\sum_i\norm{M^{1/2}\iota_{e_i}\Sigma}^2$ in any orthonormal basis.
The resulting second moment is at most $K\mathcal H/N^2$.

\Needspace{15\baselineskip}
The table summarizes the resulting bounds on the gradient norm up to
absolute constants, using root mean squares for the centered terms.
\begin{center}
\small
\renewcommand{\arraystretch}{1.2}
\begin{tabular}{@{}lll@{}}
\toprule
Contribution & Bound & After division by $\sqrt{Np}$\\
\midrule
Joint mean & $\lambda\sqrt{\mathcal H}$
 & $s^4$\\
Quadratic mean correction & $\Gamma r/\sqrt N$
 & $\sigma r/p$\\
Quartic mean correction & $\Gamma^2d_*(r+1)/N$
 & $\sigma^2(r+1)/p$\\
Centered quadratic & $\Gamma\sqrt{\mathcal H/N}$
 & $s^4$\\
Centered quartic & $\Gamma^2d_*\sqrt{\mathcal H}/N$
 & $\sigma s^4$\\
Derivative on $h$ & $\Gamma^2d_*\sqrt{\mathcal H}/N$
 & $\sigma s^4$\\
\bottomrule
\end{tabular}
\end{center}
Here $\lambda\sqrt{\mathcal H}\le s^4\sqrt{Np}$,
$r\le2s^6p$ and $\sigma\le s$. Markov's inequality therefore gives the typical bound
$\norm{\nabla\mathcal R(U)}\le K s\sqrt{Np}$.

For the Hessian we need operator norm estimates without a logarithmic
loss. For a centered symmetric Gaussian matrix $V$, put
\[
 v_1=\norm{\E V^2}_{\rm op},\qquad v_2=\operatorname{tr}\E V^2,
 \qquad v_3=\sup_{\norm e=\norm f=1}\E[(e^\top V f)^2] .
\]
We will use the following special case of Aden-Ali \cite[Thm.~1.2]{AA}
for the first matrix in \eqref{eq:loB} and the Gaussian part of
the second. We give a proof at the end of this subsection.
\begin{equation}\label{eq:smooth}
 \E\norm V_{\rm op}\le2\sqrt{v_1+\sqrt{v_2 v_3}}.
\end{equation}

We group the second derivatives according to how many derivatives
fall on $\ell$. With zero or one, we split $M$ into two square roots
and estimate the factor involving $\ell$ in tensor norm. With two,
we need the operator norm of a random matrix. The four typical
bounds are
\begin{align}
 \norm{M^{1/2}U_Q^{\otimes3}}&\le K\sqrt{\mathcal H}/N,\qquad
 \sup_{\norm e=1}\norm{M^{1/2} \iota_{Q_*e}(U_Q U_Q^\top)}
      \le K\sqrt{q/N},\label{eq:loA}\\
 \norm{g(U_Q,Q_*\,\cdot,Q_*\,\cdot)}_{\rm op}
 &\le K\sqrt q,\qquad
 \norm{[\mathsf T_P(UU^\top)](U_Q,Q_*\,\cdot,Q_*\,\cdot)}_{\rm op}
 \le K d_*\sqrt{q/N}.\label{eq:loB}
\end{align}

Here is the resulting Hessian bound term by term. Primes in the
table denote differentiation in arbitrary unit directions at $U$.
The last column suppresses absolute factors.
\begin{center}
\small
\begin{tabular}{@{}lll@{}}
\toprule
Term & Estimate used & Upper bound\\
\midrule
$\ip{Mh''}{\ell}$ & First in \eqref{eq:loA}
  & $\Gamma^2 d_*\sqrt{\mathcal H}/N$\\
$\ip{Mh'}{\ell'}$ & Second in \eqref{eq:loA}
  & $\Gamma^2 d_*\sqrt{q/N}$\\
$\ip{g-Mh}{\ell''}$ & Both in \eqref{eq:loB}
  & $\Gamma\sqrt q+\Gamma^2d_*\sqrt{q/N}$\\
\bottomrule
\end{tabular}
\end{center}
Indeed $\norm{h'}+\norm{h''}\le K\Gamma d_*$ on $\norm U\le2$.
All three bounds are $O(sN)$ since $\Gamma\sqrt q=sN$,
$\lambda d_*=\sigma\le s$ and $\mathcal H\le Nq$.

We proved the first bound in \eqref{eq:loA} while estimating the
derivative on $h$. For the second, form the Gram matrix of
the indicated map in $e$. Its mean has operator norm $O(q/N)$.
Indeed the two crossed pairings for a unit $e$ cost at most
$K\operatorname{tr}C_{Q_*e}\le K Nq$ and the internal pairing costs
$K\mathcal H$ before division by $N^2$.

Apply the quartic variance estimate to the Gram entries, with
coefficients $\iota_{Q_*e_i}^* M \iota_{Q_*e_j}$. Since
$\sum_i \iota_{Q_*e_i} \iota_{Q_*e_i}^*\preceq I$ by symmetrization, the
sum of their squared Frobenius norms is at most
$\operatorname{tr}M^2\le2N\mathcal H$. Thus the centered Gram matrix has
typical Frobenius norm at most $K\sqrt{\mathcal H}/N\le Kq/N$.
This proves \eqref{eq:loA} by Markov's inequality.

We turn to the two operator norms in \eqref{eq:loB}. The first
matrix is Gaussian, so we can apply \eqref{eq:smooth} directly.
The three parameters $v_1,v_2,v_3$ are at most $Kq,K\mathcal H,K$ respectively.
Indeed their bounds follow on dividing by $N$ from
\[
 \sup_{\norm e=1}\norm{g[Q_*e]}_{\rm F}^2\le K Nq,\qquad
 \norm g_{\rm F}^2\le KN\mathcal H,\qquad \norm g_{\rm inj}^2\le KN .
\]
For the first use \eqref{eq:gfrob} and $Q_*D_M Q_*\preceq 2q I$.
Since $\sqrt{\mathcal H}\le q$, this gives the required typical norm.

The second matrix in \eqref{eq:loB} is cubic in the Gaussian
coordinates. Only its linear part will require \eqref{eq:smooth}.
Write $A=R^{1/2}$, $a_i=Ae_i$ and $Z=\sum_i z_i a_i$ with
independent standard normals $z_i$. Entry $(l,m)$ of this matrix is
$N^{-3/2}\sum_{i,j,k} F_{ijk,lm} z_i z_j z_k$ with
\[
 F_{ijk,lm}=[\mathsf T_P(a_i\otimes a_j)](Q_*a_k,Q_*e_l,Q_*e_m).
\]
Decompose $z_i z_j z_k$ into its Wick cubic and the three terms
$\delta_{ij}z_k+\delta_{ik}z_j+\delta_{jk}z_i$.
The Wick cubic has root mean squared Frobenius norm at most
$K\norm{\mathsf T_P}_{\rm F}/N^{3/2}\le K d_*/\sqrt N$ by its six cross
pairings, since $\norm{\mathsf T_P}_{\rm op}\le2d_*$ on the $N^2$ inputs.
The first contraction replaces $\mathsf T_P(a_i\otimes a_j)$ by
$\sum_i \mathsf T_P(a_i\otimes a_i)=\mathsf T_P(R)$. It contributes at most
$K\norm{\mathsf T_P(R)}_{\rm F}/N^{3/2}\le K d_*/N$ in the same norm.

The two remaining contractions pair one input to $\mathsf T_P$ with $U_Q$.
They give equal Gaussian series $N^{-3/2}\sum_j z_j A_j$ because
$\mathsf T_P$ is symmetric in its two inputs. In indices,
\[
 (A_j)_{lm}=\sum_i F_{iji,lm}=\sum_i F_{jii,lm}.
\]
For a unit vector $v$, put $C_{Q_*v,u_P}=\iota_{Q_*v}^* M \iota_{u_P}$. By symmetry of the
three output slots we can place $Q_*v$ in the first slot. Apply
Cauchy--Schwarz to the sum over $i$, then enlarge the sum of squares
by letting its two occurrences range independently. This gives
\begin{align*}
 \sum_j\norm{A_j v}^2
 &=\sum_{j,l}\Big|\sum_i
     \ip{Q_*e_l\otimes Q_*a_i}{C_{Q_*v,u_P}(a_i\otimes a_j)}\Big|^2\\
 &\le N\sum_{j,l,i,i'}\big|
     \ip{Q_*e_l\otimes Q_*a_i}{C_{Q_*v,u_P}(a_{i'}\otimes a_j)}\big|^2\\
 &=N\norm{(Q_*\otimes Q_* A)^* C_{Q_*v,u_P}(A\otimes A)}_{\rm F}^2
 \le K N\norm{C_{Q_*v,u_P}}_{\rm F}^2 .
\end{align*}
Here $M^2\preceq M$ gives
\[
 \norm{C_{Q_*v,u_P}}_{\rm F}^2
 \le\norm{\iota_{u_P}}_{\rm op}^2\operatorname{tr}(\iota_{Q_*v}^*M^2\iota_{Q_*v})
 \le4 d_*^2\operatorname{tr} C_{Q_*v}.
\]
The last trace is at most $2Nq$ for any unit $v$ and sums to at
most $\operatorname{tr}M\le2N\mathcal H$ over an orthonormal basis.
Finally $\norm{(v^\top A_j v')_j}\le K N d_*$ for any unit $v,v'$.
Test against a unit vector in $j$ and bound each of the $N$ summands
in $i$ by $K d_*$. After the $N^{-3/2}$ normalization the three
parameters in \eqref{eq:smooth} are bounded by $K d_*^2/N$ times
$q,\mathcal H,1$, respectively. Since $\sqrt{\mathcal H}\le q$,
this proves the second estimate of \eqref{eq:loB}.

Choosing the constants in these finitely many estimates so that
their failure probabilities sum to at most $\epsilon$ proves both
derivative bounds on the same event.
\end{proof}

\begin{proof}[Proof of the Gaussian matrix bound \eqref{eq:smooth}]
We smooth the supremum over unit vectors $e,f$ by averaging over
two independent Gaussian vectors $\xi,\eta$ with covariance $\rho^{-1}I$,
$\rho>0$. Let $\mu$ be their joint law with both means zero.
For $\tau>0$ set
\[
 \mathcal Z_\tau(V)=\int \exp\{\tau\xi^\top V\eta-
          \tfrac12\tau^2 \E_V[(\xi^\top V\eta)^2]\}\dd\mu(\xi,\eta).
\]
Then $\E \mathcal Z_\tau(V)=1$. Translate $\mu$ to means $e,f$. Under this
translation the mean bilinear form is $e^\top V f$ and the
relative entropy is $\rho$. Expanding the variance term in the two
means and two independent noises gives at most
$v_3+2v_1/\rho+v_2/\rho^2$. Jensen's inequality with the density ratio
therefore gives, after taking the supremum,
\[
 \tau\norm V_{\rm op}\le\log \mathcal Z_\tau(V)+\rho+
           \tfrac12\tau^2(v_3+2v_1/\rho+v_2/\rho^2).
\]
Take expectations, use $\E\log \mathcal Z_\tau(V)\le0$, optimize in $\tau$ and
set $\rho=\sqrt{v_2/v_3}$. If $v_3=0$, the matrix vanishes almost surely.
\end{proof}

%% file: long.tex
\subsection{Transferring the bound to the planted experiment}\label{sec:tests}
\begin{proof}[Proof of Theorems~\ref{thm:experiment} and~\ref{thm:power}]
The exceptional directions in Proposition~\ref{lem:residual} could have
small Gaussian probability and still carry substantial planted mass.
We test for the \emph{first} large discrepancy between the
likelihood and the angular density. At a first crossing the
discrepancy is still small enough to compare the two measures.
We also test the size of $P_*u$, since the proposition requires a small
tilt.

The processes $g,M$ are measurable in the observation filtration,
which also includes any disclosed algorithmic seeds. Stop at
\[
 \tau^\dagger=T\wedge\inf\{\tau:\mathcal I(M_\tau)\ge2\mathcal H\}.
\]
This is a stopping time in the observation filtration.
By continuity, $\mathcal I(M)\le 2\mathcal H$ up to and including
$\tau^\dagger$. To analyze a candidate spike $u$ at such a time,
put
\[
 u_P=P_*u,\qquad S_{\rm cut}=N\ip u{u_P},\qquad \zeta=3\Gamma u_P/\sqrt N .
\]
Since $P_*^2\preceq P_*$, the bound $S_{\rm cut}\le2p$ gives
$\norm{u_P}\le\sqrt2 d_*$ and $\norm\zeta\le3\sqrt2\,\sigma$.
Only in this range do we form the second test statistic
\[
 S_{\rm lik}=\log L(\theta(u))-\log\varphi_{\zeta}(u).
\]

To define $S_{\rm lik}$ even on exceptional observations, let $g_{\rm clip}$
be the Frobenius projection of $g$ onto the closed convex ball
$\{w:\norm w_{\rm inj}\le K\sqrt N\}$ from \eqref{eq:gsize}.
Use $g_{\rm clip}$ in the covariance equation \eqref{eq:dyson}
and keep $g$ in the likelihood. On good observations the two coincide.
The contraction argument of Lemma~\ref{lem:covstable} now ensures
$\norm{R-I}_{\rm op}\le K'\norm\zeta$ for every observation
when $\norm\zeta$ is small. Bounding each eigenvalue in the angular
density gives, for $S_{\rm cut}\le2p$,
\begin{equation}\label{eq:Lcap}
 |\log\varphi_{\zeta}(u)|\le K sN .
\end{equation}

\paragraph{Choosing the observation times.}
The first test crossing need not be an observation stopping time
since the tests depend on $u$. We will apply \eqref{eq:score}
at each point of an observable mesh separately. We check $S_{\rm cut}$ and
$S_{\rm lik}$ only on this mesh. Only the physical overlap requires control
between successive tests. For the trajectory use increments $N^{-24}$ in the clock
\[
 \tau+\int_0^\tau\beta(v)\dd v+\operatorname{tr}M_\tau .
\]
In the general experiment omit the integral and first rescale
the deterministic horizon to length at most one. Take successive
level hitting times, truncating each at $\tau^\dagger$.
These are bounded observation stopping times. A deterministic
polynomial number of indices suffices since
$\operatorname{tr}M\le N^3$ and the physical and drift times for
the trajectory are polynomial. Repeat $\tau^\dagger$ for any unused
indices, so the last index always represents the stopped horizon.

We bound the two increments in order. First, positivity and the
partial trace identity give
\[
 \norm{\Delta M}_{\rm F}\le\operatorname{tr}\Delta M\le N^{-24},
 \qquad
 \norm{\Delta P_*}_{\rm F}\le q^{-1}\norm{\Delta D_M}_{\rm F}
 \le q^{-1}N^{-25}.
\]
For the functional calculus inequality write the difference in the
two eigenbases. Each entry has the same eigenvector inner product
multiplying either $f(x)-f(y)$ or $x-y$ for the corresponding two
eigenvalues. Since $f$ is $1/q$-Lipschitz, the squared entries sum
to the asserted bound. Thus
$|\Delta S_{\rm cut}|\le N^{-24}/q$. In particular, if the preceding
value is below $p$, the next is at most $2p$ and both values of
$S_{\rm lik}$ are defined.

For the second increment, fix the planted direction $u$.
Under this law each coordinate of the martingale $g+(I-M)\theta$
has bracket increment at most $N^{-24}$. Apply the exponential
martingale inequality at $N^{-9}$ to each coordinate on each
interval. Outside an event of probability $e^{-\Omega(N)}$,
all steps satisfy
\[
 \norm{\Delta g}_{\rm F}\le N^{3/2}N^{-9}
 +\norm{\Delta M}_{\rm F}\norm\theta\le N^{-7}
\]
since $\norm\theta\le N$. Hence $\log L(\theta)$ in
\eqref{eq:score} changes by $o(1)$. When both endpoints have $S_{\rm cut}\le2p$,
\[
 \norm{\Delta R}_{\rm op}\le
 K(\norm{\Delta\zeta}+\norm{\Delta g}_{\rm F}+\norm{\Delta M}_{\rm F}),
 \qquad \norm{\Delta\zeta}\le3\lambda\norm{\Delta P_*}_{\rm F}.
\]
Indeed, compare the two inverse maps in \eqref{eq:dyson} at the
same matrix and absorb their contraction factor. The projection satisfies
$\norm{\Delta g_{\rm clip}}_{\rm F}\le\norm{\Delta g}_{\rm F}$ and the bounds for $\mathcal A_{\zeta}^{(2)}$
apply by linearity to covariance differences. The log angular
density changes by at most $KN\norm{\Delta R}_{\rm op}=o(1)$,
since the eigenvalues of $R$ stay in $[1/2,3/2]$.
This proves $|\Delta S_{\rm lik}|=o(1)$ on such steps.

These increment bounds control the overshoot of both tests.
Fix a small $\kappa>0$ to be chosen below. Both tests start at zero.
If either reaches its threshold $p$ or $\kappa p$ on the mesh, then
at the first such index, outside the increment exceptions,
\begin{equation}\label{eq:bothcaps}
 S_{\rm cut}\le2p,\quad S_{\rm lik}\le2\kappa p,\qquad
 S_{\rm cut}\ge p\quad\text{or}\quad S_{\rm lik}\ge\kappa p .
\end{equation}
We need no control of $S_{\rm lik}$ after this index.

At each index consider the following four events, each restricted
to the two upper bounds in \eqref{eq:bothcaps},
\[
 S_{\rm cut}\ge p,\qquad S_{\rm lik}\ge\kappa p,\qquad
 \mathcal I(M)=2\mathcal H,\qquad |\ip u{v_{\rm out}}|\ge6d_* .
\]
Here $v_{\rm out}$ is an observed unit vector. For the trajectory
test $X/\sqrt N$ at every index. For a terminal list $(v_i)$ use
only the last index and there test the padded outputs
\[
 \widetilde v_i=
 \begin{cases}
 v_i,&\mathcal I(M_{\tau^\dagger})<2\mathcal H,\\
 e_1,&\mathcal I(M_{\tau^\dagger})=2\mathcal H ,
 \end{cases}
\]
where $e_1$ is a fixed unit vector. The first case requires
$\tau^\dagger=T$, so the padded outputs are
$\mathcal F_{\tau^\dagger}$-measurable. Any information stop or
large overlap of an original output is covered by one of these
events at some index, or by an increment exception. Indeed, an
earlier test crossing is covered at its own first index. If neither
test has crossed, both upper bounds still hold.

We can now apply the likelihood formula separately at each index.
Fix an index with observation stopping time $\tau$ and let
$\mathcal B(u)$ be one of the four restricted events there.
For fixed $u$ it belongs to $\mathcal F_\tau$. With $\omega$ uniform
probability on the full unit sphere, \eqref{eq:score} therefore gives
\[
 \Prob_1(\mathcal B)=
 \E_0\int \1_{\mathcal B(u)} L(\theta(u))\dd\omega(u).
\]
Here the observation under the null is independent of the candidate
direction being integrated. On
$\mathcal B(u)$ we have
$L(\theta)\le e^{2\kappa p}\varphi_{\zeta}(u)\le e^{2\kappa p+KsN}$
by \eqref{eq:Lcap}. Thus by \eqref{eq:obs} and monotonicity the
information stop contributes at most $e^{2\kappa p+KsN-c_{\rm obs}N}$.
The exceptional observations in \eqref{eq:gsize}, \eqref{eq:gfrob}
and Proposition~\ref{lem:dyson} obey the same bound with another fixed
positive exponent. These costs are exponentially small in $N$
for small $s$.

\paragraph{Conditioning on the well observed coordinates.}
Fix a good observation at this index, including any tested output.
Although $P_*$ is now fixed, the tilt $\zeta$ still depends on $u$.
To keep the comparison law fixed as we integrate, condition under
$\omega$ on $u_S=P_Su$, using the orthogonal projection onto $S$.
Write $E=S^\perp$ and $P_E$ for the orthogonal projection onto $E$.
Then
\[
 a=N\norm{u_S}^2,\qquad u=u_S+\sqrt{1-a/N}\,v,\qquad
 v\sim\omega_E ,
\]
where $\omega_E$ is uniform probability on the unit sphere in $E$.
The condition $S_{\rm cut}\le2p$ depends on $u_S$ alone. For each such $u_S$,
$u_P=P_*u_S$, $\zeta$ and $R=R(\zeta)$ are fixed.

To match the quadratic form in the angular density, restrict the
Gaussian \emph{precision} to $E$. Write $C_E=P_E R^{-1}|_E$ for this restriction. Let $\nu_E$ be the law of the direction of a
$\mathcal N(0,C_E^{-1})$ vector in $E$. Its density is
\[
 \varphi_E(v)=\frac{\dd\nu_E}{\dd\omega_E}(v)
 =(\det C_E)^{1/2}(v^\top C_E v)^{-(N-r)/2}.
\]
We claim the second moment bound
\begin{equation}\label{eq:ratio}
 \int\left(\frac{\varphi_{\zeta}(u)}{\varphi_E(v)}\right)^2
                \dd\nu_E(v)
 \le K \exp(Ks(r+a)).
\end{equation}
Indeed $\norm{R^{-1}-I}_{\rm op}\le K s$, so the determinant ratio
$\det(R^{-1})/\det C_E$ has absolute log at most $Ksr$ by the Schur
complement on $S$. Also
\[
 |u^\top R^{-1} u-v^\top C_E v|
 \le K s a/N+2|\ip v{P_E R^{-1}u_S}|,\qquad
 \norm{P_E R^{-1}u_S}\le K s\sqrt{a/N}.
\]
The identity part cancels because $u,v$ are unit vectors.
Comparing the angular density formulas in dimensions $N$ and $N-r$
bounds the log ratio above by $Ks(r+a)+KN|\ip v{P_E R^{-1}u_S}|$.
The $O(sr)$ term includes the change in radial exponent by $r/2$.
Under $\nu_E$ every unit linear projection has tails
$K e^{-cN y^2}$ at level $y$ by the Gaussian representation and
its radial lower tail, since $N-r\asymp N$. The exponential moment
of $2KN|\ip v{P_E R^{-1}u_S}|$ is at most $K e^{Ks^2 a}$
by integrating this tail. This proves \eqref{eq:ratio}.

In particular, for any remaining test, the likelihood cap and
Cauchy--Schwarz give
\begin{align*}
 \int\1_{\mathcal B(u)} L(\theta(u))\dd\omega_E(v)
 &\le e^{2\kappa p}\int\1_{\mathcal B(u)}
        \frac{\varphi_\zeta(u)}{\varphi_E(v)}\dd\nu_E(v)\\
 &\le K\exp\{2\kappa p+Ks(r+a)\}
        \nu_E\{v:\mathcal B(u)\}^{1/2}.
\end{align*}
We first bound the contribution from $a>p/2$, when the fixed
component alone could account for substantial overlap.

%% file: finish.tex
Under $\omega$, write $a=N\sum_{i\le r} z_i^2/\sum_{i\le N}z_i^2$
using independent standard normals. For $p/2\le y\le N$,
\[
 \omega\{a>y\}\le e^{-cN}+2^{r/2}e^{-y/8}\le K e^{-c' y}.
\]
Indeed exclude a denominator below $N/2$, then use the exponential
moment of $\sum_{i\le r}z_i^2$ at $1/4$ and $r\le2s^6p$.
On $a>p/2$ bound the conditional probability under $\nu_E$ by one. Integrating
the weight $\exp\{2\kappa p+Ks(r+a)\}$ against this tail costs
$e^{-\Omega(p)}$ for sufficiently small $\kappa,s$.

Suppose $a\le p/2$. Then $S_{\rm cut}\le a<p$, and the output test requires
$|\ip v{v_{\rm out}}|\ge5d_*$, with $\nu_E$-probability at most
$K e^{-cp}$. It remains to bound $S_{\rm lik}$. For this we couple the
direction $v$ under $\nu_E$ to the full Gaussian of
Proposition~\ref{lem:residual}.

Keep the observation and $u_S$ fixed, draw $Z\sim\mathcal N(0,R)$
and write $Z_S=P_S Z$. The covariance $P_E R|_E$ describes the
marginal of $P_E Z$. For the conditional law we instead need the
inverse of the restricted precision matrix.
Indeed, the terms in $Z^\top R^{-1} Z$ containing $Z_E=P_E Z$ are
$Z_E^\top C_E Z_E+2\ip{Z_E}{P_E R^{-1} Z_S}$. Completing the square shows
that, conditional on $Z_S$, the vector
\[
 Z'_E=Z_E+C_E^{-1}P_E R^{-1} Z_S
\]
has law $\mathcal N(0,C_E^{-1})$. In particular
$v=Z'_E/\norm{Z'_E}$ has law $\nu_E$ and
$\norm{Z-Z'_E}\le K\norm{Z_S}$. Thus the change to the required
law costs only a displacement of the order of a low-dimensional
projection.

Apply Gaussian concentration to the distance from $\mathcal T$
and the two norms below. Since $\norm R_{\rm op}\le3/2$, we have
\[
 \mathrm{dist}(Z,\mathcal T)\le D_{\rm dist}\sqrt p,\qquad
 \norm{Z_S}\le K\sqrt p,\qquad
 |\norm Z-\sqrt N|\le K\sqrt p
\]
except with probability $K e^{-cp}$. Indeed
$\Prob(Z\in\mathcal T)\ge1/4$ forces the mean distance to be
bounded by the lower tail inequality at zero. Also
$\E\norm{Z_S}^2\le 2r$. For the last bound use
$|\operatorname{tr}R-N|\le K s^4p$ from \eqref{eq:smallpsi} and
$\Var(\norm Z)=O(1)$. On this event,
\[
 \norm{\sqrt N u-Z}\le \sqrt a+
   |\sqrt{N-a}-\norm{Z'_E}|+\norm{Z'_E-Z}\le K\sqrt p .
\]
Apply Proposition~\ref{lem:residual} with $D=D_{\rm dist}+K$. Here $u_P=P_*u$,
so $h+\ell+j=\theta$. It follows that $S_{\rm lik}\le K_D s p$
except with $\nu_E$-probability $K e^{-cp}$.

All the tail constants and $D$ can be fixed independently of small
$s$. Choose $\kappa$ small compared with the tail exponents, then
$s$ small enough that $K_Ds<\kappa$, the cost in \eqref{eq:ratio}
is absorbed on both ranges of $a$, and the exceptional observation
bounds hold. Thus each test has planted probability $e^{-\Omega(p)}$.
Taking $A_0$ sufficiently large for the polynomial number of mesh
indices and outputs absorbs their union. Except with probability
$e^{-\Omega(p)}$, the information threshold is never reached and
every tested output has absolute overlap below $6d_*$. The terminal
outputs therefore equal the originals. This proves
Theorem~\ref{thm:experiment}.

\paragraph{From the mesh to continuous time.}
For the trajectory the observation stopping times are also stopping
times in the full driving filtration. On $\mathcal G$ the overlap
drift has total variation at most $K(1+\lambda)N^{-24}$ per mesh
interval and its martingale has bracket increment at most $N^{-25}$.
The exponential martingale inequality with threshold $d_*/2$
from each mesh time costs at most $2e^{-cN^{24}p}$ per interval.
The drift costs less than $d_*/2$ for large $N$, so a union bound
gives the continuous supremum bound at $7d_*$.
Orthogonal equivariance gives the same probability at every fixed
spike for this event. As above take $p=q$, $s\le c_*$ and
$7s\le a_{\rm tar}$ in Theorem~\ref{thm:power}. Then
$7d_*=7s/\lambda$ and $\exp[-\Omega(p)]=\exp[-\Omega(N/\lambda^2)]$.
It suffices to meet \eqref{eq:obs} with $\mathcal H=s^{10}M_*$.
At fixed inverse temperature $b$, \eqref{eq:direct} gives this
deterministically when $4b^2T\le s^{10}M_*$. For any allowed
cost $\mathsf C_*\le cM_*$ choose $c$ small enough to apply
Lemma~\ref{lem:cost}. This proves Theorem~\ref{thm:power}.
\end{proof}

%% file: profile.tex
\subsection{Overlap attainable before strong recovery}
A short record may give useful correlation well before recovery.
To quantify the gain we must first account for what a list can
achieve without observations. Fix $D>0$ and take $n=\lfloor N^D\rfloor$
independent standard Gaussian vectors $\xi_i$. Return $v_i=\xi_i/\norm{\xi_i}$.
For fixed $u$ the $\ip u{\xi_i}$ are independent standard normals.
At $x\sqrt{\log N}$ their two-sided tail is $r=N^{-x^2/2+o(1)}$
for fixed $x>0$. The chance of no exceedance, $(1-r)^n$, tends to
zero for $x<\sqrt{2D}$ and to one for $x>\sqrt{2D}$. By chi-square
concentration all $n$ lengths are $(1+o_{\Prob}(1))\sqrt N$
simultaneously. Thus
\[
 \max_i|\ip u{v_i}|=(\sqrt{2D}+o_{\Prob}(1))\sqrt{\log N/N}.
\]
\Needspace{22\baselineskip}
\begin{corollary}[Overlap before recovery]\label{cor:profile}
Fix $D,h>0$. Let $1\le\lambda=o(\sqrt{N/\log N})$ and take a
uniform spike. For each prescribed rule, allow independent private
randomness and a list of at most $N^D$ unit outputs in either experiment.
\begin{enumerate}
\item Observe a path with $T+\int_0^T\beta\le N^D$. Allow at most
$N^D$ resets at deterministic times, with locations chosen from the
past. Set $\mathsf C_{\rm obs}=\mathsf C_*$, splitting intervals at resets when using Taylor
or energy bounds. In particular $\mathsf C_{\rm obs}=b^2T$ is allowed at any fixed
inverse temperature $b>0$.
\item Make $\mathsf C_{\rm obs}=d$ adaptive exact vector contractions.
\end{enumerate}
There are absolute constants $c,c',K>0$ such that for
$\mathsf C_{\rm obs}\le c\min(N,M_*)$ and all sufficiently large $N$, the largest
absolute overlap in the list is at most
\begin{equation}\label{eq:profile}
 K\left(\sqrt{\frac{(1+D+h)\log N}{N}}+\frac{\lambda\sqrt{\mathsf C_{\rm obs}}}{N}\right)
\end{equation}
except with probability at most $N^{-h}\exp(-c'\lambda^2 \mathsf C_{\rm obs}/N)$.
For a path the bound includes $\sup_{t\le T}|m(X_t)|$ and both
sides of every reset. For the uninterrupted maximum it holds for
each fixed spike.
\end{corollary}

\begin{proof}
Under the null, $\mathcal I(M)\le K_1 \mathsf C_{\rm obs}$ except with probability
at most $e^{-c_1N}$. For direct charges and queries this follows
deterministically from \eqref{eq:direct}. Otherwise apply
Lemma~\ref{lem:cost}, combining the approximating spaces across
resets as in Corollary~\ref{cor:memory}.

Fix $s$ as in Theorem~\ref{thm:experiment} and take
\[
 q=s^2 N/\lambda^2,\qquad p=A_0(1+D+h)\log N+A_1\lambda^2\mathsf C_{\rm obs}/N .
\]
Choose $A_1$ so that $s^8 A_1\ge K_1$. Then $s^6pq\ge K_1\mathsf C_{\rm obs}$,
and $s^6N\ge K_1\mathsf C_{\rm obs}$ for small $c$. Since
$\lambda^2 \mathsf C_{\rm obs}/N\le c\min(\lambda^2,N/\lambda^2)
\le c\min(\sqrt N,N/\lambda^2)$ and $q\gg\log N$, decreasing $c$
ensures $p\le\min(q,\sqrt N)$ for any fixed $A_0,D,h$.

By Section~\ref{sec:tests}, the failure probability at each test is
at most $C e^{-a p}$ for absolute $C,a>0$. The mesh of spacing $N^{-24}$ uses
$O(N^{24}(N^D+N^3))$ indices since $\operatorname{tr}M\le N^3$.
Adding both sides of the resets and the terminal list costs only
$O(N^D)$ more tests. Thus an absolute $A_0$ with $aA_0>30$
suffices for the stated failure bound. The threshold
$7\sqrt{p/N}$ gives \eqref{eq:profile}, with the same interpolation
and equivariance arguments as above. In Theorem~\ref{thm:power},
$p=q=s^2p_*\gg\log N$ already absorbs every fixed polynomial
factor, so its recovery bound is unchanged by the list size.
\end{proof}

For a single average, we can compare the overlap first with that
of one random direction and then with the largest overlap among
$N$ independent random directions.
At sufficiently small fixed $b$, for $p_*\ll T\le N$, one
normalized average has positive overlap
$\asymp_b\lambda\sqrt T/N$ with high probability. Indeed,
$p_*\gg\log N$, so \eqref{eq:delta} applies. The shift
$A_X-A_Z$ has norm and positive component along $u$ both of
order $b\lambda/\sqrt N$. By Lemma~\ref{lem:av} the null norm is
of order $\sqrt{N/T}$, and its direction has overlap
$O_{\Prob}(N^{-1/2})$ by symmetry. Dividing the shift by the null
norm gives a quantity tending to zero but dominating $N^{-1/2}$,
as claimed. The same argument at a deterministic time using
\eqref{eq:R} gives $m(X_T)-m(Z_T)=O_{\Prob}(b\lambda/N)$, so the
typical position in Figure~\ref{fig:scales} retains the null scale.

To dominate the first term of \eqref{eq:profile} requires
$T\gg p_*\log N$. Thus one average matches the list bound up to
constants for $p_*\log N\ll T\le c_b\min(N,M_*)$, where
$c_b=\min(1,c/b^2)$. For $p_*\log N\ll d\le c\min(N,M_*)$
the partial trace in \eqref{eq:traceprofile} does the same for queries.
At the other extreme, even the $N$ coordinate vectors attain the
first term up to constants for a uniform spike, by the same Gaussian
maximum estimate with $u=\xi/\norm\xi$.

%% file: resets.tex
A reset can make the next starting point highly dependent on the
tensor. Once the history and the private seed are known, however,
the new point is determined. Only the intervening observations
contribute to the likelihood.

\Needspace{22\baselineskip}
\begin{corollary}[Time needed with trajectory memory]\label{cor:memory}
Let $c_*N^{1/4}\le\lambda=o(\sqrt{N/\log N})$, $c_*>0$, and
take a uniform spike. Starting uniformly and independently, allow
polynomially many resets at deterministic times to points chosen
from the path so far and independent randomness. Fix $a_{\rm tar}>0$.
In each case below, for sufficiently small $c>0$ the probability
that any position, including either side of a reset, or any member
of a prescribed polynomial list of output directions has absolute
overlap above $a_{\rm tar}/\lambda$ is at most $e^{-\Omega(p_*)}$.
\begin{enumerate}
\item At any fixed inverse temperature $b>0$, take $T\le c M_*$.
\item One may append to this experiment a further reset followed by
$1/b_2$ time at any polynomially bounded $b_2\ge b$, without intervening
resets in this last interval.
\item More generally, take $T+\int_0^T\beta\le N^d$ for fixed $d$ and
$\mathsf C_*\le cM_*$. Split intervals using the Taylor or energy estimate at
each reset and compute the cost piece by piece. Direct charging by
$\int\beta^2$ requires no split.
\end{enumerate}
For equivariant procedures the conclusion holds for each fixed spike.
\end{corollary}
\begin{proof}
Include all private seeds at time zero. Given the previous history,
the next segment begins at the same prescribed point under the
driftless reference law and under the experiment at any fixed raw
tensor. The conditional path likelihoods therefore multiply. Their
coefficients $V_{\rm path}$ and $J$ add over continuous portions, so
\eqref{eq:posterior} holds throughout. In particular $g=P V_{\rm path}$
and $M$ are continuous even at a jump of $X$.

Use Theorem~\ref{thm:experiment} with $p=q=s^2p_*$, choosing
$s$ small enough that $7s<a_{\rm tar}$ and $s\le c_*$. The required budget
is $\mathcal H=s^{10}M_*$. For part 1, \eqref{eq:direct} suffices
since $4b^2T\le\mathcal H$ for small $c$. Test both values at each
reset by including the deterministic reset times in the observation
mesh of Section~\ref{sec:tests}. The number of tests remains
polynomial, and the same martingale bound controls the continuous
pieces. These arguments verify the path reduction used in
Corollary~\ref{cor:profile} for its full range of $p,q$.

For part 3 take spans over continuous portions in the proof of
Lemma~\ref{lem:cost}. The spatial estimates hold on a common tensor
event. The noise estimates at deterministic cuts are uniform over
the past. Thus the same null probability bound on $\mathcal I(M)$
applies without assuming that the reset rule commutes with rotations.
For part 2 use the direct charge $b^2T$ before the final reset.
The last interval has drift mass one, so the constant-phase bound
following Theorem~\ref{thm:info} adds $O(\log(2+b_2))=O(\log N)$.
Since $M_*\gg\log^2 N$, part 3 applies after decreasing $c$.
Finally, equivariance makes the success probability constant in $u$.
\end{proof}

The time in Theorem~\ref{thm:fast} is therefore optimal in order
for cubic path observations at the same fixed temperature. Access
to the driving Brownian increments would change the experiment.
Subtracting their stochastic integral would expose the integrated drift.

%% file: queries.tex
\Needspace{18\baselineskip}
\subsection{Adaptive queries to a single tensor}
\begin{corollary}[Optimal number of exact vector contractions]\label{cor:queries}
For $c_*N^{1/4}\le\lambda=o(\sqrt{N/\log N})$ with fixed
$c_*>0$ and a uniform unknown spike, suppose an
algorithm accesses the same tensor only through queries returning
$Y(v,w,\cdot)$ for unit vectors $v,w$ of its choice. It may choose
queries using all previous answers and independent randomness.
For every fixed $a_{\rm tar}>0$ a sufficiently small $c=c(c_*,a_{\rm tar})>0$ ensures
that after at most $c N^2/\lambda^4$ queries any polynomial list of unit vectors
computed by the algorithm has maximum absolute overlap at most
$a_{\rm tar}/\lambda$ except with probability $e^{-\Omega(N/\lambda^2)}$.
For sufficiently large absolute $C_0$, the same uniform prior and
$C_0 N^{1/4}\le\lambda=o(\sqrt{N/\log N})$,
$O(N^2/\lambda^4)$ such queries suffice for positive strong recovery with high
probability. On an explicitly stored tensor the arithmetic cost
is $O(N^3)$, even if contractions are evaluated separately.
\end{corollary}
The lower bound will use only the dimension of the observations and
their action on $S_e$. The upper bound uses precisely the directions
that $S_e$ tests, by summing selected diagonal slices of $Y$.

\begin{proof}[Proof of the lower bound]
We use an artificial clock to reveal each scalar answer continuously.
It runs only in the proof. The algorithm sees the exact vector at
the end of each query and pays for one call.
A query direction may depend on every previous answer. Conditioning
on the entire sequence of directions in advance could therefore
disclose information about the noise. As in adaptive matrix--vector
queries \cite[Obs.~3.1]{SAR}, we orthogonalize measurements in the order they
arrive.

One query reveals the inner products of the raw array with at most
$N$ tensors of the form $\mathrm{Sym}(v\otimes w\otimes e_i)$.
Orthogonalize the measurements against the preceding ones, skipping
dependent measurements. Under the null, conditionally on the past, the
unmeasured component of the raw array is standard Gaussian on the
orthogonal complement of the measured span. Indeed at each step
the next orthogonal unit direction is fixed given the past, so
revealing its coordinate leaves the same assertion on the smaller
complement. Call this coordinate $z$.

Theorem~\ref{thm:experiment} requires continuous changes of the
conditional covariance. To interpolate one measurement, add an
independent Brownian bridge and reveal
\[
 S_a^{\rm obs}=az+B_a^{\rm br}-aB_1^{\rm br},\qquad 0\le a\le1 ,
\]
using a fresh standard scalar Brownian motion $B^{\rm br}$ for each coordinate.
Under the conditional null, $S^{\rm obs}$ is Brownian motion with
endpoint $z$. Given $(S_s^{\rm obs})_{s\le a}$, the endpoint is Gaussian
with mean $S_a^{\rm obs}$ and variance $1-a$ by independence of future
increments. Only $S^{\rm obs}$ is revealed during the interpolation.
Use a deterministic number of unit intervals, padding skipped or
unused measurements with no new observations. This constructs the
continuous Gaussian observation model used in
Theorem~\ref{thm:experiment}. The variance removed in the new direction
is $a$, giving $M_a$ of Section~\ref{sec:rank}. The algorithm still receives
only the answers at the query endpoints. The interpolation rule given
the underlying array is identical under planting.

\emph{The cost of adaptive measurements.}
At the end of $k$ calls the trace
and input-span bounds of \eqref{eq:direct} hold for the realized
query directions. During the $k$th call, $M$ is bounded above by the
projector at its completion. Hence $\mathcal I(M)\le3k$, so \eqref{eq:obs} holds for
$k\le cN^2/\lambda^4$. Use Theorem~\ref{thm:experiment} with $p=q$ and
$7s<a_{\rm tar}$, choosing also $s^2\le c_*^2$ so $q\le\sqrt N$.
Then $\mathcal H=s^6 q^2=s^{10}M_*$, which accommodates $3k$
for $3c\le s^{10}$.
All previous answers and the final list are measurable in the
augmented observation, so the theorem applies to the algorithm's actual output.

The same embedding works for all the budgets in
Corollary~\ref{cor:profile}.
\end{proof}

\input{qrepair}

%% file: qrepair.tex
\paragraph{How much of the trace to read.}
We adapt the trace initialization of \cite[Algorithm~1]{ADGM}.
Given $u$, the $i$th diagonal query has mean
$\lambda\sqrt N\,u_i^2u$. These means add with the same sign.
The noise in each coordinate grows only as the square root of the
number of queries.

Let $1\le\lambda=o(\sqrt{N/\log N})$, $p_*\ll d\le N$, and let $P_{[d]}$
project onto the first $d$ coordinates. Recall the two sums in
Section~\ref{sec:diagonal}. They satisfy
\[
 s^{(d)}=s_G^{(d)}+\lambda\sqrt N\norm{P_{[d]}u}^2u,\qquad
 r=\frac{s^{(d)}}{\norm{s^{(d)}}}
  =\frac{a^{(d)}}{\norm{a^{(d)}}}.
\]
The noise $s_G^{(d)}$ has covariance $(dI+2P_{[d]})/3$. Indeed the terms use
disjoint symmetric index triples of variance $1/3$, except for the
all-equal triples of variance one. Gaussian concentration and the
uniform prior give
\[
 \frac{\norm{s_G^{(d)}}}{\sqrt{dN}}\ \longrightarrow\ \frac1{\sqrt3},
 \qquad \ip u{s_G^{(d)}}=O_{\Prob}(\sqrt d),\qquad
 \norm{P_{[d]}u}^2=(1+o_{\Prob}(1))d/N
\]
in probability. The signal shift of size $(1+o_{\Prob}(1))\lambda
d/\sqrt N$ dominates $\sqrt d$ since $d\gg p_*$. It is negligible
compared with the full noise norm since $\lambda\sqrt d/N=o(1)$.
Consequently
\begin{equation}\label{eq:traceprofile}
 \ip ur=(\sqrt3+o_{\Prob}(1))\frac{\lambda\sqrt d}{N}.
\end{equation}
This proves the query comparison in Corollary~\ref{cor:profile}.
To reach overlap of order $1/\lambda$ we need $d$ of order $M_*$
in this construction.

\begin{proof}[Proof of the upper bound in Corollary~\ref{cor:queries}]
Take $d=\lfloor A_{\rm tr} M_*\rfloor$ for a large constant $A_{\rm tr}$, and then
choose $C_0$ large enough that $d\le N/2$. Since $M_*=p_*^2$ and
$p_*\gg\log N$, we can apply \eqref{eq:traceprofile}. Fixing one
argument at $r$ now gives a matrix with a large rank-one signal,
\[
 D_r=Y_{\rm sc}(r,\cdot,\cdot)=\mu uu^\top+E_r,\qquad
 \mu=\lambda\ip ur=\sqrt{3A_{\rm tr}}+o_{\Prob}(1).
\]
Although $r$ depends on the noise, $\norm{E_r}_{\rm op}\le K_{\rm inj}$
on $\mathcal G$ because the bound holds for all unit directions.
Choose $A_{\rm tr}$ so $\mu>8K_{\rm inj}$ with high probability.
The leading eigenvalue is at least $\mu-K_{\rm inj}$ and every other
eigenvalue lies in $[-K_{\rm inj},K_{\rm inj}]$ by the min--max
principle. Evaluating the Rayleigh quotient at a leading unit
eigenvector $w$ gives $|\ip uw|^2\ge1-2K_{\rm inj}/\mu$.

From an independent uniform unit vector apply $D_r$ and normalize
$n=\lceil\log_2 N\rceil$ times, using one call per step. Conditional
on the matrix, the initial absolute projection on $w$ is at least
$1/N$ except with probability $O(N^{-1/2})$ by the spherical
coordinate density. The ratio of the perpendicular norm to the
absolute projection is then at most $N7^{-n}=o(1)$ after the last
step. The resulting vector $v$ has constant absolute overlap. One
last call resolves the sign and gives strong recovery, since
\[
 Y_{\rm sc}(v,v,\cdot)=\lambda\ip uv^2u+G_{\rm sc}(v,v,\cdot)
\]
has a positive signal coefficient tending to infinity and noise
norm at most $K_{\rm inj}$. Normalize this answer. A zero vector in
any normalization can be replaced by a fixed unit vector.

This takes $d+n+1=O(M_*)$ calls. With an explicit tensor we can
read the trace in $O(dN)$ operations, form $D_r$ once in $O(N^3)$,
and reuse it for $O(N^2\log N)$ work before the final $O(N^3)$ call.
The next construction proves the stronger arithmetic assertion
when each contraction must be evaluated separately.
\end{proof}

\subsection{Computing each contraction separately}
A fresh dense contraction at each power step would cost a logarithmic
factor. To remove it we restrict both inputs to progressively smaller
supports. The cost then decays quadratically in the step number. We
can afford the resulting loss of signal because using the current
direction in both slots initially amplifies overlap at least
geometrically.

\begin{proof}[Alternative construction for the arithmetic bound]
Use the same trace initialization, increasing $A_{\rm tr}$ and then $C_0$ as
needed. Set $x_0=r$, $z_0=s_G^{(d)}/\norm{s_G^{(d)}}$ and $m_j=\ip u{x_j}$.
By \eqref{eq:traceprofile} and the signal shift estimate,
\[
 \lambda m_0=\sqrt{3A_{\rm tr}}+o_{\Prob}(1),\qquad
 \norm{x_0-z_0}\le\frac{2\norm{s^{(d)}-s_G^{(d)}}}{\norm{s^{(d)}}}\le4m_0
\]
with high probability. We will compare the iterates $x_j$ with
iterates $z_j$ computed from the same noise alone, hence independent
of $u$.

Put $n=\lceil\log_2 N\rceil$ and let $P_j$ project onto the first
$\lfloor N/(j+1)\rfloor$ coordinates. For $0\le j<n$ set
$\rho_j=\lambda m_j^2$ and form
\[
 \widetilde x_{j+1}=P_{j+1}\big(G_{\rm sc}(x_j,x_j,\cdot)+\rho_j u\big),
 \qquad
 \widetilde z_{j+1}=P_{j+1}G_{\rm sc}(z_j,z_j,\cdot).
\]
Normalize each vector to obtain $x_{j+1},z_{j+1}$, using a fixed unit
vector in the indicated support at zero. Only $x_{j+1}$ is computed,
using one query to $Y$ since $\widetilde x_{j+1}=P_{j+1}Y_{\rm sc}(x_j,x_j,\cdot)$.
On $\mathcal G$ the map $x\mapsto G_{\rm sc}(x,x,\cdot)$ has norm and
Lipschitz constant at most $L$ on the unit sphere. As the entire null sequence
is independent of $u$, with high probability simultaneously
\[
 \norm{P_{j+1}u}^2\ge1/(2(j+2)),\qquad
 |\ip u{P_{j+1}G_{\rm sc}(z_j,z_j,\cdot)}|\le K\sqrt{\log N/N}.
\]
The first bound follows from chi-square concentration for a uniform
direction, since each support has size at least $\lfloor N/(n+1)\rfloor$.
For the second, condition on the noise tensor and use a spherical
cap bound at each of the $n$ steps.

Track both the amplified overlap $y_j=\lambda m_j$ and the error
relative to the null iterate. For large fixed $C_{\rm ind}$ we claim
\[
 y_j\ge C_{\rm ind}(j+1)^2,\qquad \norm{x_j-z_j}\le16(j+1)m_j.
\]
Taking $A_{\rm tr}$ large after $C_{\rm ind}$ gives the base case. The quadratic threshold is
chosen so the Lipschitz error $16L(j+1)m_j$ is at most
$\rho_j/(8(j+2))$, since $\rho_j=y_j m_j$. The projected null noise is
also at most $\rho_j/(8(j+2))$, by $\lambda\sqrt{\log N/N}=o(1)$.
Subtracting these two errors from $\rho_j\|P_{j+1}u\|^2$ gives
\[
 \ip u{\widetilde x_{j+1}}\ge\frac{\rho_j}{4(j+2)},\qquad
 \norm{\widetilde x_{j+1}-\widetilde z_{j+1}}\le2\rho_j,\qquad
 \norm{\widetilde x_{j+1}}\le L+\rho_j .
\]
Normalization gives $\|x_{j+1}-z_{j+1}\|\le4\rho_j/\|\widetilde x_{j+1}\|
\le16(j+2)m_{j+1}$, valid even with the fallback at $\widetilde z_{j+1}=0$.
For $c_3=1/(4(L+1))$ it also gives the single recursion
\[
 y_{j+1}\ge\frac{c_3}{j+2}\min(y_j^2,\lambda)
          \ge\min\left(4y_j,\frac{c_3\lambda}{j+2}\right).
\]
Both entries on the right are at least $C_{\rm ind}(j+2)^2$ for
$0\le j<n$ and large $N$, proving the induction. Iterating with
the common floor $c_3\lambda/(n+1)$ for the second entry gives
$y_n\ge\min(4^n y_0,c_3\lambda/(n+1))=c_3\lambda/(n+1)$.
Thus $\lambda m_n^2\to\infty$ on this event.

\emph{Recovery and arithmetic cost.}
A final unrestricted query at $(x_n,x_n)$ followed by
normalization gives positive overlap $1-o(1)$ by the uniform
noise bound. The query count is
$d+n+1=(A_{\rm tr}+o(1))N^2/\lambda^4\le N$ for large $N$.
The trace reads $O(dN)$ entries. A contraction at step $j$ uses
$O(N^3/(j+1)^2)$ arithmetic operations even for a full output,
so the total is $O(N^3)$.
\end{proof}

%% file: buffers.tex
A brief pulse can have arbitrarily large $\int\beta^2$ with bounded
$\int\beta$. We study how such pulses affect both the overlap attained by
the trajectory and the information available from finitely many observations.

Table~\ref{tab:schedules} gives examples for $\lambda=C N^{1/4}$ with $C>0$ fixed.
Write $U=T+\int_0^T\beta$, $r_0=M\sqrt{\log N/N}$, $r=a_{\rm tar}/\lambda$,
$p_*=N/\lambda^2$, $M_*=p_*^2$ and use $\mathsf C_*$ from Lemma~\ref{lem:cost}.
A moving bound means $\int_s^t\beta\le A+b_0(t-s)$ on every interval
for small fixed $b_0>0$. A polynomial cap means $\beta\le N^a$ for fixed $a\ge0$.

\begin{table}[!ht]
\centering\footnotesize
\setlength{\tabcolsep}{3.5pt}
\newcolumntype{J}[1]{>{\raggedright\arraybackslash}p{#1}}
\begin{tabular}{@{}l J{.146\linewidth} J{.351\linewidth} J{.16\linewidth} c l@{}}
\toprule
Result & Observations & Schedule condition & Time limit & Radius & Hit bound\\
\midrule
\ref{thm:basic} & State & Moving, $A=O(1)$ & $T\le N^d$ & $r_0$ & $N^{-p}$\\
\addlinespace
\ref{lem:cost} & State & $\mathsf C_*=o(\sqrt N)$ & $U\le N^d$ & $r_0$ & $o(1)$\\
\addlinespace
\ref{cor:memory} & Full path & $\mathsf C_*\le c M_*$, split at resets & $U\le N^d$ & $r$ & $e^{-\Omega(p_*)}$\\
\midrule
\ref{thm:buffers} & State & Local hit bound and \eqref{eq:buffer} & $T\le N^d$ & $r$ & $e^{-\Omega(p_*)}$\\
\addlinespace
\ref{thm:arbitrary} & State & Moving, $A=c\sqrt N$ & $T\le N^d$ & $r$ & $e^{-\Omega(p_*)}$\\
\addlinespace
\ref{thm:shortsteps} & State & Moving, $A=cN^{4/7}$ & $T\le N^d$ & $r$ & $e^{-\Omega(p_*)}$\\
\addlinespace
\ref{thm:shortsteps} & State & Moving, $A=M_*N^{-\delta}$, polynomial cap & $T\le N^d$ & $r$ & $e^{-\Omega(p_*)}$\\
\addlinespace
\ref{thm:snap} & $\le cM_*$ readings & Polynomial cap & $U\le M_*N^{-\delta}$ & $r$ & $e^{-\Omega(p_*)}$\\
\bottomrule
\end{tabular}
\caption{Probability of reaching each absolute overlap.
State rows use a fixed spike and no resets. The other rows allow polynomial
lists and adaptive resets at predetermined times under a uniform spike.
The full path permits polynomially many resets. With discrete readings,
resets are allowed only at observations. The initial point is observed for free. Fix $a_{\rm tar},d,p>0$ and
$0<\delta<1$. Take $M$ large and $c$ small.}
\label{tab:schedules}
\end{table}

\subsection{How reheating and short pulses affect the current state}

To apply Theorem~\ref{thm:power} on successive intervals we must
handle initial states that already depend on the tensor. Start a
comparison trajectory from an independent uniform point on the
same tensor. A preceding interval of weak drift, called a \emph{buffer},
gives us time to steer the paths together at small cost.

\Needspace{12\baselineskip}

\begin{theorem}[Comparison after a buffer]\label{thm:buffers}
Fix $\lambda=C N^{1/4}$, $C>0$, $a_{\rm tar}>0$ and put $r=a_{\rm tar}/\lambda$.
Partition a polynomial horizon into polynomially many deterministic
target intervals $[s_j,t_j]$. Choose deterministic $0\le a_j\le s_j$.
Suppose that on each enlarged interval $[a_j,t_j]$, the planted
process with the prescribed schedule and an independent uniform
start at $a_j$ reaches $|m|\ge r$ with probability at most
$e^{-c\sqrt N}$ for a fixed $c>0$. Set
$\kappa_N=(N-2)/(2N)$ and $L_0=L+12(a_{\rm tar}+1)$. Require for every $j$
either $a_j=0$ or
\begin{equation}\label{eq:buffer}
 F_j^{\rm buf}=\int_{a_j}^{s_j}
  \exp\left(2\kappa_N(v-a_j)-2L_0\int_{a_j}^v\beta(w)\dd w\right)
  \dd v\ge C_1\sqrt N
\end{equation}
for a sufficiently large $C_1$ depending on $c$.
The original uninterrupted trajectory reaches $|m|\ge r$ with
probability at most $e^{-\Omega(\sqrt N)}$.
\end{theorem}

The integral $F_j^{\rm buf}$ determines the steering cost. When $a_j>0$,
energy $\pi^2N/F_j^{\rm buf}$ suffices on $\mathcal G$ to ensure meeting
by $s_j$ or an earlier exit.

For example, alternate intervals of length $c_2N$ at a fixed inverse
temperature with intervals of free Brownian motion of length
$\frac12\log N+C_2$. Each target consists of a cold interval and the
following free interval. Use the preceding free interval, when
present, as its buffer. The free intervals have zero observation cost
and give $F_j^{\rm buf}=(e^{2\kappa_N(s_j-a_j)}-1)/(2\kappa_N)$.
Thus $C_2$ large gives \eqref{eq:buffer}, while $c_2$ small makes
the observation cost of each enlargement a sufficiently small
multiple of $N$ for Theorem~\ref{thm:power}, applied at $a_{\rm tar}/2$.
We can repeat this pattern polynomially many times or vary the
temperature within each interval subject to the two bounds.

\begin{proof}
Consider the event that the \emph{first} hit by $X$ occurs in
$[s,t]=[s_j,t_j]$. On this event $|m(X_v)|<r$ for $v<s$, which
controls the planted drift throughout the buffer. Write $a=a_j$.
For $a=0$ use the hypothesis directly.

For $a>0$, under $\mathbb P$ start a second planted process $X^{\rm buf}$ at
$a$ from an independent uniform point. Drive it by parallel transport
of the noise of $X$ and add a tangent drift of speed $\nu(v)$ toward
$X$ along the minimizing geodesic. Stop steering at meeting, at the
first $|m|\ge r$ in either process or at $s$, and use no control on
$\mathcal G^c$. After meeting continue identically. After any other
stop continue without steering, using common Brownian noise.

To choose the steering speed $\nu$, we estimate how the distance
between the paths evolves during the buffer.
The geodesic distance on $S_N$ is
\[
 d_{\rm geo}=2\sqrt N\arcsin\!\left(\frac{\norm{X-X^{\rm buf}}}{2\sqrt N}\right).
\]
Steering contributes exactly $-\nu$ to $d_{\rm geo}'$. By \eqref{eq:parallel}
the contribution of spherical Brownian motion is
\[
 -\frac{N-2}{\sqrt N}\tan\!\left(\frac{d_{\rm geo}}{2\sqrt N}\right)
 \le -\kappa_N d_{\rm geo} .
\]
There is no distance martingale. The initial points are almost surely
nonantipodal. Since the displayed derivative tends to $-\infty$ near
antipodes and the endpoint forces are bounded for fixed $N$, the
cut locus cannot be reached before stopping.
This justifies using parallel transport throughout, by local existence
away from coincidence and antipodes.

The disorder contributes at most $L\beta d_{\rm geo}$ by the first variation of
length, integrating its covariant derivative along the arc. For the
signal we know the overlap bound only at the endpoints. The chord
Lipschitz constant of $3\lambda\sqrt N\,m^2 Q_Xu$ there is at most
$6\lambda(r+r^2)$ by differencing the two factors. For $d_{\rm geo}\le\sqrt N$
conversion to arc length costs at most $\sec(1/2)$. For longer arcs
bound the derivative by the sum of the two force norms,
$6\lambda\sqrt N r^2$, before multiplying by $\beta$. Thus for
large $N$, with $\Lambda(v)=-\kappa_N(v-a)+L_0\int_a^v\beta$,
\[
 d_{\rm geo}'\le \Lambda' d_{\rm geo}-\nu,\qquad
 (e^{-\Lambda}d_{\rm geo})'\le-e^{-\Lambda}\nu .
\]
To overcome any initial distance it suffices to take
$\int_a^s e^{-\Lambda}\nu\ge\pi\sqrt N$. By Cauchy--Schwarz the minimum
of $\int_a^s \nu^2$ subject to this constraint occurs when $\nu$
is proportional to $e^{-\Lambda}$. Since $F_j^{\rm buf}=\int_a^s e^{-2\Lambda}$, choose
\[
 \nu=\pi\sqrt N\,e^{-\Lambda}/F_j^{\rm buf},\qquad
 \int_a^s \nu^2=\pi^2 N/F_j^{\rm buf} .
\]
As $d_{\rm geo}(a)<\pi\sqrt N$, meeting occurs strictly before $s$ if neither
path has already exited. On $\mathcal G$ a first hit by $X$ in the
target therefore implies a hit by $X^{\rm buf}$ in the enlargement.

\Needspace{7\baselineskip}
The assumed hit bound applies to $X^{\rm buf}$ without steering. We therefore
change measure from $\mathbb P$, under which $X$ has its prescribed
law, to $\mathbb Q$, under which $X^{\rm buf}$ has its unsteered law. The next
proof reverses the roles of the two paths, so we record both
directions of the comparison.
If $w$ is the adapted control in Brownian coordinates and
$\int\norm w^2\le E$ deterministically, use the density
\[
 \frac{\dd\mathbb Q}{\dd\mathbb P}
 =\exp\left(-\int\ip w{\dd B'}-\tfrac12\int\norm w^2\dd v\right),
\]
where $B'$ drives the controlled process. Under $\mathbb Q$ the
shifted driver $B'+\int w$ is Brownian and the law at the start
of the comparison is unchanged. Applying Novikov's criterion to
the doubled controls in both directions bounds the second moments
of the density and its reciprocal under their respective reference
laws by $e^E$. Cauchy--Schwarz then gives for any event $\mathcal B$
\[
 \mathbb P(\mathcal B)\le e^{E/2}\mathbb Q(\mathcal B)^{1/2},\qquad
 \mathbb Q(\mathcal B)\le e^{E/2}\mathbb P(\mathcal B)^{1/2}.
\]
Here $B'$ is the rotated Brownian motion driving $X^{\rm buf}$, and the
steering is tangent, so $E=\pi^2N/F_j^{\rm buf}$ suffices. Under $\mathbb Q$,
$X^{\rm buf}$ has precisely the unsteered planted law from a fresh point,
including the original distribution of the disorder. Its hit
probability under $\mathbb P$ is therefore at most
$\exp(\pi^2 N/(2F_j^{\rm buf})-c\sqrt N/2)$. Choose $C_1>2\pi^2/c$ and sum
over targets, adding $\mathbb P(\mathcal G^c)$ once.
\end{proof}

We now need a hit bound on each enlarged interval even when the
inverse temperature has arbitrarily high peaks. We spread each pulse
over a longer interval, lowering its height while preserving its
drift mass. We then steer the original process toward the dilated
path to compensate for the extra Brownian motion. The weight used to
control this error will also enter the proof of
Theorem~\ref{thm:shortsteps}, where we improve the intercept from
order $\sqrt N$ to order $N^{4/7}$ at the same signal strength.

\Needspace{9\baselineskip}
\begin{theorem}[Moving integral bound with unrestricted peak heights]\label{thm:arbitrary}
Fix $d>0$, $\lambda=C N^{1/4}$ with $C>0$, and $a_{\rm tar}>0$.
There are $c_3,b_3,c_4>0$ such that for all deterministic schedules
satisfying
\begin{equation}\label{eq:moving}
 \int_s^t\beta\le c_3\sqrt N+b_3(t-s)\qquad(0\le s\le t\le N^d)
\end{equation}
the probability of reaching $|m|\ge a_{\rm tar}/\lambda$ by $N^d$ is at most
$e^{-c_4\sqrt N}$. There is no restriction on the number of switches.
\end{theorem}

\begin{proof}
First consider a uniform start with $T\le\sqrt N$ and
$A_T=\int_0^T\beta\le c_5\sqrt N$, $0<c_5\le1$.
Write $r=a_{\rm tar}/\lambda$. On $\mathcal G$ the preceding chord estimate
shows that the full projected field is $L_0$-Lipschitz between
points in $|m|\le r$.

\leavevmode\phantomsection\label{par:weight}%
Later pulses can amplify a small separation between the original
path $X$ and a planted process $\widetilde X$ run on a dilated
clock $\tau$. In comparisons at time $t$ we abbreviate $X_t$ and
$\widetilde X_{\tau(t)}$ by $X$ and $\widetilde X$. We multiply the
normalized squared distance $\widehat D=\norm{X-\widetilde X}^2/N$ by a weight $R_{\rm wt}(t)$
that depends on the schedule after $t$.
The drift of $\widehat D$ can include an expansion term $2L_0\beta \widehat D$.
Steering at rate $2R_{\rm wt}$ will subtract at least
$2R_{\rm wt}\widehat D$ while the paths are close. The steering energy per unit time
is at most $4NR_{\rm wt}^2\widehat D$. We therefore want the drift of $R_{\rm wt}\widehat D$, before
adding the noise from dilation, to be at most $-R_{\rm wt}^2\widehat D$. It suffices
that
\[
 R_{\rm wt}'/R_{\rm wt}+2L_0\beta-2R_{\rm wt}\le -R_{\rm wt}.
\]
We also want $R_{\rm wt}\ge1$ so a bound on $R_{\rm wt}\widehat D$ controls the distance.
Allowing one extra unit of decay and working backwards from
terminal weight one gives
\[
 R_{\rm wt}'/R_{\rm wt}=-2L_0\beta+R_{\rm wt}-1,\qquad R_{\rm wt}(T)=1 .
\]
Solve the linear equation for $1/R_{\rm wt}$ and integrate the
logarithmic derivative. With $\rho=1+2L_0\beta$, this gives
\[
 \begin{aligned}
 1/R_{\rm wt}(t)&=e^{-\int_t^T\rho}+\int_t^T e^{-\int_t^s\rho}\dd s,\\
 \log R_{\rm wt}(t)+\int_t^T(R_{\rm wt}-1)&=2L_0\int_t^T\beta .
 \end{aligned}
\]
In particular $R_{\rm wt}\ge1$ and $\int_0^T R_{\rm wt}\le T+2L_0 A_T$.
To keep the weighted error small, make the added variance per unit
drift mass inversely proportional to $R_{\rm wt}$. For $M_0\ge1$ let
$\beta_{\rm base}=M_0\sqrt N(1+A_T)$ and dilate physical time by
\[
 \beta_{\rm cap}(t)=\beta_{\rm base}R_{\rm wt}(t),\qquad
 v(t)=\sqrt{1+\frac{\beta(t)}{\beta_{\rm cap}(t)}},\qquad \dd\tau=v^2\dd t .
\]
Set $\tau(0)=0$ and $\widetilde\beta(\tau(t))=\beta(t)/v(t)^2$.
This preserves drift time, adds at most $A_T/\beta_{\rm base}$ physical time and
bounds the new inverse temperature by $\beta_{\rm cap}(t)$.

We need a hit bound for the dilated path before we can choose
$M_0$ to control the cost of steering. For all $M_0\ge1$ and
$c_5\le1$ the sum of the new duration and
drift mass is at most $T+A_T/\beta_{\rm base}+A_T\le N$ for large $N$. Apply
Theorem~\ref{thm:power} with this common horizon bound and
overlap constant $a_{\rm tar}/3$. It supplies $c_6,c_7>0$, independent of
$M_0,c_5$, such that the unsteered dilated trajectory $\widetilde X$
reaches $|m|\ge r/2$ with probability at most $e^{-c_6\sqrt N}$
provided $\mathsf C_*\le c_7N$. We can now fix
\[
 M_0>\max(1,8C^2/a_{\rm tar}^2,8/c_6).
\]
This will keep the normalized distance below $r/2$ and the steering cost
within the available exponent. It remains to choose $c_5$ small
enough for the information bound.

To bound $\mathsf C_*$, partition the original interval into blocks
$I_i$ by increments $\zeta$ of $\int_0^t(\beta+R_{\rm wt})$, allowing a
shorter last block. There are $O(1+A_T+T)$ blocks. On each block the
differential equation bounds the variation of $\log R_{\rm wt}$ by a
constant. Thus $R_{\rm wt}$ stays within a constant factor of its initial
value $R_{{\rm wt},i}$ there. Write $\widetilde I_i=\tau(I_i)$.
Using $\beta^2/v^2\le\beta_{\rm cap}(t)\beta$ and
$\int_{I_i}(\beta+R_{\rm wt})\le\zeta$ gives
\[
 \begin{aligned}
 |\widetilde I_i|&=\int_{I_i} v^2\dd t\le K_1/R_{{\rm wt},i},\\
 E_{\widetilde\beta}(\widetilde I_i)
 &=\int_{I_i} \frac{\beta^2}{v^2}\dd t
 \le K_1 \beta_{\rm base} R_{{\rm wt},i} .
 \end{aligned}
\]
The factor $R_{{\rm wt},i}$ cancels in the bound on
$\sqrt{|\widetilde I_i|E_{\widetilde\beta}(\widetilde I_i)}$ in
Theorem~\ref{thm:info}. The drift increments are at most $\zeta$,
and $\log R_{{\rm wt},i}\le2L_0 A_T$, so we may use
\[
 \mathsf C_*=\mathsf C\le K_2(1+A_T+T)(1+\log \beta_{\rm base}+A_T+\sqrt{\beta_{\rm base}}).
\]
For fixed $M_0$, the upper limit of $\mathsf C/N$ is at most
$K_2(1+c_5)(c_5+\sqrt{M_0c_5})$. Since $M_0$ is now fixed, choose $c_5$
so this upper limit is strictly below $c_7$.

We now transfer the hit bound from the dilated path $\widetilde X$ to the
original process $X$. Under $\mathbb P$ couple the paths from the
same point with parallel noise of speeds $1,v$ in the original clock.
Under this law $\widetilde X$
is the unsteered dilated path, with curvature drift $-\alpha v^2 \widetilde X$.
Both field multipliers are $\beta$. Add the drift $2R_{\rm wt} Q_X \widetilde X$ to
$X$, whose original law will hold under $\mathbb Q$. Write
$q(t)=\ip X{\widetilde X}/N=1-\widehat D/2$. Stop steering on $\mathcal G^c$, at $|m|\ge r$ in
either copy, at $\widehat D\ge1$ or at the energy cutoff below. Continue
without control using common Brownian noise after the stop.

The squared Frobenius norm of the noise difference is
$(N-1)(v-1)^2+v\widehat D$ by the same frame rotation as in \eqref{eq:parallel}.
The curvature and noise contribution to the drift of $\widehat D$ is therefore
\[
 -\alpha(1+v^2)\widehat D+(1-1/N)(v-1)^2+v\widehat D/N\le\beta/\beta_{\rm cap}(t) .
\]
Only the excess noise contributes to the distance martingale $M^{\widehat D}$,
so $\dd\langle M^{\widehat D}\rangle\le 4\widehat D\beta\dd t/(\beta_{\rm cap}(t)N)$.
The steering contributes $-2R_{\rm wt}(1+q(t))\widehat D\le-2R_{\rm wt}\widehat D$. Multiplication by $R_{\rm wt}$
now cancels the possible drift expansion and replaces $R_{\rm wt}/\beta_{\rm cap}(t)$ by $1/\beta_{\rm base}$.
For $V=R_{\rm wt}\widehat D$, write $M^{\rm wt}$ for the martingale part. We obtain
\[
 \begin{aligned}
 \dd V &\le(-R_{\rm wt}^2 \widehat D+\beta/\beta_{\rm base})\dd t+\dd M^{\rm wt},\\
 \dd\langle M^{\rm wt}\rangle &\le4V\beta\dd t/(\beta_{\rm base}N).
 \end{aligned}
\]
The negative term controls the squared steering speed. Stop if
$V+\int_0^t R_{\rm wt}^2\widehat D$ reaches $h=2(1+A_T)/\beta_{\rm base}=2/(M_0\sqrt N)$.
Reaching this cutoff requires $M^{\rm wt}\ge h/2$ with bracket at most
$2h^2/N$, an event of probability at most $e^{-N/16}$.

Before stopping, $\widehat D\le V\le h$, so the distance cutoff is impossible.
Our choice of $M_0$ gives $\sqrt h<r/2$, so a hit by $X$
forces $\widetilde X$ to reach $r/2$ in absolute overlap, apart from the
tensor and energy exceptions. The squared Brownian control costs at
most $4N\int R_{\rm wt}^2\widehat D\le4Nh$. Applying the second measure comparison
in Theorem~\ref{thm:buffers} to the event $\mathcal B_{\rm hit}$ of a hit
by $X$ gives
\[
 \mathbb Q(\mathcal B_{\rm hit})
 \le e^{4\sqrt N/M_0}\left(e^{-c_6\sqrt N}+e^{-\Omega(N)}\right)^{1/2}
 \le e^{-\Omega(\sqrt N)} .
\]
The last inequality uses $8/M_0<c_6$.

Finally take targets of length $\sqrt N/2$, with the last possibly
shorter. After the first, give each the preceding $\sqrt N/2$ units
as a buffer. Take $c_3+b_3<c_5$ and $2L_0(c_3+b_3)<1/8$.
Each enlargement satisfies the uniform-start bound just proved, and
the last unit of each buffer alone contributes $e^{\Omega(\sqrt N)}$
in \eqref{eq:buffer}. Apply Theorem~\ref{thm:buffers}.
\end{proof}

%% file: shortsteps.tex
\subsection{What can a short transition reveal?}
\label{sec:shortsteps}

An observer of a continuous path can examine its motion on every time
scale. The uninterrupted process carries forward just the endpoint of
each interval. We exploit this distinction by simulating a short
transition with a bounded number of tensor queries. One application
allows more drift in \eqref{eq:moving}. Another limits what an observer
can learn from a sequence of exact positions, even with resets.

Recall the query scale $M_*=N^2/\lambda^4$ and the exponent
$p_*=N/\lambda^2=\sqrt{M_*}$. Fix $c_*,a_{\rm tar}>0$, $0<\delta<\eta\le1$
and assume $\lambda\ge c_*N^{1/4}$, $M_*\ge N^\eta$.
All horizons are at most $N^d$ for fixed $d$.
We call $\int_I\beta$ the drift mass of $I$. At
$\lambda=C N^{1/4}$, the first alternative below gives an intercept
of order $N^{1-\delta}$ for polynomially bounded temperatures.
The second gives order $N^{4/7}$ without a height bound.

\Needspace{24\baselineskip}
\begin{theorem}[Moving bounds on drift mass]\label{thm:shortsteps}
Fix $a>0$. From a uniform start, for every fixed spike,
\[
 \Prob\{\sup_{t\le T}|m(X_t)|\ge a_{\rm tar}/\lambda\}\le e^{-\Omega(p_*)}
\]
under either of the following conditions.

\emph{(i) Logarithmic mass on short intervals.}
For some fixed $C_{\rm loc}>0$, every interval of length at most $N^{-a}$
has drift mass at most $C_{\rm loc}\log N$, and
\begin{equation}\label{eq:nearly}
 \int_s^t\beta\le M_* N^{-\delta}+b_0(t-s)
 \qquad(0\le s\le t\le T).
\end{equation}

\emph{(ii) A bound on a sum of powers.}
For fixed $\gamma>0$ and $M_*^\gamma\le A\le M_*N^{-\gamma}$,
\eqref{eq:nearly} holds with $A$ in place of $M_*N^{-\delta}$.
In addition, in any interval of length at most $D_1 A$,
every collection of disjoint subintervals
$I_j$ of individual length at most $N^{-a}$ satisfies
\begin{equation}\label{eq:power-window}
 \sum_j\left(\int_{I_j}\beta\right)^{7/4}\le c\,M_* .
\end{equation}
Here $D_1$ is sufficiently large and $b_0,c$ are sufficiently small
depending only on the fixed parameters in the respective alternatives.
\end{theorem}

The exponent $7/4$ in \eqref{eq:power-window} comes from counting
the Taylor coefficients needed to simulate a pulse. A drift mass
$A'$ concentrated on a very short interval can amplify errors by
$e^{O(A')}$. To achieve the required accuracy, Appendix~\ref{sec:hybrid}
uses $O(A')$ coefficients per expansion. Sharing one expansion over
each interval of drift length $D$ gives about $A'/D$ intervals
before subdivision. Under the null, the integrated squared speed
of the gradient flow is bounded by the range of its potential.
The appendix shows that the small stochastic corrections preserve
this order-one bound. Thus at most order $D^3$ disjoint intervals can spend more than
a fixed multiple of $D^{-3}$ in energy, the scale at which the
approximation may require subdivision. Balancing $A'/D$ against $D^3$ suggests
$D=(A')^{1/4}$. The initial partition then has order $(A')^{3/4}$
intervals and requires $O(A'\cdot(A')^{3/4})=O((A')^{7/4})$
coefficients in total.
Appendix~\ref{sec:hybrid} proves that the total coefficient count
for these shared expansions still satisfies this bound after subdivision.

To apply part~(i) under any polynomial height bound, take $a$ large
enough that the local mass bound holds. For the threshold example above choose
$\delta<\eta<1$ and, if needed, absorb a fixed factor in the
intercept by decreasing $\delta$ slightly in the theorem.

To see what the second assertion adds, put $A_j=\int_{I_j}\beta$.
Their sum is at most $(1+b_0D_1)A$. Two elementary estimates give
different ways to meet \eqref{eq:power-window}.
\begin{itemize}
\item Since $\sum A_j^{7/4}\le(\sum A_j)^{7/4}$, the moving bound
alone suffices with $A=c_0M_*^{4/7}$, with arbitrary heights and
switching. Choose $0<\gamma<3\eta/7$ and then $c_0$ small.
\item Since $\sum A_j^{7/4}\le(\sup A_j)^{3/4}\sum A_j$, the
intercept $A=M_*N^{-\delta}$ works even with local mass bound
$c_1N^{4\delta/3}$ in place of $C_{\rm loc}\log N$. Take
$0<\gamma<\min(\eta-\delta,\delta)$ and $c_1$ small.
\end{itemize}

\Needspace{18\baselineskip}
We next allow an observer to record exact positions and reset the
process. A reset can depend discontinuously on a recorded point,
so even a tiny simulation error can produce two unrelated future
paths. We reserve a short part of each interval to force exact
agreement at the next observation.

\begin{theorem}[Memory of exact observations]\label{thm:snap}
Let the spike be uniform and $\beta\le N^a$ with $a\ge0$ fixed.
An observer sees the initial point and $n$ further positions at
deterministic times in nondecreasing order. Assume
\[
 \begin{aligned}
  T+\int_0^T\beta(t)\dd t &\le M_*N^{-\delta}
       &&\text{(physical time plus drift mass)},\\
  n &\le cM_* &&\text{(additional readings)}.
 \end{aligned}
\]
At each observation the observer may reset to a point of $S_N$
chosen measurably from the observations so far and independent
private randomness. The tensor and driving noise remain hidden.
For sufficiently small $c>0$ the probability of any visit to
$|m|\ge a_{\rm tar}/\lambda$, including the reset points, is at most
$e^{-\Omega(p_*)}$. The same bound holds for the event that a
polynomial list of unit vectors estimated from the observations
contains a vector $v$ with $|\ip uv|\ge a_{\rm tar}/\lambda$.
\end{theorem}

Both proofs use the same simulation of a short transition.
A stochastic Taylor expansion of the endpoint involves iterated
integrals along an entire Brownian path. Evaluating these terms
directly could require many tensor queries. We change Gaussian
variables so that, to the prescribed order, only a fixed number of
Gaussian vectors enter the computation. Even a trace over all $N$
coordinates can be replaced by a random contraction if we compensate
for its fluctuation in this same change of variables.

In fixed dimension Davie gives high-order Gaussian polynomial
couplings for diffusion endpoints \cite[Thm.~4 and \S4]{DP},
\cite[Thm.~1 and \S5]{Davie}. A related use of invariant
auxiliary flows for query complexity appears in \cite[\S\S5,7]{Subpoly}.
Here we need dimension-independent query counts, exponentially small
tails and deterministic measurable schedules. We count tensor queries
only, allowing exact deterministic integrals of the schedule.

The update may start at a point computed from earlier queries
to the same tensor. To handle this dependence
we bound the probability of an exceptional start by appending
independent probe queries after the simulation. The test is used
only in the proof, and the update can be run at every start.

\Needspace{20\baselineskip}
\begin{lemma}[A short transition from an adaptive start]\label{lem:shortstep}
Fix $d_0,D>0$. In unit coordinates $x=X/\sqrt N$,
a deterministic interval of duration $\Delta>0$ and drift mass
$\mu$ with $\Delta+\mu\le N^{-d_0}$ admits a randomized unit-sphere
update $y\mapsto\widehat y$ using at most $n_{\rm step}$ vector contractions
with $Y$. Here $n_{\rm step}$ depends only on $d_0,D$ and the fixed parameters above.

Outside an exceptional set $\mathcal B_{\rm start}$ of triples $(Y,u,y)$,
if $|\ip uy|\le a_{\rm tar}/(8\lambda)$ we can couple the update to a true
transition $z$ from $y$ so that, except with conditional probability
$e^{-\Omega(p_*)}$,
\begin{equation}\label{eq:stepacc}
 \sup_{0\le t\le\Delta}|\ip{u}{z_t}|\le a_{\rm tar}/(4\lambda),\qquad
 \norm{\widehat y-z_\Delta}\le N^{-D}.
\end{equation}
If $\beta\le N^a$, we can replace $N^{-D}$ by $N^{-D}\sqrt\Delta$,
allowing $n_{\rm step}$ to depend on $a$. We condition on the past, tensor,
spike and starting point. The coupling uses fresh Brownian motion
and independent auxiliary seeds. The simulation inputs have their
prescribed product law under this conditioning, though they may
depend on the current Brownian piece and be revealed only at its end.

For a uniform spike, let $n$ starts depend only on $n_{\rm qry}$ adaptive
contractions and independent seeds. If $n+n_{\rm qry}\le c'M_*$ for small
enough $c'>0$, the probability of an exceptional triple or a start
violating the overlap bound is at most $e^{-\Omega(p_*)}$.
\end{lemma}

Appendix~\ref{sec:gauss} defines $\mathcal B_{\rm start}$ by a conditional
probe probability and proves the lemma. We call a start \emph{good}
if it lies outside $\mathcal B_{\rm start}$ and satisfies the overlap bound.

\begin{proof}[Proof of Theorem~\ref{thm:shortsteps}]
Both cases reduce to controlling one interval.
Denote the intercept by $A$. Take targets and preceding
buffers of length $D_1 A/2$ with $D_1>40(1+L_0)$, omitting the first
buffer and shortening the last target if necessary. On the last
quarter of a buffer the exponent in \eqref{eq:buffer} is at least
\[
 2\kappa_N(3D_1 A/8)-2L_0(1+b_0 D_1/2)A=\Omega(A)
\]
for small enough $b_0$. In the first case $A\ge N^{\eta-\delta}$,
and in the second $A\ge N^{\eta\gamma}$. Thus $N/F_j^{\rm buf}=o(p_*)$ for every nonempty buffer.
The proof of Theorem~\ref{thm:buffers} applies with failure exponent
$p_*$, since the same $L_0$ works whenever $\lambda r=a_{\rm tar}$ and $r\to0$.

It remains to bound the hit probability on one enlargement of length
$T\le D_1 A$ with $1+T+\int_0^T\beta=O(A)$. Start uniformly. Equivariance
of the uninterrupted process lets us take a uniform spike.

\leavevmode\phantomsection\label{par:threeprocesses}%
Subdivide the interval at deterministic times $t_j$ and use the
weight $R_{\rm wt}$ from Theorem~\ref{thm:arbitrary}.
The simulated endpoint of each piece becomes available only at
its end, too late to guide the uninterrupted path on that piece.
We therefore run a diffusion $z$ from the same starting point as
the simulation and steer the uninterrupted path toward the current
position of $z$.
Under $\mathbb P$ we couple the following three processes in unit coordinates.
\begin{itemize}
\item The simulation starts at the original point. Its inputs are
random seeds, tensor answers and, in case (ii), auxiliary paths.
We reveal its endpoint $\widehat y_j$ only at $t_j$,
when it becomes the next simulated start.
\item On each piece an unsteered diffusion $z$ starts at the
simulated point. Fresh Brownian increments determine its path
up to $z_{t_j-}$. At $t_j$ we transform these increments together
with auxiliary randomness to provide the simulation inputs.
Then replace $z_{t_j-}$ by $z_{t_j}=\widehat y_j$.
\item A process $x$ starts from the same initial point and continues
without resets. Until $t_j$ it uses only the evolving $z$ on
this piece. Drive $x$ by parallel rotation of the noise of $z$
and add the steering drift $4R_{\rm wt}P_x z$, where
$P_x=I-xx^\top=Q_{\sqrt N x}$ for a unit vector $x$.
\end{itemize}
Thus the steering is adapted in the filtration containing the tensor,
spike, past drivers and simulation outputs already revealed. Stop steering on
$\mathcal G^c$, on exit from $|\ip ux|,|\ip uz|<a_{\rm tar}/\lambda$,
at $d_{\rm unit}=\norm{x-z}\ge1$ (also checked at each cut), or when
$\int_0^t R_{\rm wt}^2d_{\rm unit}^2$ reaches $N^{-2}$. After stopping, continue $x$
without steering and the simulation by its own rules.

Between cuts the parallel transport identity gives
\[
 (d_{\rm unit}^2)'\le\big(2L_0\beta-4R_{\rm wt}(1+x^\top z)\big)d_{\rm unit}^2.
\]
Since $x^\top z\ge1/2$ before stopping and
$R_{\rm wt}'/R_{\rm wt}=-2L_0\beta+R_{\rm wt}-1$, we obtain
$(R_{\rm wt}d_{\rm unit}^2)'\le-2R_{\rm wt}^2d_{\rm unit}^2$.
Take the Euclidean norm
\[
 \left\|\left(
 \underbrace{\sqrt{R_{\rm wt}(t)}(x_t-z_t)}_{\text{weighted error}},\
 \underbrace{\left(2\int_0^t R_{\rm wt}^2d_{\rm unit}^2\right)^{1/2}}_{\text{square root of accumulated cost}}
 \right)\right\|.
\]
The accumulated cost controls the steering energy. This norm is
nonincreasing between cuts and increases at a cut by at most
$\sqrt{R_{\rm wt}(t_j)}\norm{\widehat y_j-z_{t_j-}}$ by the triangle inequality.
Consequently it suffices, except with probability $e^{-\Omega(p_*)}$,
to have $\mathcal G$, the overlap bound for $z$ in \eqref{eq:stepacc}
on each piece, and
\[
 \sum_j\sqrt{R_{\rm wt}(t_j)}\norm{\widehat y_j-z_{t_j-}}\le N^{-2}.
\]
Indeed $R_{\rm wt}\ge1$, so these bounds preclude every stop and keep $x$
inside the tube. In Brownian coordinates the squared control costs at
most $16N\int R_{\rm wt}^2d_{\rm unit}^2\le16/N$ by the cutoff. Removing the steering
as in Theorem~\ref{thm:buffers} preserves the exponential bound
and gives $x$ its prescribed law.

In part~(i), the logarithmic bound on local drift mass keeps the
weight $R_{\rm wt}$ polynomial in $N$. Indeed, in the formula for $1/R_{\rm wt}$ in
the proof of Theorem~\ref{thm:arbitrary}, the integral over the next
$N^{-a}$ units gives $R_{\rm wt}\le e N^{a+2L_0C_{\rm loc}}$. If less time remains,
the terminal term gives the same bound. Subdivide by increments $N^{-\delta/2}$ of
$\int(1+\beta)$, allowing a shorter last piece. The number of pieces
is $O(1+M_*N^{-\delta/2})=o(M_*)$. Since $M_*=O(N)$, choose
$D>3+a/2+L_0C_{\rm loc}$ in Lemma~\ref{lem:shortstep} so that the sum of
weighted errors is at most $N^{-2}$ whenever \eqref{eq:stepacc} holds.

Run the updates of Lemma~\ref{lem:shortstep} with $d_0=\delta/2$.
Each uses a bounded number of queries. Conditional on the past,
tensor and spike its inputs have the prescribed law, so the succession of
simulated starts is itself generated by a contraction algorithm with
$o(M_*)$ queries. Apply the last assertion of the lemma to these
starts. On each piece bound the probability of failure \emph{and}
a good start by conditioning at its left endpoint. This avoids any
conditioning on future successes. A polynomial union bound finishes
the first assertion.

Under \eqref{eq:power-window}, $R_{\rm wt}$ can be exponentially large.
Appendix~\ref{sec:hybrid} constructs a simulation whose error on each
piece contains a compensating factor $R_{\rm wt}(t_j)^{-1/2}$ and verifies
the same sufficient conditions.
\end{proof}

\begin{proof}[Proof of Theorem~\ref{thm:snap}]
A measurable reset can turn an arbitrarily small discrepancy into
distance two. We therefore force \emph{exact} agreement at every
observation. Subdivide by increments $N^{-\delta/2}$ of
$\int(1+\beta)$ and add the observation times as cuts. There are
at most $cM_*+o(M_*)$ pieces. At repeated times simply perform the
prescribed processing. Use the same private seed for both observers,
drawn at the outset.

On a piece of length $\Delta>0$, reserve the last
$\tau=\Delta N^{-L_2}$ units for meeting, where $L_2>2a+6$.
Starting from agreement, run the actual process without steering
on the first part. Use the capped version of Lemma~\ref{lem:shortstep}
there with $D>L_2+4$. From the simulated endpoint run independent
spherical Brownian motion for the remaining time. This completes
a simulated update with at most $n_{\rm step}$ queries.

On the reserved part cancel the Hamiltonian drift of the actual
process and use parallel noise. Steer it along the minimizing
geodesic toward the simulation at speed $3N^{-D}\sqrt\Delta/\tau$
in unit coordinates until meeting. Continue the cancellation with
identical noise after meeting. Stop the controls on $\mathcal G^c$,
tube exit, initial chord discrepancy greater than $N^{-D}\sqrt\Delta$
on the reserved part, or failure of agreement at a previous cut.
If agreement fails, each process uses its own history for resets.
The simulation always follows its query algorithm. All controls
are adapted because the first update is revealed before the
reserved part begins.

When \eqref{eq:stepacc} holds with the improved error, the initial
arc distance on the reserved part is at most $2N^{-D}\sqrt\Delta$.
By the geodesic calculation in Theorem~\ref{thm:buffers} it decreases
at least at the steering speed until meeting. The simulated Brownian
overlap changes by at most $a_{\rm tar}/(4\lambda)$ except with probability
$e^{-\Omega(p_*)}$, since its bracket is at most $\tau/N$ and its
curvature drift costs at most $\alpha\tau=o(1/\lambda)$. Thus both
paths stay in the tube and agree before the cut.

On $\mathcal G$ the Hamiltonian field is bounded in unit coordinates
throughout the tube. The squared Brownian control per piece is at most
\[
 K_2 N\big(N^{2a}\tau+N^{-2D}\Delta/\tau\big)=o(N^{-2}).
\]
The factor $\sqrt\Delta$ in the approximation is essential here.
It cancels the inverse duration in the energy even for arbitrarily
close observations.

Choose $c$ small after fixing $n_{\rm step}$. Apply the lemma to all simulated
starts and Corollary~\ref{cor:queries} at $a_{\rm tar}/2$ to the simulated
observations, reset points and estimates. Summing the conditional
errors gives the claimed bound in the controlled experiment because
the observations, and hence all processing, agree on success.
Removing the control on the actual driver preserves the
seed, initialization, tensor and spike and restores the prescribed
dynamics including all resets. The total squared cost is $o(1)$,
so the measure comparison preserves the exponential bound.
\end{proof}

%% file: gauss.tex
\section{Simulating a diffusion endpoint with finitely many contractions}
\label{sec:gauss}

We prove Lemma~\ref{lem:shortstep}. Fix the past, unit start $y$,
tensor and spike. For an interval $I$ of duration $\Delta$, write
$\mu=\int_I\beta(t)\dd t$ for its drift mass and $\sigma=\sqrt\Delta$
for its noise scale. The first random term in the endpoint expansion
is $\sigma P_y g$, where $P_y=I-yy^\top$ and
$g\sim\mathcal N(0,I/N)$ is the normalized Brownian increment.
Higher terms may involve the Brownian bridge. Even when $\mu$ is
small, resolving that bridge can cost many queries.

Near $y$ the tangent projection determines the endpoint on the
unit sphere. We will approximate that projection by a pure drift
polynomial $P_y\Pi^0_1$ plus $\sigma P_y A$, where $A$ begins with
$g$. Write $\xi$ for the Gaussian inputs $g$, finitely many bridge
coordinates and extra probes. Our replacement $\widehat A$ uses
only $g$ and a bounded number of probes. A Gaussian change of
variables $\Psi$ couples the two updates.
\[
 \begin{array}{ll}
 \text{Query algorithm} &
   \text{Form }v=P_y\Pi^0_1+\sigma P_y\widehat A(\xi)
   \text{ and lift to the sphere.}\\[2pt]
 \text{Coupling in the proof} &
   \text{Compare }A(\xi)\text{ with }\widehat A(\Psi^{-1}\xi).
 \end{array}
\]
Here $\Psi$ preserves the product Gaussian law. We apply its inverse
only in the proof and only after the Brownian piece ends.

The argument has three steps.
\begin{enumerate}
\item Separate spatial contractions from time integrals. Bounds
through moment order $p_*$ give exponentially small error probabilities
uniformly in the number of bridge coordinates.
\item Replace each correction $\varepsilon P$ to $g$ by a cheaper
$\varepsilon\widehat P$ with the same conditional mean given $g$.
A flow preserving Gaussian measure moves $g$ by
$\varepsilon(\widehat P-P)$ to first order. Repeating this operation
produces $\widehat A$ and the coupling map $\Psi$.
\item Apply the construction to the stochastic expansion. Subtract
the deterministic motion first, so the error for the random
increment retains a factor $\sigma$ even when $\mu\gg\sigma$.
\end{enumerate}

\subsection{High moments at starting points chosen by queries}

Recall that $Y_{\rm sc}=Y/\sqrt N=G/\sqrt N+\lambda u^{\otimes3}$. On $\mathcal G$
the noise has bounded injective norm after this scaling, while the
signal alone has norm $\lambda$. Yet the matrix $Y_{\rm sc}(v,\cdot,\cdot)$
has bounded operator norm when both $\norm v$ and $\lambda|\ip uv|$
are bounded. We therefore measure vectors by
\[
 |v|_\star=\norm v+\lambda|\ip uv|
\]
and scalars by absolute value. This norm is used only in the proof.

We form expressions from copies of $y$ and vector inputs using scalar
multiplication, inner products and $(v,w)\mapsto Y_{\rm sc}(v,w,\cdot)$.
After expanding sums, use a separate slot for each occurrence of an
input. Each term is a product of trees with at most one free vector
output. For example, $\ip a{Y_{\rm sc}(b,c,\cdot)}$ is the scalar tree
$Y_{\rm sc}(a,b,c)$. Its gradient in $b$ is the same tree read from that leaf,
$Y_{\rm sc}(a,c,\cdot)$. Symmetry gives this rule at every tensor vertex.
Move numerical coefficients into the time kernels below. There are
then only finitely many expressions of bounded size, counting both
leaves and operations.

A pair of slots may also be contracted against $I/N$. Equivalently
insert the same $r\sim\mathcal N(0,I/N)$ at the two slots and take
expectation, using an independent vector per pair. For instance, the
full diagonal average from Section~1 satisfies
\[
 a^{(N)}=\frac1N\sum_{i=1}^N Y_{\rm sc}(e_i,e_i,\cdot)=\E Y_{\rm sc}(r,r,\cdot).
\]
Here the $e_i$ are the coordinate vectors. The sum on the left
uses $N$ queries. One sample $Y_{\rm sc}(r,r,\cdot)$ costs one query but
has a random error. We will see explicitly how to compensate for
this error when changing Gaussian variables. Before pairing,
every term still has the tree structure just described.

We first identify starts $y$ for which the intermediate vectors
stay nearly orthogonal to $u$ with probability at least $1/2$ over
the probes. Fix a size limit $J_0$ depending only on the expansion order. In all
expressions of size at most $J_0$, insert independent
$\mathcal N(0,I/N)$ probes at the input slots other than $y$,
sharing a probe within each prescribed pair. Evaluate before taking
paired expectations. Call the probe tuple good if all probe lengths
are at most two and every nonzero vector encountered, including
inputs and intermediate vectors, satisfies
$|\ip uv|\le\norm v/\lambda$.
Put $(Y,u,y)$ in $\mathcal B_{\rm start}$ if $\mathcal G$ fails or
the probability of a good tuple given $Y,u,y$ is below $1/2$.
Thus a good start lies outside $\mathcal B_{\rm start}$ and satisfies
$|\ip uy|\le a_{\rm tar}/(8\lambda)$.

A start computed from earlier answers can depend on the same noise
tensor used in its update. To control all such starts, append
independent probe calculations after the algorithm finishes.
The extended observer receives the probes and the query answers.
Only the proof tests overlaps with $u$ or membership in $\mathcal G$.
Normalize nonzero inputs
before querying, recover the scale by homogeneity and skip zero inputs.
The extra cost is bounded by a constant per start. Apply
Corollary~\ref{cor:queries} with overlap constant smaller than
$\min(1,a_{\rm tar}/8)$ to all normalized vectors, including the starts.
Together with Gaussian length tails and the bound on $\mathcal G^c$,
this gives probability $e^{-\Omega(p_*)}$ of any failed check,
taking $c'$ small enough. Conditional on the original history,
tensor and spike, if any start fails the conditional probability
requirement, the appended checks detect a failure with probability
at least $1/2$. Thus the probability that some start is bad is at most
twice the failure probability in the extended experiment. This proves
the last assertion of the lemma. The query bound was applied to the
unconditional experiment, before testing for any failure.

At a good start, the set of good probe tuples has Gaussian measure
at least $1/2$. We use this fact to show that every spatial
expression $V$ of size at most $J_0$ satisfies
\begin{equation}\label{eq:treemom}
 \big\||V|_\star\big\|_{L^p}\le C_{J_0,A}
 \qquad(2\le p\le A p_*)
\end{equation}
for any fixed $A$. By Gaussian concentration, the distance to
this set has sub-Gaussian tails. Thus it suffices to bound the
growth of the polynomial as a function of this distance.
First work before paired expectations. On a good tuple all values
have bounded star norm by induction, using
\[
 \norm{Y_{\rm sc}(v,w,\cdot)}\le C\norm v\norm w+
                       \lambda|\ip uv|\,|\ip uw|
\]
and the projection test for the output. At this tuple the derivative
of order $j\ge1$ in the probes has Euclidean operator norm at most
$C_{J_0}\lambda^{j-1}$. Indeed, with just one differentiated child
at a tensor vertex, the other child's bounded star norm gives a
bounded linear map. With two differentiated children of orders
$i,j-i$, the vertex costs at most $C\lambda$, giving
$C\lambda^{i-1}\lambda^{j-i-1}\lambda=C\lambda^{j-1}$.
The product rule also covers repeated inputs.

If $s$ is Euclidean distance to the set of good tuples, Taylor
expansion and $|v|_\star\le(1+\lambda)\norm v$ now bound the star
norm by $C_{J_0}(1+\lambda s)^{J_0}$. Gaussian isoperimetry gives
$\Prob(s>r)\le e^{-Nr^2/2}$ because the set has mass at least $1/2$.
Thus $\lambda\|s\|_{L^{J_0 p}}\le C\lambda\sqrt{J_0p/N}=O_{J_0,A}(1)$,
using $p_*=N/\lambda^2$. Jensen's inequality for paired expectations
proves \eqref{eq:treemom}.

\subsection{Separating Brownian time coordinates from spatial contractions}

Choose an orthonormal basis $(\phi_i)$ of $L^2[0,1]$ with $\phi_1=1$.
For a standard Brownian motion $B$ in $\R^N$, set $B_t^{(N)}=B_t/\sqrt N$.
The vectors $g_i=\int_0^1\phi_i(s)\dd B_s^{(N)}$ are independent with
law $\mathcal N(0,I/N)$. Expanding the indicator of $[s,t]$ in this
basis gives, in mean square,
\[
 B_t^{(N)}-B_s^{(N)}=\sum_i\ip{\1_{[s,t]}}{\phi_i}g_i .
\]
The first vector $g_1=B_1^{(N)}$ is the normalized increment $g$.
The remaining modes can enter iterated stochastic integrals even for
simple spatial operations. Adjoin finitely many orthogonal coordinates
for extra probes and call the resulting time space $E$.

We use finite sums of expressions
\begin{equation}\label{eq:gpoly}
 \sum_{i_1,\ldots,i_k} K_{i_1\cdots i_k}
         :V(g_{i_1},\ldots,g_{i_k}): ,
\end{equation}
where $K\in E^{\otimes k}$ is deterministic with bounded Hilbert norm
and $V$ is a spatial expression multilinear in these slots, possibly
with additional paired inputs. The colons denote Wick ordering, which
subtracts the internal Gaussian contractions. More precisely, sum over
all disjoint partial pairings of the slots, contracting each pair by
$\1_{i=j}I/N$ and using sign $(-1)^{\#\text{pairs}}$. The empty
pairing gives the ordinary product. Equivalently, Wick monomials
in a finite list $G'$ of scalar Gaussian coordinates are generated by
$\exp(\ip t{G'}-\norm t^2/(2N))$.
For vector fields on the Gaussian space we also permit one free time
index of $K$ and use the square-sum norm over this index.

We need a moment bound independent of the number of time coordinates.
For scalar or vector outputs and $p\ge2$, the $L^p$ norm of
\eqref{eq:gpoly} is bounded by
\begin{equation}\label{eq:decouple}
 k^{k/2}\norm{K}_2\,
 \big\|V(g^{(1)},\ldots,g^{(k)})\big\|_{L^p},
\end{equation}
where the vectors on the right are independent. The constant term
$k=0$ needs no estimate. Start in finite dimension. To see how independent inputs
reproduce Wick ordering, first take $k=2$. From two independent
copies of the Gaussian family form $z_i=(g_i^{(1)}+g_i^{(2)})/\sqrt2$.
Given $z=(z_i)_i$, the two slots have means $z_i/\sqrt2$ and
$z_j/\sqrt2$ and cross-covariance $-\1_{\{i=j\}}I/(2N)$.
For spatial coordinate vectors $e_l$ this gives
\[
 \E\!\left[V(g_i^{(1)},g_j^{(2)})\mid z\right]
 =\tfrac12\left(V(z_i,z_j)-
        \frac{\1_{\{i=j\}}}{N}\sum_{l=1}^N V(e_l,e_l)\right)
 =\tfrac12\,{:}V(z_i,z_j){:}\,.
\]
In particular the subtraction in Wick ordering comes from the
negative conditional covariance.

For $k$ copies set $z_i=k^{-1/2}\sum_{a=1}^k g_i^{(a)}$ and
use copy $a$ in slot $a$. Each conditional mean supplies
$z_i/\sqrt k$ and each cross-covariance supplies
$-\1_{\{i=j\}}I/(Nk)$. Every term in the conditional Gaussian
moment formula therefore has the same factor $k^{-k/2}$ multiplying
its Wick term. Since $z$ has the original law, Jensen gives the
factor $k^{k/2}$ in \eqref{eq:decouple} and leaves a sum with
independent families.

To sum over the time indices use, for deterministic linear maps $A_i$,
\[
 \left\|\sum_i A_i g_i\right\|_{L^p}^2
 \le\sum_i \|A_i g_i\|_{L^p}^2 .
\]
Indeed, for an independent standard Gaussian vector $b$, compute
the $p$-th absolute moment of $\ip b{\sum_i A_i g_i}$ in both
orders. Canceling the common scalar Gaussian moment gives
\[
 \left\|\sum_i A_i g_i\right\|_{L^p}^2
 =\left\|\sum_i \norm{A_i^\top b}^2/N\right\|_{L^{p/2}} .
\]
Apply Minkowski. Conditional on the other families, use this inequality
for one family at a time and combine by Minkowski in $L^{p/2}$.
The coefficients then contribute exactly their square-sum norm.
A further Minkowski inequality handles a free output index.
This proves \eqref{eq:decouple} and gives convergence by finite
projection for general $E$. Apply the bound also to $\lambda\ip uV$
to obtain star moments from \eqref{eq:treemom}.

Two properties of \eqref{eq:gpoly} must persist throughout the
change of variables. The Hilbert norm of each time kernel must
stay bounded, and each spatial term must still come from trees
of bounded size before pairings. Both bounds may depend on the
number of operations, which will depend only on the expansion
order.
\begin{itemize}
\item Multiplying two Wick products allows any number of pairings
\emph{between} the factors, by multiplying their generating
exponentials. A pairing contributes $I/N$ in space. In time,
contract the two kernels over their shared indices. Cauchy--Schwarz
bounds the resulting Hilbert norm by the product of the original
norms.
\item A Gaussian derivative opens a slot, leaving the others Wick
ordered. Differentiation in the direction of another polynomial field
inserts that field into the open slot and sums against its free time
index. Before spatial pairings this joins two trees at one leaf.
Product pairings again run between the factors. The full gradient
of a scalar expression reads its tree from the differentiated leaf
and leaves one time index free.
\item Write $g=g_1$ and let $h$ collect all remaining Gaussian
coordinates. Conditioning on $g$ projects each time slot onto the
first mode. Projection onto Wick degree $j$ in $h$ keeps exactly
$j$ slots in the orthogonal complement, summing over subsets.
Finally $N^{-1}\operatorname{div}_g$ selects the first time mode
and pairs the spatial output with a differentiated leaf using $I/N$.
Equivalently, take the inner product of the output with a new probe
and insert the same probe at the leaf before taking expectation.
\end{itemize}
Each step creates only boundedly many terms for fixed input sizes.
Their time kernels have bounded Hilbert norms, and the trees obtained
by joining or rerooting have bounded size. In particular we never
take a diagonal restriction of a general square-integrable time kernel.

\subsection{A Gaussian change of variables that eliminates the bridge}

For now use finitely many time coordinates. Fix $\mu,\sigma\ge0$
with $\mu+\sigma\le1$ and consider
\[
 A(g,h)=g+\sum_{1\le i+j\le k}\mu^i\sigma^j A_{ij}(g,h)
\]
with coefficients of the preceding form. Degree here means total
degree in $\mu,\sigma$, keeping the time kernels fixed. The kernels
may depend on the schedule. We construct a map $\Psi$ preserving
the joint Gaussian law and a polynomial $\widehat A$ of the same
parameter degree such that, on good starts,
\begin{equation}\label{eq:gtransport}
 \|A\circ\Psi-\widehat A\|_{L^{p_*}}\le C(\mu+\sigma)^{k+1}.
\end{equation}
We may adjoin fresh probes. The simulation evaluates $\widehat A$
on $g$ and a bounded number of these probes, independently of the
time dimension. The coupling map $\Psi$ may use the entire array
and all time coordinates.

We replace the coefficients in increasing order of total degree,
one monomial at a time.
Let $P$ be the current coefficient of $\mu^i\sigma^j$ with
$i+j>0$. We need $\widehat P$ to use boundedly many queries and have
the same conditional expectation given $g$. First compute the formal expression for
$\E[P\mid g]$ by keeping only the first time mode. Expand its
remaining Wick products into ordinary products. This leaves spatial
trees in $y,g$ and prescribed pairs, with deterministic scalar
coefficients. For each pair, insert one fresh Gaussian probe at
both slots and omit the expectation. The resulting $\widehat P$
uses only finitely many exact contractions. Adjoin the new probes
to $h$. Then $F=\widehat P-P$ satisfies $\E[F\mid g]=0$.
The sampled products can themselves be Wick expanded. For
$P=a^{(N)}$ this rule takes $\widehat P=Y_{\rm sc}(r,r,\cdot)$ for a fresh probe
$r$, so $F=Y_{\rm sc}(r,r,\cdot)-a^{(N)}$ is purely of Wick degree two in $r$.

To change $P$ into $\widehat P$, we move $g$ with velocity $F$.
To preserve Gaussian volume, the velocity $H^{\rm aux}$ of the
auxiliary coordinates $h$ must cancel the Gaussian divergence of $F$.
Since the log density has gradient $-N(g,h)$, dividing the divergence
of the density times $(F,H^{\rm aux})$ by $N$ times the density gives
\[
 \underbrace{N^{-1}\operatorname{div}_gF-\ip gF}_{\mathcal D}
       +N^{-1}\operatorname{div}_h H^{\rm aux}-\ip h{H^{\rm aux}}=0 .
\]
Here $\E[\mathcal D\mid g]=0$ by differentiation. Thus $\mathcal D$ has only positive
Wick degrees in $h$. On degree $j'$ the operator
$N^{-1}\Delta_h-h\cdot\nabla_h$ acts by $-j'$, as follows from
the generating exponential. Writing $\mathcal D=\sum_{j'\ge1}\mathcal D_{j'}$,
we can therefore take
\[
 H^{\rm aux}=\sum_{j'\ge1}\frac{\nabla_h \mathcal D_{j'}}{j'},\qquad V=(F,H^{\rm aux}).
\]
Indeed
\[
 N^{-1}\operatorname{div}_h H^{\rm aux}-\ip h{H^{\rm aux}}
 =\sum_{j'\ge1}\frac{(N^{-1}\Delta_h-h\cdot\nabla_h)
        \mathcal D_{j'}}{j'}=-\mathcal D .
\]
All these operations preserve the two bounds above.

For the trace, $\mathcal D=-\ip gF$ because $F$ depends only on
$r$. The compensating velocity is
$H^{\rm aux}_r=\nabla_r\mathcal D/2=-Y_{\rm sc}(g,r,\cdot)$ by symmetry. Directly,
\[
 N^{-1}\operatorname{div}_r H^{\rm aux}_r-\ip r{H^{\rm aux}_r}
 =-\ip g{a^{(N)}}+\ip g{Y_{\rm sc}(r,r,\cdot)}=\ip gF .
\]
Thus one extra Gaussian vector absorbs the error in the sampled
trace to first order while the flow preserves the law exactly.

Let $\psi_s$ denote the ordinary flow of $V$. Until explosion its
Jacobian preserves Gaussian volume by the divergence identity.
Since the flow is injective, the image law of surviving trajectories
is dominated by Gaussian measure. Hence the expected length traveled
up to explosion or any fixed $S>0$ is at most $S\,\E\norm V<\infty$.
Explosion would entail infinite length. The same argument backward
gives an almost sure inverse and exact preservation at all times.
Localization in finite-dimensional balls gives measurable maps,
with arbitrary fallback on null sets.

We can now replace $P$ without disturbing the coefficients already
computed. Compose the current polynomial on the input side with
$\psi_{\mu^i\sigma^j}$. The leading term $g$ supplies
$\mu^i\sigma^j F$ to first order, changing $P$ to $P+F=\widehat P$.
All changes from positive-degree terms occur strictly above degree
$i+j$.

Keep degrees through $k$. For a coefficient $P_l$ of parameter degree
$l$, retain flow derivatives through $n=\lfloor(k-l)/(i+j)\rfloor$.
The integral Taylor remainder, including the original parameter
factor, is bounded in $L^{p_*}$ by
\[
 (\mu+\sigma)^{l+(n+1)(i+j)}
 \frac{\|(V\cdot\nabla)^{n+1}P_l\|_{L^{p_*}}}{(n+1)!}
\]
by invariance and Minkowski. The exponent is at least $k+1$, and
\eqref{eq:decouple} and \eqref{eq:treemom} bound the norm uniformly.
Previously accumulated errors retain their norms under composition.
The number of operations and spatial sizes depend only on $k$ and
the initial bounds, so $J_0$ can be fixed before testing the start.
After all monomials have been processed the composed map $\Psi$
gives \eqref{eq:gtransport}. For instance the first-order trace
example gives
\[
 (g+\varepsilon a^{(N)})\circ\psi_\varepsilon
 =g+\varepsilon Y_{\rm sc}(r,r,\cdot)+O_{L^{p_*}}(\varepsilon^2).
\]

\subsection{A stochastic expansion with error proportional to the noise}

We next identify the polynomial to which \eqref{eq:gtransport} applies.
Rescale the physical interval to $[0,1]$. Let $a_{\rm frac}(t)$ be the
fraction of drift mass elapsed by time $t$, taking $a_{\rm frac}(t)=t$
when $\mu=0$. Use the normalized Brownian motion $B^{(N)}$ in this
clock and extend $P_v=I-vv^\top$ polynomially off the unit sphere.
The equation becomes
\begin{equation}\label{eq:gstep}
 z_t=y+\mu\int_0^t f(z_s)\dd a_{\rm frac}(s)-\alpha\sigma^2\int_0^t z_s\dd s
          +\sigma\int_0^t P_{z_s}\dd B_s^{(N)},
\end{equation}
where $f(v)=3P_v Y_{\rm sc}(v,v,\cdot)$. Let $\Pi_t$ be the
formal expansion through total degree $k$ in $\mu,\sigma$. Each term
on the right after $y$ has a positive parameter power, so substitution
determines coefficients successively. For example the linear part is
$\mu a_{\rm frac}(t)f(y)+\sigma P_y B_t^{(N)}$.

At a fixed time all coefficients are finite sums of \eqref{eq:gpoly}
with bounds depending only on $k$. For products this follows from
the preceding rules. Deterministic integration preserves the bounds by
Minkowski since both measures have mass one. An It\^o integral appends
a Gaussian slot at time $s$ to a kernel supported on preceding times.
Its squared time norm is bounded by the integral of the squared
norms of those kernels. The Wick formula follows first for adapted
step integrands by independence of the next increment, then by It\^o
isometry. The projection $P_v\dd B^{(N)}$ uses only the identity and an
inner product with the new vector. The same bounds hold for the
coefficients obtained by substituting $\Pi$ once more on the right.

For each coefficient $V_t$ at a good start,
$\|\sup_t|V_t|_\star\|_{L^{p_*}}$ is bounded. For deterministic integrals, integrate
the fixed-time norm bounds. For stochastic integrals, use Doob's
inequality for the vector norm and scalar projection with the
terminal moment bound. By Markov's inequality, all these suprema
are bounded by a fixed $C_k$ except with probability $e^{-\Omega(p_*)}$.

The endpoint noise can be far smaller than any fixed power of
$\mu$. To keep the stochastic error proportional to $\sigma$, compare
with the exact deterministic orbit before estimating the remainder.
Use superscript $0$ to denote setting $\sigma=0$, so $z^0$ follows
the flow of $f$ for drift time $\mu a_{\rm frac}(t)$ and $\Pi^0$ contains just
the pure drift terms. Let $\mathcal E$ be $\Pi$ minus the right
side of \eqref{eq:gstep} with $\Pi$ substituted for $z$. All
residual terms have degree at least $k+1$, and subtracting
$\mathcal E^0$ leaves only terms divisible by $\sigma$. Hence
\begin{align*}
 \sup_t|\Pi^0_t-y|_\star&\le C_k\mu,&
 \sup_t|\Pi_t-\Pi^0_t|_\star&\le C_k\sigma,\\
 \sup_t\norm{\mathcal E^0_t}&\le C_k\mu^{k+1},&
 \sup_t\norm{\mathcal E_t-\mathcal E^0_t}
   &\le C_k\sigma(\mu+\sigma)^k .
\end{align*}
Increase $D$ if necessary so $D\ge4$. Set $\epsilon=N^{-D-6}$
for the basic estimate and $\epsilon=N^{-D-6}/(1+N^a)$ for the
capped estimate. Since $\mu+\sigma\le2N^{-d_0/2}$, we can choose
fixed $k$ with $C_k(\mu+\sigma)^k\le\epsilon$ for all large $N$.

On $\mathcal G$ the field $f$ has bounded Lipschitz constant on
$\{\norm v\le2,\ |\ip uv|\le a_{\rm tar}/(4\lambda)\}$. Indeed the only
large coefficient multiplies $(u^\top v)^2P_vu$, so differentiating
still leaves one small projection. Until the coefficient bounds
fail, both $\Pi$ and $\Pi^0$ stay within $C_k(\mu+\sigma)=o(1)$
of $y$ in star norm. In particular
\[
 \lambda\max\{|\ip u{\Pi_t}|,|\ip u{\Pi_t^0}|\}
 \le a_{\rm tar}/8+C_k(\mu+\sigma)\le 5a_{\rm tar}/32 .
\]
For the pure drift orbit, Gronwall up to first exit gives
\[
 e_t=z^0_t-\Pi^0_t,\qquad \sup_t\norm{e_t}\le2\mu\epsilon ,
\]
which precludes that exit since $2\lambda\mu\epsilon=o(1)$.

To isolate the error in the random increment, replace the pure
drift terms in $\Pi$ by the exact orbit. This gives
$\widetilde\Pi=\Pi+e=z^0+(\Pi-\Pi^0)$. Subtract its equation
from that of $z$. In addition to $\mathcal E-\mathcal E^0$, the
drift errors from replacing $\Pi$ by $\widetilde\Pi$ involve the
mixed difference
\[
 f(\Pi+e)-f(\Pi)-f(\Pi^0+e)+f(\Pi^0)
\]
and the curvature correction. The mixed difference is bounded by
$C(1+\lambda)\norm{\Pi-\Pi^0}\norm e$ by the second derivative on
the ball of radius two. Thus the sum of these additional errors
after integration is at most $C[\mu(1+\lambda)\sigma+\sigma^2]\epsilon$.

Stop at the first of the following events. The distance
$\norm{z-\widetilde\Pi}$ reaches $h=\sigma N^{-D-2}$, either path
leaves the region of bounded Lipschitz constant, or an adapted
coefficient in the expansion or its residual exceeds its chosen bound.
Only the original It\^o integrals are used in these tests. Before
stopping the remaining drift difference is at most
$C(\mu+\sigma^2)h$ after integration. Together all drift and residual
errors are $o(h)$, using $\lambda\le\sqrt N$. The noise difference
has integrand $\sigma(P_z-P_\Pi)$ against $B^{(N)}$. Its bracket in each
unit direction is at most
\[
 C\sigma^2(h+\epsilon)^2/N
 \ \le\ C h^2(\sigma+N^{-4})^2/N .
\]
The exponential martingale bound on a $1/2$-net of size $5^N$
therefore gives supremum norm below $h/4$ except with probability
$e^{-\Omega(N)}$. These are estimates for stopped martingales,
without conditioning on future coefficient bounds. When all the
bounds hold, the distance cannot reach $h$. Up to the stop,
$z$ and $\widetilde\Pi$ are within $h+2\mu\epsilon$ of $\Pi$,
so their norms are at most $1+o(1)$ and their absolute overlaps
times $\lambda$ are at most
$5a_{\rm tar}/32+\lambda(h+2\mu\epsilon)<a_{\rm tar}/4$. This excludes a region exit
as well. In particular
\[
 \sup_t\norm{(z_t-z^0_t)-(\Pi_t-\Pi^0_t)}\le\sigma N^{-D-2}
\]
and both orbits have absolute overlap at most $a_{\rm tar}/(4\lambda)$.
This comparison required no height cap.

\subsection{The query algorithm and its coupling}

The pure drift polynomial $\Pi^0_1$ costs a bounded number of
contractions. For the random increment we only need its projection
onto the starting tangent plane. This makes the leading random
input a full Gaussian vector inside a common projection, since
$P_y^2=P_y$. Specifically,
\[
 P_y(\Pi_1-\Pi^0_1)=\sigma P_y
 \left(g+\sum_{1\le i+j\le k-1}\mu^i\sigma^j A_{ij}\right),
 \qquad g=B_1^{(N)} .
\]
Project the time kernels of the $A_{ij}$ onto finitely many basis
coordinates, including the constant mode, to Hilbert error at most
$N^{-D-4}$. This deterministic choice may depend on the schedule,
interval and dimension. It is made on the endpoint polynomial
after all adapted It\^o integrals have been formed.
By \eqref{eq:decouple} the error inside the parentheses is
$O(N^{-D-4})$ in $L^{p_*}$. Call the resulting polynomial $A$.
Use \eqref{eq:gtransport} through order $k-1$, increasing $k$
if needed to make that error also $O(N^{-D-4})$.

The algorithm evaluates $H^{\rm tan}=P_y\widehat A$ on independent Gaussian
inputs, sets $v=P_y\Pi^0_1+\sigma H^{\rm tan}$ and returns
\[
 \widehat y=v+\sqrt{1-\norm v^2}\,y
 \quad\text{if }\norm v\le1/2,\qquad
 \widehat y=y\quad\text{otherwise}.
\]
Only the spatial expressions in $\widehat A$ and $\Pi^0_1$ require
queries. Their number and sizes are bounded independently of the
number of projected time modes. Deterministic real coefficients
may use integrals of the schedule.

To couple this output to the diffusion, we first draw the Brownian
path on the interval and the extra probes. At the end of the interval
we apply $\Psi^{-1}$ to their finite Gaussian coordinates to obtain
the simulation inputs. The inverse preserves product Gaussian law
for each fixed start and array, hence also conditionally on the
past, tensor and spike. This law holds even at exceptional starts.
The divergence identity uses only the centering of each replacement
error and the flow argument needs only integrability of the
polynomial velocities at fixed dimension.
With original input $\xi$, the
comparison is between $A(\xi)$ and $\widehat A(\Psi^{-1}\xi)$,
which has precisely the error law in \eqref{eq:gtransport}.
Markov's inequality gives
\[
 \norm{P_y(\Pi_1-\Pi^0_1)-\sigma H^{\rm tan}}\le \sigma N^{-D-2}
\]
except with probability $e^{-\Omega(p_*)}$ on good starts.
Since $\norm{\Pi_1-\Pi^0_1}\le C_k\sigma$, we also have
$\norm{H^{\rm tan}}\le C_k+1$ on the same events.

It remains to pay the deterministic error $2\mu\epsilon$. It is
$O(N^{-D-6})$ in general. Under the cap, $\mu\le N^a\sigma^2$
makes it at most $2\sigma^2N^{-D-6}$. Thus
$\norm{v-P_y z_1}\le N^{-D-1}$ in general and at most
$\sigma N^{-D-1}$ under the cap. The true endpoint is within $o(1)$
of $y$, and reconstruction on this hemisphere is Lipschitz for
$\norm v\le1/2$. This proves Lemma~\ref{lem:shortstep}.
\hfill$\square$

%% file: hybrid.tex
\section{Simulating transitions through concentrated pulses}\label{sec:hybrid}

The second assertion of Theorem~\ref{thm:shortsteps} permits pulses of
arbitrarily high inverse temperature. The coupling in
Section~\ref{sec:shortsteps} multiplies an error at a cut $t_j$ by
$\sqrt{R_{\rm wt}(t_j)}$. This factor can be exponential in the drift mass.
A fixed-order expansion of the deterministic motion can then leave
too large an error, however short the physical interval.

We proceed in three steps.
\begin{enumerate}
\item Subtract the exact deterministic motion before approximating
the random increment. The error from Appendix~\ref{sec:gauss} then
carries a factor equal to the square root of physical duration.
Choose the mesh so this factor offsets the weight.
\item Estimate the deterministic motion by observing an auxiliary
diffusion with the same drift mass and a duration chosen to match
the required precision.
These paths and the exact contractions used in step one probe the
same tensor. Lemma~\ref{lem:hybrid-cost} bounds their joint information.
\item Bound the dimensions in that lemma by sharing Taylor coefficients
across intervals of low energy. Balancing the number of expansions
against the number of high-energy intervals gives the exponent $7/4$.
\end{enumerate}

Work on one enlarged interval of Section~\ref{sec:shortsteps}, with a uniform spike
and an independent uniform start. Its length $T$ is at most
$D_1 A$. The disjoint-interval bound \eqref{eq:power-window} holds
there. With the fixed exponent $\gamma>0$ from part~(ii) we have
\[
 U_0=1+T+\int_0^T\beta=O(A)=O(M_*N^{-\gamma}).
\]

\subsection{Estimating the random increment separately}

In \eqref{eq:gstep} let $\Phi_s$ be the deterministic flow of $f$.
For a piece $I$ write $\Delta=|I|$ for its physical duration,
$\mu=\int_I\beta$ for its drift mass and $\sigma=\sqrt\Delta$ for
its noise scale. At a unit start $y$ the tangent projector is
$P_y=I_N-yy^\top=Q_{\sqrt N y}$.
Suppose $\Delta+\mu\le N^{-d_0}$ for fixed $d_0>0$.
For every fixed $D>0$ a bounded number of exact contractions suffices
to compute a random tangent vector $H^{\rm tan}$ at $y$ such that
\begin{equation}\label{eq:relinc}
 \norm{P_y(z_1-\Phi_\mu(y))-\sigma H^{\rm tan}}\le \sigma N^{-D}
\end{equation}
under the coupling of Appendix~\ref{sec:gauss}, except with
conditional probability $e^{-\Omega(p_*)}$ at good starts.
Both orbits then have absolute overlap at most $a_{\rm tar}/(4\lambda)$
throughout. Indeed $z^0_1=\Phi_\mu(y)$, and with $H^{\rm tan}=P_y\widehat A$
the error is at most
\[
 \norm{(z_1-z^0_1)-(\Pi_1-\Pi^0_1)}
       +\norm{P_y(\Pi_1-\Pi^0_1)-\sigma H^{\rm tan}}
 \le 2\sigma N^{-D-2}
\]
by the last two subsections of Appendix~\ref{sec:gauss}.
The pure drift error cancels, so this works for arbitrary peak
height. We may truncate $H^{\rm tan}$ to a fixed norm bound since the same
estimates bound $\norm{H^{\rm tan}}$ on the good events. The inputs to this
computation have the prescribed product Gaussian law.

\subsection{An auxiliary diffusion with the same drift mass}

We measure the length of $I$ in physical time by $|I|$ and in
drift time by $\int_I\beta$. For a short pulse the first may be
tiny even when the second is large. We also track the logarithmic
weight $w=\log R_{\rm wt}$, which determines our required accuracy. We have
$w\ge0$, $w(T)=0$ and
\[
 w'=-2L_0\beta+R_{\rm wt}-1,\qquad
 \int_0^T R_{\rm wt}+\operatorname{TV}_{[0,T]}(w)+\sup w\le C U_0 .
\]
Here $\operatorname{TV}_I(w)$ denotes the total variation of $w$ on $I$. The
estimate follows by integration, using $R_{\rm wt}\ge1$. We distinguish three
types of intervals. A \emph{run} isolates a region of large weight.
A \emph{piece} is one step of the simulation. Within a run, only
certain consecutive groups of pieces will require shared Taylor
expansions.

To separate regions where $R_{\rm wt}$ can exceed a large polynomial, set
$w_0=(a+100)\log N$ and call a component of $\{w>w_0\}$ a
\emph{run} if it reaches $2w_0$. The two levels ensure each run
contains substantial mass, even when the schedule oscillates.

Allow a run to start at time zero. Let $I_i$ be a run and $A_i=\int_{I_i}\beta$.
At the left endpoint $w\ge w_0$ and at the right endpoint $w=w_0$.
Integrating $w'\ge-2L_0\beta$ from the peak to the right endpoint gives
$2L_0A_i\ge\sup_{I_i}w-w_0\ge w_0$. Integrating on the whole run
and using $R_{\rm wt}\ge e^{w_0}$ there gives
\[
 \int_{I_i}R_{\rm wt}\le |I_i|+2L_0 A_i,\quad
 \operatorname{TV}_{I_i}(w)+\sup_{I_i}w\le C A_i,\quad
 |I_i|\le C U_0e^{-w_0}\le N^{-a}.
\]
The runs are disjoint, hence $\sum_i A_i^{7/4}\le c M_*$
by \eqref{eq:power-window}. Use one-sided limits at shared endpoints.

We choose the mesh to keep $\sqrt{\Delta_j R_{\rm wt}(t_j)}$ bounded
on each piece of duration $\Delta_j$ ending at $t_j$.
Set $\ell=N^{-\gamma/4}$. Subdivide by increments $\ell$ of
$\int(R_{\rm wt}+\beta)$, adding both endpoints of each run as cuts. Their mass
lower bound implies that the number of pieces is
$O(U_0/\ell)=o(M_*)$. Write $w_j$ for the value of $w$ at the left endpoint
of piece $j$ and $\mu_j$ for its drift mass. Then
\[
 |w-w_j|\le C\ell,\qquad \Delta_j+\mu_j\le\ell,\qquad
 \sqrt{\Delta_j}\le C e^{-w_j/2}.
\]
Indeed $\int_j|w'|\le C\ell$ and $\int_j R_{\rm wt}\le\ell$. Thus
\eqref{eq:relinc} gives sufficient accuracy with $d_0=\gamma/4$.

It remains to estimate the deterministic endpoint $\Phi_{\mu_j}(y)$.
From the simulated start $y$, run an auxiliary diffusion with the
same tensor and an independent driver. Choose its duration $h_j$ and
constant inverse temperature $\beta_j$ so that
\[
 h_j=N^{-32}e^{-w_j},\qquad \beta_j=\mu_j/h_j .
\]
We observe its entire path and denote its unit endpoint by $Z^{\rm aux}_j$. The drift
mass is exactly $\mu_j$ and the noise scale is $N^{-16}e^{-w_j/2}$.
Only the weight matters in choosing $h_j$, so it may even exceed
the original duration $\Delta_j$.
Compute $H^{\rm tan}_j$ by \eqref{eq:relinc} with $D=12$, using fresh independent
inputs and exact queries. In the starting tangent plane add the
estimated random increment and reconstruct on the sphere,
\[
 v=P_y Z^{\rm aux}_j+\sqrt{\Delta_j}H^{\rm tan}_j,\qquad
 \widehat y_j=v+\sqrt{1-\norm v^2}\,y .
\]
If $\ip y{Z^{\rm aux}_j}\le0$, $\norm{P_y Z^{\rm aux}_j}>1/3$ or $\norm v>1/2$,
set $\widehat y_j=Z^{\rm aux}_j$ instead. This ensures the deterministic bound
$\norm{\widehat y_j-Z^{\rm aux}_j}\le C\sqrt{\Delta_j}$ even at exceptional
starts, by the truncation of $H^{\rm tan}_j$ and Lipschitz reconstruction.
Use $\widehat y_j$ as the next start.

At a good start the auxiliary path stays within $C\sqrt{h_j}$
of the deterministic orbit at matching drift times except with
probability $e^{-\Omega(N)}$. Indeed its directional noise brackets
are at most $h_j/N$, so a $1/2$-net controls its vector noise.
Apply Gronwall up to absolute overlap $a_{\rm tar}/(2\lambda)$, using
$\mu_j\le\ell$ and $\sqrt{h_j}\le N^{-16}$ to preclude exit.
This includes $\mu_j=0$ with constant orbit. On the good events
both endpoints are within $o(1)$ of $y$, so the fallback is unused.
Coupling $H^{\rm tan}_j$ to the original transition $z$ as in \eqref{eq:relinc}
now gives
\begin{equation}\label{eq:hybrid-error}
 \norm{\widehat y_j-z_1}
 \le C\big(\sqrt{h_j}+N^{-12}\sqrt{\Delta_j}\big)
 \le C N^{-12}e^{-w_j/2}
\end{equation}
except with conditional probability $e^{-\Omega(p_*)}$. Thus the
weighted error required by the coupling satisfies
\[
 \sqrt{R_{\rm wt}(t_j)}\norm{\widehat y_j-z_1}
 \le C N^{-12}\exp\big((w(t_j)-w_j)/2\big)
 \le C' N^{-12},
\]
since $|w(t_j)-w_j|\le C\ell$.

\subsection{The information in paths and exact answers}
The simulated starts now depend on both kinds of observations.
To prove that they are good with high probability we use
Theorem~\ref{thm:experiment}. Here the observation history consists
of the initial point, simulation inputs, auxiliary paths and exact
query answers. At the end append the independent probes and their
query answers from Appendix~\ref{sec:gauss}. The observer sees no
overlap checks, start tests, driving noises or inputs before the
change of variables. In particular the rule conditional on the raw
array is the same under both laws and independent of the spike.

An exact answer can change which part of a subsequent path is
informative, and conversely. We therefore compute a single conditional
covariance for the two kinds of data.

\begin{lemma}[Joint information in paths and contractions]\label{lem:hybrid-cost}
Consider a finite interleaving of auxiliary paths of deterministic
durations $h_j$ and constant inverse temperatures $\beta_j$, and
$n_{\rm qry}$ exact vector contractions, all using one tensor. Initial points
and query inputs may depend on preceding observations and independent
seeds. Use fresh independent drivers on the paths. Under the null,
write $I-\mathcal M$ for the conditional covariance of the raw
array $W$ given the final observation history. Let $x_j(t)$ be
the unit position on path $j$. For subspaces
$\widetilde U\subset\R^N$ and $\widetilde V\subset(\R^N)^{\otimes2}$ of dimensions
$r,s$, put
\[
 \mathcal E=\sum_j\beta_j^2\int_0^{h_j}
 \left(\mathrm{dist}(x_j(t),\widetilde U)^2+
 \mathrm{dist}(x_j(t)^{\otimes2},\widetilde V)^2\right)\dd t .
\]
Then, deterministically,
\begin{equation}\label{eq:hybrid-cost}
 \mathcal I(\mathcal M)\le C(n_{\rm qry}+r+s+\mathcal E).
\end{equation}
Both spaces may be chosen after seeing all the paths and exact
answers, even using the underlying tensor.
\end{lemma}

\begin{proof}
Under the null an auxiliary path adds a quadratic log likelihood
as in Section~\ref{sec:rank}. An exact answer restricts the posterior
to an affine subspace. To see that these operations give the required
continuous posterior processes, consider an exact scalar measurement of the raw array in
direction $b$. Let $g$ and $P=I-M$ be the conditional mean and covariance
of $W$ under the null immediately before this measurement. Subtract $\ip bg$
and divide by $(b^\top P b)^{1/2}$, skipping zero variance. Reveal
the standardized scalar continuously by the Brownian bridge of
Corollary~\ref{cor:queries}. At fraction $\xi$ of the reveal the
posterior covariance is
\[
 P-\xi\,\frac{Pbb^\top P}{b^\top P b}
\]
by Gaussian regression. In particular the remaining variance along $b$
is $(1-\xi)b^\top P b$ and vanishes only at the completed reveal.
The mean is continuous and the covariance
is nonincreasing, as also holds during the path observations by
completing the square on the current affine support. Use the null
standardization for the observation rule under both laws. Only
the interpolated value is revealed during a bridge. Empty observation
slots may be used to keep the horizon deterministic.

For query inputs $v_k,v'_k$ define the unmeasured tensor subspace
$E$ and the path precision $J$ by
\[
 \begin{aligned}
  E&=\operatorname{span}\{\mathrm{Sym}(v_k\otimes v'_k\otimes e_i)
                    :1\le k\le n_{\rm qry},\ 1\le i\le N\}^{\perp},\\
  J&=\sum_j\beta_j^2\int_0^{h_j}\mathcal A_{x_j(t)}^*
                        \mathcal A_{x_j(t)}\dd t .
 \end{aligned}
\]
Each new path start or exact query direction is fixed given the
history and seeds when that observation begins.
Successively restricting the Gaussian to the observed affine slices
and adding the path log likelihoods gives
\[
 I-\mathcal M=\big(P_E(I+J)P_E\big)^{-1}\ \text{on }E,
 \qquad I-\mathcal M=0\ \text{on }E^\perp .
\]
In particular $\mathcal M\preceq I$ and
$P_E\mathcal M P_E\preceq P_E J P_E$, by $1-(1+a)^{-1}\le a$ for
$a\ge0$. Thus the bound by $J$ is available on the complement of
the exact measurements.

Enlarge $\widetilde U$ by all query inputs and $\widetilde V$ by their symmetrized
pair products. Call
the resulting spaces $U,V_2$, of dimensions at most $r+2n_{\rm qry},s+n_{\rm qry}$.
In the projection argument of Theorem~\ref{thm:info}, the span of
$\mathrm{Sym}(e_i\otimes V_{\rm mat})$ for $V_{\rm mat}\in V_2$ now contains all exact
measurement directions. Its complement therefore lies in $E$.
For the partial trace $\mathrm{Sym}(e\otimes P_{U^\perp})$ also
belongs to $E$, since two factors of every measurement lie in $U$.
Thus we may apply the bound by $J$ in both complementary
directions. As in Theorem~\ref{thm:info},
\[
 \frac{\operatorname{tr}\mathcal M}{N}\le s+n_{\rm qry}+9\mathcal E,\qquad
 \sup_{\norm e=1}\ip{S_e}{\mathcal M S_e}
    \le 2(r+2n_{\rm qry})+18\mathcal E ,
\]
since enlargement only decreases the distances. This proves
\eqref{eq:hybrid-cost}.
\end{proof}

In our application $n_{\rm qry}=O(U_0/\ell)$ including the appended queries.
Hence even with one unit of observation time per scalar bridge, the
total observation horizon is polynomial. The inverse temperatures
$\beta_j$ may be much larger. To use Theorem~\ref{thm:experiment}
we only need to bound \eqref{eq:hybrid-cost} under the null.

\subsection{Small energy gives a long interval of analyticity}

Under the null the unit drift field is $f(x)=3P_x G_{\rm sc}(x,x,\cdot)$
with $G_{\rm sc}=G/\sqrt N$. For complex $z$ we use the polynomial
extension $P_z=I_N-zz^\top$, which need not be a projector.
On $\mathcal G$, $f$ and its first two derivatives are uniformly bounded
on the complex ball of radius two. The Picard argument in the proof of
Theorem~\ref{thm:info} (Section~\ref{sec:pulse-approx}) gives a fixed
complex disk for every real unit initial point. We need a larger disk when the gradient
orbit has spent little energy. This lets one Taylor polynomial
approximate many consecutive pieces.

Let $I$ have length $d\ge\zeta_0$, with $\zeta_0>0$ fixed smaller than
one quarter of the Picard radius. Write $kI$ for concentric dilation
by $k$. We claim that if $z'=f(z)$ is a real unit orbit on $5I$ and
\[
 E_0=\int_{5I}\norm{f(z)}^2\dd s\le c_2/\max(1,d^3)
\]
for sufficiently small $c_2$, then $z$ extends holomorphically above
and below the interior of $3I$ to imaginary depth $2d$, with norm
at most two.

The energy controls the mean square speed. To estimate the speed at
one time, we freeze a symmetric matrix in the velocity equation.
Its stable modes contract forward and its unstable modes contract
backward. We therefore need a small speed at just one time on
either side. Write $F=f(z)$, $h=G_{\rm sc}(z,z,z)$ and
$S_z=6G_{\rm sc}(z,\cdot,\cdot)-3hI_N$.
On the real orbit $z^\top F=0$, so
\[
 F'=S_z F-3z\norm F^2 .
\]
Freeze $S_z$ at $s_0\in3I$. In the resulting equation
$F'=S_{z(s_0)}F+\text{error}$ the integrated error norm is at most
$C(1+d)E_0$, since both $\sup\norm{z-z(s_0)}$ and
$\int_{5I}\norm F$ are at most $\sqrt{5d E_0}$.
On either side of $s_0$ there is a point at distance in $[d/2,d]$
where $\norm F\le\sqrt{2E_0/d}$. Propagate from the left point on
the nonpositive spectral subspace and from the right point on the
positive subspace. Both propagators contract in the chosen direction.
Variation of constants gives
\[
 \norm{F(s_0)}\le C(\sqrt{E_0/d}+(1+d)E_0)
       \le c_3/\max(1,d^2),
\]
with $c_3$ arbitrarily small by decreasing $c_2$.

We now use this speed bound to continue the orbit in imaginary time.
Along a vertical line $\partial_y z=i f(z)$, so that
$\partial_y f(z)=i Df(z)f(z)$. Multiplication by $i$ turns a real
symmetric linearization into a skew-Hermitian one, which preserves
norm. We need only control the departure from that symmetry. Let
$g=\norm{f(z)}$, $b=\norm{\Im z}$. We have
\[
 Df(z)=S_z-9z\otimes G_{\rm sc}(z,z,\cdot)
       =S_z-9hzz^\top-3zf(z)^\top .
\]
The first two terms on the right are transpose-symmetric with
imaginary parts of norm $O(b)$, and the last has norm $O(g)$.
Thus the skew-Hermitian part of $Df$ has norm $O(g+b)$, giving
$|g'|\le C(g+b)g$ and $|b'|\le g$ almost everywhere while $\norm z\le2$.
Up to $g=2c_3/\max(1,d^2)$ the displacement is at most
$4dc_3/\max(1,d^2)$ out to depth $2d$. Since $b$ starts at zero,
the integral of $g+b$ is $O(c_3)$ there. Taking $c_3$ small precludes
both stops. Differentiating the vertical flow in its real starting
coordinate gives the same variational equation and initial value as
$f(z)$. Thus $\partial_y z=i\partial_s z$, proving the claim.

\subsection{Sharing Taylor coefficients across short pieces}

We now construct the two spaces in \eqref{eq:hybrid-cost}. Except with
null probability $e^{-\Omega(N)}$, $\mathcal G$ holds and on every
auxiliary path the vector noise measured from its start is bounded by
$C\sqrt{h_j}$ by the $1/2$-net argument. This controls every subinterval
increment at twice that cost. On any part of a piece we may therefore
replace the path in auxiliary drift time by the deterministic orbit from
its local start with error $C\sqrt{h_j}$, by Gronwall over mass at most
$\ell$. The curvature costs just $O(h_j)$. For either feature
$\varphi(x)=x$ or $x^{\otimes2}$ the resulting contribution to
$\mathcal E$ is at most
\[
 C\sum_j\beta_j^2 h_j^2=C\sum_j\mu_j^2\le C\ell U_0 .
\]
We still need the deterministic orbits to lie close to low-dimensional
spaces. A uniform error on piece $j$ enters $\mathcal E$ through its
square multiplied by
\[
 \beta_j^2 h_j=N^{32}e^{w_j}\mu_j^2 .
\]
Thus for $w_j\le 2w_0$ we can include the Taylor coefficients of
each feature through order $C\log N$ at the start of the piece.
The fixed Picard disk and $\mu_j\le\ell$ give geometric convergence,
so the weighted error is negligible for large $C$. This covers
everything outside the runs. Inside a run, a separate expansion
of order $w_j$ on each piece could cost too many dimensions.

To see when consecutive pieces can share an expansion, we first
bound the energy over an entire run. Fix a run of mass $A'=A_i$.
Concatenate its auxiliary paths in
drift time $s\in[0,A']$, writing $x(s)$ for the resulting curve.
The corrections at boundaries produce jumps of size at most
$C\sqrt{\Delta_j}$. A zero-mass piece collapses to a jump of size
at most $C(\sqrt{h_j}+\sqrt{\Delta_j})$. Keep these pieces in
temporal order, even when several correspond to one value of $s$.
Since $\beta_j=0$ there, they make no direct contribution to
$\mathcal E$.

Write $y_{j-1}$ for the simulated
start, $y_j=\widehat y_j$ for the next start, and
$V(x)=G_{\rm sc}(x,x,x)$. Along the deterministic orbit
$z_j(s)=\Phi_s(y_{j-1})$ the derivative of $V(z_j(s))$ is
$\norm{f(z_j(s))}^2$. Number the pieces of this run $l,\ldots,n$
and sum the potential differences before estimating any
of them,
\[
 \begin{aligned}
 \sum_{j=l}^n\int_0^{\mu_j}\norm{f(z_j(s))}^2\dd s
 &=V(y_n)-V(y_{l-1})
   +\sum_{j=l}^n\big[V(z_j(\mu_j))-V(y_j)\big].
 \end{aligned}
\]
The summand vanishes on the left for $\mu_j=0$ but its endpoint
error on the right must still be included. The auxiliary endpoint
$Z^{\rm aux}_j$ differs from $z_j(\mu_j)$ by $O(\sqrt{h_j})$, and the
simulation changes $Z^{\rm aux}_j$ by $O(\sqrt{\Delta_j})$. The potential
and its derivative are bounded on $\mathcal G$. Replacing $z_j$ by
the actual auxiliary path inside the integral costs at most
$C\mu_j\sqrt{h_j}$. Consequently
\begin{equation}\label{eq:runenergy}
 \int_0^{A'}\norm{f(x(s))}^2\dd s
 \le 2\|V\|_\infty+
 C\sum_{j=l}^n\big[(1+\mu_j)\sqrt{h_j}+\sqrt{\Delta_j}\big]\le C'.
\end{equation}
Indeed $w_j\ge w_0=(a+100)\log N$ and there are fewer than $N^2$
pieces, so the sum is $o(1)$.

A partition into intervals of length $D$ would use about $A'/D$
intervals. By \eqref{eq:runenergy}, at most order $D^3$ disjoint
intervals can each spend more than a small constant times $D^{-3}$
in energy, the scale needed for analytic continuation. Balancing
the counts suggests
\[
 D=(A')^{1/4}.
\]
Each expansion may cost order $A'$ because $\sup w=O(A')$ on
this run. This is the source of the power $7/4$.

To compare paths over drift length $O(D)$ we must absorb a Gronwall
factor $e^{CD}$. We share expansions only where the individual
errors $O(e^{-w_j/2})$ are small enough for this. Set
$w_c=C_1(D+\log N)$ with $C_1$ large. In this run a \emph{retained group}
is a maximal string of consecutive pieces with $w_j>w_c$ in which at
least one $w_j$ reaches $2w_c$.
All remaining pieces have $w_j\le2w_c$ and can use separate Taylor
expansions of order $\lceil C_2 w_c\rceil$ on the fixed Picard disk.
The sum of the group maxima is $O(A')$. Indeed each retained
maximum after a preceding weight at most $w_c$ costs at least
half the maximum in variation, and an initial group is bounded
by the run maximum. This gives $O(1+A'/w_c)$ groups.

Within each retained group of positive drift length, start with
intervals of length $D$ and one possibly shorter last interval.
Accept an interval $I$ of length $d\le\zeta_0$ immediately. For
$d>\zeta_0$ accept it if $5I$ lies in the group and
\[
 \int_{5I}\norm{f(x(s))}^2\dd s\le c_2/(4\max(1,d^3)).
\]
Otherwise bisect and repeat. We count the cost of an interval by
the largest $w_j$ it encounters. The sum of these costs over
accepted intervals is $O((A')^{7/4})$, as follows.
\begin{itemize}
\item Initially the sum is $O((1+A'/D+A'/w_c)A')$. Each split adds
at most twice the parent maximum.
\item \emph{Boundary test.}
At generation $k$ descendants of full intervals have length
$D2^{-k}$. The initial partition of a group has at most one shorter
interval at its end, of length $d_{\rm end}$, so all its descendants at this generation
have the single additional length $d_{\rm end}2^{-k}$. In either
class, failure requires the center to be within $5/2$ interval
lengths of a group boundary. Only a bounded number can fail per
class, by disjointness. Summing the group maxima thus gives cost
$O(A')$ per generation.
\item \emph{Energy test.}
The fivefold enlargements tested within either class of a group
have multiplicity at most six, and stay in that group. Thus the
sum of tested energies over the two classes is at most twelve
times the group's energy. Sum over disjoint groups and apply
\eqref{eq:runenergy}. Since the lengths are at most $D2^{-k}$,
at most $C(1+(D2^{-k})^3)$ tests can fail at this generation.
Each failure costs $O(A')$.
\end{itemize}
Summing over $O(\log(2+D))$ generations adds at most
$O(A'(\log(2+D)+D^3))$, as required.

The error bound below will also compare the largest and smallest noise
scales within an interval. Cut once more so that on every resulting
$J$ the maximum and minimum weights $w^+,w^-$ differ by at most $2D$.
Mark cuts at increments $D$ of total variation along the original
ordered pieces, then project them to drift time and merge repeats.
Consecutive weights differ by $O(\ell)$, so any overshoot fits the
factor two. Include all collapsed zero-mass pieces strictly inside
$J$ in its weight bounds, using interior traces at cut endpoints.
This adds $O(1+A'/D)$ cuts, hence at most $O((A')^{7/4})$ more
in the sum of maximum weights.

On each $J$ we use one Taylor polynomial for the deterministic
motion and correct it on each piece. Starting from the value of $x$
at the midpoint of $J$, run the deterministic orbit $z_J$ in both
directions, choosing either interior trace at a jump. If the parent
$I$ was accepted by the energy test, Gronwall gives
\[
 \sup_{5I}\norm{z_J-x}\le C N^2 e^{CD-w_c/2}.
\]
Indeed each of at most $N^2$ pieces contributes $O(e^{-w_c/2})$ in
noise increments, curvature and jumps. Take $C_1$ large so that
this is at most $N^{-10}$. Since $d^4\le A'=O(N)$, the change in
the energy integral, $O(dN^{-10})$, fits the margin in the test.
The analyticity estimate applies to $z_J$ on $5I$. In particular
the complex disk of radius $|J|$ about its midpoint lies inside
the continuation region. For a short untested $I$ use the Picard
disk instead.

Include the Taylor coefficients of each $\varphi(z_J)$ at the midpoint
through order $\lceil C_3 w^+\rceil$. Every point of $J$ is within
half the disk radius of the midpoint, so Cauchy's formula gives error
$O(2^{-C_3 w^+})$. This absorbs the weight $N^{32}e^{w_j}\mu_j^2$
for large $C_3$ since $w^+\ge w_c$. The total dimension for these
common polynomials is $O((A')^{7/4})$.

The orbit $z_J$ misses the small jumps and noises within $J$. On
$J$ itself the preceding Gronwall estimate sharpens to
\[
 \sup_J\norm{z_J-x}\le C N^2 e^{CD-w^-/2}.
\]
In drift time, let $I_{j,J}$ be the intersection of piece $j$ with $J$.
If $I_{j,J}$ has positive length, start the deterministic orbit
$z_{I_{j,J}}$ at the auxiliary path's position at the beginning of
this part, as in the initial noise estimate. Include the Taylor
coefficients of $\varphi(z_{I_{j,J}})-\varphi(z_J)$ at that start
through order $\lceil C_4 w_c\rceil$. On a fixed small
complex disk both solutions depend Lipschitz continuously on their
initial values by Picard contraction. The difference therefore has
truncation error at most
\[
 C N^2 e^{CD-w^-/2} 2^{-C_4 w_c}.
\]
After squaring, $e^{-w^-}$ cancels $e^{w_j}$ in the weight up to
$e^{2D}$. The remaining polynomial factors and $e^{O(D)}$ are
absorbed by $2^{-2C_4 w_c}$ for sufficiently large $C_4$. This
explains why the corrections cost order $w_c$ per part even when
$w_j$ is much larger.

There are $O(1+A'/\ell)$ original pieces on the run by the bound
on $\int_{I_i}R_{\rm wt}$. The extra parts created by cuts number at most
$O((A')^{7/4}/w_c)$, since every $J$ costs at least $w_c$.
For either feature the two contributions to dimension are therefore
\[
 \begin{aligned}
 \text{Shared expansions}\quad&
 \sum_J O(w^+_J) = O((A')^{7/4}),\\
 \text{Local corrections and separate expansions}\quad&
 O\big(w_cA'/\ell+(A')^{7/4}\big).
 \end{aligned}
\]
Here $w^+_J$ denotes the maximum logarithmic weight on $J$.
The second row includes the pieces outside retained groups.
Since $w_c=C_1((A')^{1/4}+\log N)$, the sum is at most
$C[(A')^{7/4}+(A'/\ell)((A')^{1/4}+\log N)]$.
All estimates used noise bounds simultaneous over subintervals
of the deterministic pieces. The subsequent choice of energy cuts
therefore requires no new probability estimates.

\subsection{Transferring the estimate to the uninterrupted trajectory}

Combining these dimensions with the query and error terms in
\eqref{eq:hybrid-cost} gives, except with null probability
$e^{-\Omega(N)}$,
\[
 \mathcal I(\mathcal M)\le
 C\left[\sum_i A_i^{7/4}
  +\ell^{-1}\left(U_0\log N+\sum_i A_i^{5/4}\right)\right]
 \le (Cc+o(1))M_* .
\]
For the last term, $5/4=(7/4)/3+2/3$, so H\"older gives
\[
 \ell^{-1}\sum_i A_i^{5/4}
 \le N^{\gamma/4}\Big(\sum_i A_i^{7/4}\Big)^{1/3}
                   \Big(\sum_i A_i\Big)^{2/3}
 =O\big(M_* N^{\gamma/4-2\gamma/3}\big)
 =O\big(M_* N^{-5\gamma/12}\big).
\]
Here $\sum_i A_i\le U_0=O(M_*N^{-\gamma})$, so the other
term $\ell^{-1}U_0\log N$ is also $o(M_*)$.

The null failure exponent is uniform for $c\le1$. In
Theorem~\ref{thm:experiment} first take $s$ small enough for that
exponent and for $7s<\min(1,a_{\rm tar}/8)$ and $s^2\le c_*^2$. Then
$p=q=s^2p_*\le\sqrt N$ and the information allowance is $s^{10}M_*$.
Take $c$ sufficiently small to meet it. Under planting, the theorem
controls the overlaps of the simulated starts and all nonzero
normalized vectors in the appended probe computations. As in
Appendix~\ref{sec:gauss}, condition on the simulated history,
tensor and spike before the appended probes. Any violation of the
conditional probe requirement would then be detected with probability
at least $1/2$. Including the tensor and probe length tails, the
chance of any bad start is at most $e^{-\Omega(p_*)}$.

Finally use the three processes of Section~\ref{sec:shortsteps}
(p.~\pageref{par:threeprocesses}). Each unsteered transition $z$ uses
fresh Brownian increments, rotated to drive the steered process.
The auxiliary diffusion has an independent driver. Only at the end
of the piece do we transform the Brownian input of $z$ and fresh probes
to obtain the inputs for $H^{\rm tan}_j$. Their product law conditional on
the past, tensor, spike and auxiliary path gives exactly the simulated
experiment analyzed above. The steering remains adapted. Sum the
conditional errors at good starts without conditioning on later tests.

The cancellation following \eqref{eq:hybrid-error} bounds each
weighted error by $C'N^{-12}$. Even over $N^2$ pieces the sum is
below $N^{-2}$. The two reductions in
Section~\ref{sec:shortsteps} now give the hit bound first on each
enlargement and then on the full horizon.\nobreak\hfill$\square$